\pdfoutput=1
\documentclass[11pt]{article}

\usepackage{arxiv}

\usepackage[authoryear,round]{natbib}
\usepackage{amsmath,amssymb,amsthm,bm}
\usepackage{graphicx}
\usepackage{algorithm}
\usepackage{algorithmic}
\usepackage{booktabs}
\usepackage{multirow}
\usepackage{siunitx}
\usepackage{subcaption}
\usepackage{enumitem}
\usepackage{xcolor}
\usepackage{float}
\usepackage{adjustbox}
\usepackage{array}
\usepackage[colorlinks=true,citecolor=blue!70!black,linkcolor=blue!70!black,urlcolor=blue!70!black]{hyperref}
\usepackage{cleveref}

\theoremstyle{plain}
\newtheorem{theorem}{Theorem}[section]

\newtheorem{proposition}[theorem]{Proposition}

\theoremstyle{definition}
\newtheorem{assumption}[theorem]{Assumption}

\theoremstyle{remark}
\newtheorem{remark}[theorem]{Remark}

\newcolumntype{T}[1]{S[table-format=#1, group-digits=false]}

\numberwithin{equation}{section}
\numberwithin{figure}{section}
\numberwithin{table}{section}

\title{Counterfactual Advantage-Guided Thompson Sampling for High-Dimensional Feature Selection}
\shorttitle{CATS: Counterfactual Advantage-Guided Thompson Sampling}
\headeright{A Preprint}
\undertitle{A Preprint}
\date{}

\author{%
  \textbf{Yuan Le}\thanks{Corresponding author. ORCID: \href{https://orcid.org/0000-0002-6396-6414}{0000-0002-6396-6414}.}\ \ and\ \ \textbf{Xi Lin}\\[6pt]
  School of Mathematics and Statistics, Fuzhou University\\
  Fuzhou 350108, Fujian, China\\[4pt]
  \texttt{leyuan@fzu.edu.cn}, \quad \texttt{240320080@fzu.edu.cn}
}

\begin{document}

\maketitle

\begin{abstract}
High-dimensional feature selection under nonlinearity, pairwise interactions, and collinearity remains challenging.
Existing sequential reinforcement-learning and Thompson-sampling selectors face three coupled bottlenecks: (i) costly repeated cross-validated wrapper or Markov chain Monte Carlo (MCMC) fits alongside linear surrogate misspecification, (ii) myopic blindness to pure pairwise interactions without noise contamination, and (iii) credit-assignment failure from temporal-difference (TD) advantage erosion and forward-only vulnerability to correlated composite proxies.
We propose \textbf{Counterfactual Advantage-Guided Thompson Sampling (CATS)}, coupling stateful episodic subset search with a global Beta--Bernoulli bandit for regression and classification.
First, CATS scores linear, quadratic, and pairwise interaction bases via closed-form spectral ridge leave-one-out cross-validation (LOOCV) with extended BIC (EBIC)-style penalties, avoiding repeated $K$-fold refitting.
Second, safe committed transitions with bounded speculative lookahead and backward passenger pruning uncover pure pairwise interactions while keeping subsets clean.
Third, an episodic \emph{Counterfactual Leave-One-Out (LOO) Advantage} measures each selected variable's marginal contribution on the terminal subset, avoiding TD erosion and suppressing composite proxies, paired with coverage-gated dual early stopping.
Theoretically, we prove spectral LOOCV exactness, a Chen--Chen-type linear-model sufficiency guarantee, martingale concentration with algorithmic support recovery, and almost-sure persistent exploration and finite-time termination.
Across seven synthetic regimes, scaling up to $p = 2000$, and four real-world benchmarks, CATS achieves strong sparse recovery and false-discovery control with 2.9- to 29.4-fold speedups over TVS-BART.
\end{abstract}


\section{Introduction}

Variable (or feature) selection is a central problem in computational statistics and machine learning, seeking a parsimonious subset of relevant predictors from a high-dimensional feature space. Accurate selection improves interpretability, mitigates overfitting, and lowers downstream computation across domains such as time series modeling \citep{6895802}, causal inference \citep{10665629}, process monitoring \citep{10327012}, and climate science \citep{2022Climate}. In modern high-dimensional applications, however, achieving reliable support recovery at manageable computational cost remains challenging when nonlinear responses, pure pairwise interactions lacking marginal main effects, and strongly correlated or composite proxy predictors coexist.

Existing feature selection methods are classically grouped into filter, wrapper, and embedded approaches.
Filter methods score features individually via marginal statistics such as correlation \citep{2005Laplacian}, mutual information \citep{1994Using, 9545957}, or Sure Independence Screening (SIS) \citep{Jianqing2008Sure}, offering speed at the expense of ignoring multivariate interactions and collinearity.
Wrapper methods evaluate candidate subsets directly by predictive performance \citep{Boull2007Compression, 2008Adaptive, 2009Toward}, but confront exponential search spaces and severe exploration--exploitation trade-offs.
Embedded methods combine selection with estimation via sparsity-inducing penalties---including Lasso \citep{tibshirani1996regression}, SCAD \citep{2001Variable}, MCP \citep{2010Nearly}, and Spike-and-Slab Lasso (SSLASSO) \citep{Rockova2018The}---or via nonparametric tree ensembles and nonlinear sparse models such as Random Forests \citep{Breiman2001Random}, BART \citep{HUGH2010BART}, DART \citep{linero2018dart}, and neural or kernel sparsity frameworks \citep{bach2008, lassonet}. While strong within their target regimes, linear penalties struggle with symmetric nonlinearities and non-additive interactions, whereas tree ensembles often absorb correlated noise proxies or incur substantial Markov chain Monte Carlo (MCMC) overhead in high dimensions.

To navigate the combinatorial $2^p$ subset space with principled exploration--exploitation control, reinforcement learning (RL) and multi-armed bandit formulations cast feature selection as sequential decision making.
\citet{2010Feature} introduced FUSE, modeling subset construction as a one-player game solved via upper confidence trees (UCT) with progressive widening and generalized rapid action value estimation (g-RAVE).
\citet{2013Using} proposed FSTD, combining temporal-difference (TD) learning \citep{1988Learning} with an average-of-rewards (AOR) criterion, later adapted in \citet{AOR}; related value-based extensions include DQN-based selection \citep{2019Feature}, multi-agent RL \citep{multi-agent}, and Q-learning variants \citep{2021Dynamic}.
In parallel, bandit and policy-based approaches directly maintain feature-level selection probabilities: \citet{2020Variable} proposed Thompson Variable Selection (TVS), pairing Beta--Bernoulli Thompson sampling \citep{Thompson1933} with repeated BART or SSLASSO model fits; \citet{ACP} formulated variable selection via natural policy gradients; and \citet{2025Continuous} searched continuous permutation-invariant embeddings.
A natural way to avoid repeatedly refitting costly ensemble or MCMC models inside TVS is to pair lightweight sequential subset search with a feature-level Thompson sampling bandit---for instance, driving bandit updates with online one-step rewards or TD errors. Yet a closer structural analysis reveals three tightly coupled bottlenecks across subset scoring, search dynamics, and credit assignment:
\begin{enumerate}[label=(\arabic*)]
\item \emph{Computational and modeling bottleneck of subset utilities:} Repeated $K$-fold cross-validated wrapper fits (e.g., $L_1$-logistic regression inside every RL step) or repeated BART MCMC runs inside TVS become computationally prohibitive as $p$ grows, whereas fast linear surrogates miss nonlinearities and pairwise interactions.
\item \emph{Myopic search blindness and noise contamination:} Standard forward sequential search faces a sharp dilemma: accepting non-improving additions contaminates subsequent evaluations with noise covariates, whereas enforcing strict one-step greedy gains makes pure pairwise interactions with zero marginal main effects (such as XOR structures) unreachable.
\item \emph{Credit-assignment failure under TD erosion and forward order bias:} When one-step TD errors $\delta_{\mathrm{TD}} = r + \gamma V(s') - V(s)$ are binarized directly to drive Beta--Bernoulli bandit updates, value-function convergence $V(s) \to V^\pi(s)$ drives $\delta_{\mathrm{TD}} \to 0$ along optimal deterministic trajectories; even under fixed step-size TD updates, rising value estimates erode positive feedback for genuinely relevant features, pulling their empirical inclusion scores back toward the $0.5$ threshold. Conversely, forward-only immediate rewards depend heavily on entry order and systematically reward multi-parent composite proxy variables---surrogates correlated with multiple true predictors simultaneously---whenever they enter a trajectory ahead of the true covariates.
\end{enumerate}

To resolve all three bottlenecks within a parsimonious unified framework, we propose \textbf{Counterfactual Advantage-Guided Thompson Sampling (CATS)} for high-dimensional feature selection. Rather than approximating a $2^p$-state Bellman value table $V(s)$ or feeding decaying TD-error signs into a bandit, CATS cleanly decouples a \emph{stateful episodic safe-lookahead subset search} from a \emph{global feature-level Beta--Bernoulli Thompson sampling bandit}, pairing each bottleneck with a targeted mechanism.
First, to remove the utility bottleneck, we construct a closed-form \emph{EBIC-inspired Hierarchical Orthogonalized Ridge LOOCV} criterion that scores linear, orthogonalized quadratic, and pairwise interaction bases via exact fixed-design spectral leave-one-out cross-validation \citep{rippa1999loo} with EBIC-inspired sparsity penalties \citep{chen2008ebic}, unifying regression and binary/multi-class classification without repeated $K$-fold refitting.
Second, to overcome myopic search without noise contamination, we introduce \emph{safe committed-state transitions} coupled with \emph{bounded speculative synergy lookahead} and backward passenger pruning, unlocking pure pairwise interactions while keeping committed subsets clean.
Third, to eliminate both TD signal erosion and forward order bias, we replace one-step TD signs with an episodic \emph{Counterfactual Leave-One-Out (LOO) Advantage} computed on the terminal committed subset, contrasting terminal utility against leaving each selected variable out. Conditional on the terminal subset, this credit signal is order-invariant, remains non-collapsing across episodes, and suppresses multi-parent composite decoy proxies once the true parent covariates enter.
Finally, a \emph{coverage-gated dual early-stopping rule} coordinates dimension-scaled within-episode patience with minimum-coverage stability stopping to achieve fast yet reliable high-dimensional exploration.

The main contributions of this paper are threefold:
\begin{itemize}
\item \textbf{Hybrid sequential search and counterfactual bandit framework:} We introduce CATS, integrating closed-form hierarchical ridge LOOCV subset scoring, stateful safe-lookahead search with passenger pruning, global feature-level Thompson sampling, and non-collapsing episodic counterfactual LOO credit assignment across regression and classification without requiring a tabular state-value estimator $V(s)$.
\item \textbf{Algorithmic and linear-model theory:} We prove exact fixed-design spectral LOOCV with a strict ridge leverage bound, derive a Chen--Chen-type finite-sample sufficient condition for high-dimensional Gaussian linear models, establish martingale concentration and conditional support recovery, and prove almost-sure persistent exploration, finite-time termination, and explicit cached time and working-memory complexity.
\item \textbf{Comprehensive, leakage-controlled empirical validation:} Across seven synthetic regimes (including collinear proxies, pure XOR interactions, and a multi-parent composite decoy trap), high-dimensional scaling up to $p=2000$, and four real-world benchmarks (featuring 14-subject Leave-One-Subject-Out CV on LSVT Voice, symmetric tie-breaking, dual RBF/linear downstream learners, and Nadeau--Bengio corrected inference), we evaluate CATS against ten main competitors---including shared-utility randomized-restart greedy search (\texttt{RS-Greedy-H}), native \texttt{TVS-BART} and \texttt{TVS-SSL}, \texttt{DART}, \texttt{SSLASSO}, \texttt{FSTD-H}, and \texttt{FUSE-H} (plus original CV-reward \texttt{FSTD-CV} and \texttt{FUSE-CV})---under single-threaded timing.
\end{itemize}

The remainder of this paper is organized as follows. Section~\ref{sec:methodology} formulates the CATS framework, detailing the hierarchical ridge LOOCV utility, safe-lookahead search, counterfactual LOO updates, coverage-gated early stopping, and theoretical guarantees. Section~\ref{sec:sim} presents simulation benchmarks, factorial ablations, credit-assignment diagnostics, high-dimensional scaling, and single-threaded runtime comparisons. Section~\ref{sec:real} evaluates CATS on four leakage-controlled high-dimensional real-world datasets, and Section~\ref{sec:conclusion} concludes with limitations and future directions. Complete mathematical proofs and supplementary experimental details are provided in Appendices~\ref{app:theory} and~\ref{app:hyperparams_more_results}.

\section{Methodology}
\label{sec:methodology}

\subsection{Stateful Sequential Search Formulation and Closed-Form Hierarchical Ridge LOOCV Utility}
\label{subsec:problem_formulation}

Let $\mathcal{D} = \{(\mathbf{x}_i, y_i)\}_{i=1}^n$ denote a dataset with design matrix $\mathbf{X} \in \mathbb{R}^{n \times p}$, response $\mathbf{y}$, and candidate feature index set $\mathcal{F} = \{1, 2, \ldots, p\}$. Rather than solving a state-dependent Bellman value equation over $2^p$ states, CATS couples a \emph{deterministic episodic stateful subset search} with a \emph{global feature-level Beta--Bernoulli bandit}:
\begin{itemize}
\item \textbf{Complete Episodic Search State:} Within episode $k$, the search state is the tuple $\mathbf{z}_t = (s_{\mathrm{com}}, \mathcal{B}, NoR, \mathcal{A})$, where $s_{\mathrm{com}} \subseteq \mathcal{F}$ is the currently committed feature subset (initialized at $\emptyset$), $\mathcal{B}$ is a bounded speculative lookahead buffer ($|\mathcal{B}| < W$), $NoR \in \{0,\dots,H\}$ counts consecutive non-improving probes, and $\mathcal{A} \subseteq \mathcal{F}$ is the set of remaining unprobed features in episode $k$ (sampled without replacement, initialized at $\mathcal{F}$).
\item \textbf{Three-Branch Deterministic Transition:} Probing feature $f \in \mathcal{A}$ removes $f$ from $\mathcal{A}$ and deterministically executes one of three branches governed by a cached subset utility $\mathcal{M}(\cdot)$ anchored at $\mathcal{M}(\emptyset) = 0$: (1) \emph{direct commitment} $s_{\mathrm{com}} \to s_{\mathrm{com}} \cup \{f\}$ if $\mathcal{M}(s_{\mathrm{com}} \cup \{f\}) > \mathcal{M}(s_{\mathrm{com}})$; (2) \emph{synergistic commitment} $s_{\mathrm{com}} \to s_{\mathrm{new}} \subseteq s_{\mathrm{com}} \cup \mathcal{B} \cup \{f\}$ via backward passenger pruning if $\mathcal{M}(s_{\mathrm{com}} \cup \mathcal{B} \cup \{f\}) > \mathcal{M}(s_{\mathrm{com}})$; or (3) a \emph{committed-state self-loop} ($s_{\mathrm{com}}$ unchanged, $NoR \leftarrow NoR + 1$, buffering or rejecting $f$).
\item \textbf{Global Bandit Credit Assignment:} Beta parameters $(\alpha_i, \beta_i)$ are indexed globally by feature $i \in \mathcal{F}$ (independent of $s_{\mathrm{com}}$) and updated once per episode from the terminal committed subset $s_L$ and rejection list $\mathcal{R}_k$.
\end{itemize}

To evaluate $\mathcal{M}(s)$ rapidly across linear, nonlinear, and pairwise-interactive tasks for both regression and classification without repeated $K$-fold refitting, we construct a unified \emph{EBIC-inspired Hierarchical Orthogonalized Ridge LOOCV} predictive score. Standardize each column of $\mathbf{X}$ once to zero mean and unit variance, yielding $\tilde{\mathbf{X}} \in \mathbb{R}^{n \times p}$, and precompute an orthogonalized quadratic basis $\mathbf{Q} \in \mathbb{R}^{n \times p}$ by centering $\tilde{\mathbf{X}}^{\odot 2}$, projecting out the linear component $\tilde{\mathbf{x}}_j$ columnwise, and rescaling to unit variance. For the response representation $\mathbf{Y} \in \mathbb{R}^{n \times m_y}$, we set $\mathbf{Y} = \mathbf{y} - \bar{y}\mathbf{1}_n$ ($m_y = 1$) for regression, centered binary indicators ($m_y = 1$) for binary classification, and centered one-hot class indicators ($m_y = C$) for $C$-class classification ($C > 2$). Classification therefore uses a fast multi-output ridge squared-loss surrogate averaging MSE equally across the $m_y$ indicator columns (which can be class-weighted under severe imbalance) rather than a logistic or multinomial log-likelihood. Let $\mathrm{MSE}_0 = (n m_y)^{-1} \|\mathbf{Y}\|_F^2$ denote the null mean squared error.

Given any fixed candidate design block $\mathbf{\Phi} \in \mathbb{R}^{n \times d}$ (centered columnwise to $\mathbf{\Phi}_c$), compute the thin eigendecomposition of the $d \times d$ Gram matrix $\mathbf{\Phi}_c^\top \mathbf{\Phi}_c = \mathbf{U} \operatorname{diag}(\mu_1, \ldots, \mu_d) \mathbf{U}^\top$ with $\mu_\ell \geq 0$, and set $\mathbf{Z} = \mathbf{\Phi}_c \mathbf{U}$. Conditional on this fixed pre-orthogonalized block $\mathbf{\Phi}_c$, for any ridge penalty $\lambda > 0$ the exact leave-one-out (LOO) residual matrix of ridge regression with intercept satisfies the closed-form spectral identity \citep{rippa1999loo}:
\begin{equation}
\mathbf{E}_{\mathrm{LOO}}(\lambda) = \operatorname{diag}\!\bigl(1 - h_i(\lambda)\bigr)^{-1} \bigl(\mathbf{Y} - \mathbf{Z}\operatorname{diag}(\mu_\ell + \lambda)^{-1}\mathbf{Z}^\top \mathbf{Y}\bigr),
\qquad
h_i(\lambda) = \frac{1}{n} + \sum_{\ell=1}^d \frac{Z_{i\ell}^2}{\mu_\ell + \lambda},
\label{eq:spectral_loocv}
\end{equation}
where $h_i(\lambda)$ is the $i$-th ridge leverage score. Unlike unregularized OLS leverage (which reaches $1$ when $d \geq n$), any $\lambda > 0$ strictly enforces $h_i(\lambda) \leq n^{-1} + \frac{\mu_{\max}}{\mu_{\max}+\lambda}(1 - n^{-1}) < 1$ regardless of $d$. To avoid residual amplification when $d \geq n$ and $\lambda$ is small, we pair a larger regularization floor at the interaction level ($\Lambda_3 \ge 0.1$) with a numerical floor $1 - h_i(\lambda) \ge 10^{-6}$. Maximizing the log-MSE reduction over a compact ridge grid $\Lambda$,
\begin{equation*}
G(\mathbf{\Phi}; \Lambda) := \max_{\lambda \in \Lambda} \left\{ \log \mathrm{MSE}_0 - \log \!\left(\frac{1}{n m_y} \|\mathbf{E}_{\mathrm{LOO}}(\lambda)\|_F^2\right) \right\},
\end{equation*}
requires only one $d \times d$ eigendecomposition per basis level regardless of $|\Lambda|$. Equation~\eqref{eq:spectral_loocv} is exact for each fixed pre-orthogonalized pair $(\mathbf{\Phi}_c, \lambda)$, while finite-sample selection optimism from maximizing over $\Lambda$ and three basis levels is counteracted by the block and EBIC penalties below.

For a non-empty subset $s \subseteq \mathcal{F}$, we evaluate a nested three-level basis hierarchy:
\begin{enumerate}[label=(\roman*)]
\item \emph{Linear level:} $\mathbf{\Phi}_{\mathrm{lin}}(s) = \tilde{\mathbf{X}}_s$, scored by $J_1(s) = G(\mathbf{\Phi}_{\mathrm{lin}}(s); \Lambda_1)$ with $\Lambda_1 = \{10^{-3}, 0.1, 1, 10, 50\}$.
\item \emph{Orthogonalized additive quadratic level:} $\mathbf{\Phi}_{\mathrm{add}}(s) = [\tilde{\mathbf{X}}_s, \mathbf{Q}_s]$, scored by $J_2(s) = G(\mathbf{\Phi}_{\mathrm{add}}(s); \Lambda_2) - |s|\,\rho_{\mathrm{nl}}$, with $\Lambda_2 = \{0.05, 0.5, 5, 25\}$ and nonlinear block penalty $\rho_{\mathrm{nl}} = c_{\mathrm{nl}}\frac{\log n}{n}$ ($c_{\mathrm{nl}} = 0.5$).
\item \emph{Pairwise interaction level (for $2 \leq |s| \leq k_{\max}$, $k_{\max}=10$):} $\mathbf{\Phi}_{\mathrm{int}}(s) = [\tilde{\mathbf{X}}_s, \mathbf{Q}_s, \mathbf{I}_s]$ of width $2|s| + \binom{|s|}{2}$, where $\mathbf{I}_s$ stacks all $\binom{|s|}{2}$ pairwise products $\tilde{\mathbf{x}}_a \odot \tilde{\mathbf{x}}_b$ ($a < b$ in $s$), scored by $J_3(s) = G(\mathbf{\Phi}_{\mathrm{int}}(s); \Lambda_3) - c_{\mathrm{int}}\bigl(|s| + \binom{|s|}{2}\bigr)\rho_{\mathrm{nl}}$ with $c_{\mathrm{int}} = 0.6$ and $\Lambda_3 = \{0.1, 1, 10, 50\}$, penalizing the $|s| + \binom{|s|}{2}$ additional nonlinear and interaction columns beyond the $|s|$ linear main effects.
\end{enumerate}
The resulting EBIC-inspired penalized ridge LOOCV subset utility is
\begin{equation}
\mathcal{M}(s) = \max\!\bigl\{J_1(s),\, J_2(s),\, J_3(s)\bigr\} - |s| \cdot \frac{\log n + 2\gamma_{\mathrm{ebic}}\log \max(p, 2)}{n},
\label{eq:hier_ebic_utility}
\end{equation}
where $\gamma_{\mathrm{ebic}} = 0.35$ is the high-dimensional sparsity exponent motivated by \citet{chen2008ebic} and $J_3(s) := -\infty$ if $|s| < 2$ or $|s| > k_{\max}$. Capping explicit pairwise interactions and synergy lookahead at $k_{\max} = 10$ while allowing committed subsets up to $T = 25$ means that larger subsets ($11 \leq |s| \leq 25$) revert to additive $J_1/J_2$ scoring; sensitivity to $(\gamma_{\mathrm{ebic}}, c_{\mathrm{nl}}, c_{\mathrm{int}}, \Lambda)$ is verified in Appendix~\ref{apdx:sens_budget}. For computational efficiency, all evaluated scores $\mathcal{M}(s)$ are stored in a hash cache $\mathcal{C}$ keyed by the canonical sorted tuple of $s$. When $n > n_{\max}$ (default $n_{\max} = 2000$), utility evaluations operate on a single fixed working subsample of size $n_{\mathrm{eff}} = \min(n, n_{\max})$ (stratified by class for classification, uniform for regression), while downstream models remain fitted on the full dataset.

\subsection{Stateful Safe-Lookahead Search and Counterfactual Advantage Updates}
\label{subsec:cats}

\subsubsection{Thompson Sampling with Coverage Floor}

Each feature $i \in \mathcal{F}$ maintains an independent Beta--Bernoulli bandit distribution $\theta_i \sim \operatorname{Beta}(\alpha_i, \beta_i)$ initialized at $\alpha_i = \beta_i = 1$, together with a cumulative pull counter $N_i$. Because $(\alpha_i, \beta_i)$ aggregate adaptive binary bandit feedback rather than forming a likelihood-based Bayesian posterior over model space, $\bar{\theta}_i = \alpha_i / (\alpha_i + \beta_i)$ represents an empirical inclusion score rather than a formal Bayesian posterior inclusion probability. At each probe step from state $\mathbf{z}_t$ with remaining candidates $\mathcal{A}$, we draw $\hat{\theta}_i \sim \operatorname{Beta}(\alpha_i, \beta_i)$ for all $i \in \mathcal{A}$.

To guarantee minimum coordinate coverage in finite runs ($m_{\min} = 2$) while providing an asymptotic exploration schedule for the unstopped regime ($K = \infty$), at episode $k \geq 0$ we set the coverage target
\begin{equation}
m_{\mathrm{cov}}(k) := \max\!\bigl(m_{\min},\, \lfloor 0.4 \ln(k + 2) \rfloor\bigr).
\label{eq:log_coverage}
\end{equation}
Because $\lfloor 0.4\ln(k+2)\rfloor \leq 2$ for all $k < 1806$, we have $m_{\mathrm{cov}}(k) = m_{\min} = 2$ identically across all finite-budget runs ($K \leq 300$) in Sections~\ref{sec:sim}--\ref{sec:real}, while the logarithmic term supplies the asymptotic bridge used in Theorem~\ref{theorem:consistency_stopping}(iii). Any candidate $i \in \mathcal{A}$ with $N_i < m_{\mathrm{cov}}(k)$ receives a randomized exploration floor $\hat{\theta}_i \leftarrow \max(\hat{\theta}_i, u_i)$ with $u_i \sim \mathrm{Uniform}(0.45, 0.75)$. The agent probes $f = \arg\max_{i \in \mathcal{A}} \hat{\theta}_i$, removes $f$ from $\mathcal{A}$ (sampling without replacement within each episode), and increments $N_f \leftarrow N_f + 1$.

\subsubsection{Safe Committed Transitions and Bounded Speculative Synergy Lookahead}

In standard forward sequential selection, unconditionally transitioning to $s \cup \{f\}$ even when $\mathcal{M}(s \cup \{f\}) \leq \mathcal{M}(s)$ contaminates subsequent marginal evaluations with noise covariates. Conversely, strictly rejecting every non-improving feature makes pure pairwise interactions (such as $y = x_1 x_2 + \varepsilon$) unreachable. CATS resolves this trade-off through a \emph{safe committed state} $s_{\mathrm{com}}$ paired with a bounded speculative buffer $\mathcal{B}$ of maximum window $W = 5$:
\begin{enumerate}[label=(\arabic*)]
\item \textbf{Clean Direct Commitment:} First evaluate the clean candidate $s_{\mathrm{dir}} = s_{\mathrm{com}} \cup \{f\}$. If $\mathcal{M}(s_{\mathrm{dir}}) > \mathcal{M}(s_{\mathrm{com}})$, any uncommitted tentative features in $\mathcal{B}$ are flushed to the episode rejection list $\mathcal{R}_k$, the transition $s_{\mathrm{com}} \to s_{\mathrm{dir}}$ is committed, and the consecutive non-improvement counter $NoR$ resets to $0$.
\item \textbf{Bounded Speculative Synergy Lookahead and Backward Passenger Pruning:} If $\mathcal{M}(s_{\mathrm{dir}}) \leq \mathcal{M}(s_{\mathrm{com}})$, $\mathcal{B} \neq \emptyset$, and $|s_{\mathrm{com}}| + |\mathcal{B}| + 1 \leq k_{\max}$, we test the joint subset $s_{\mathrm{syn}} = s_{\mathrm{com}} \cup \mathcal{B} \cup \{f\}$. Whenever $\mathcal{M}(s_{\mathrm{syn}}) > \mathcal{M}(s_{\mathrm{com}})$, a synergistic interaction has been uncovered. Initializing $s_{\mathrm{new}} \leftarrow s_{\mathrm{syn}}$, we eliminate incidental noise features (``passengers'') carried in $\mathcal{B}$ via a deterministic backward pruning pass over $g \in \mathcal{B}$: if $\mathcal{M}(s_{\mathrm{new}} \setminus \{g\}) \geq \mathcal{M}(s_{\mathrm{new}})$, feature $g$ is removed from $s_{\mathrm{new}}$ and appended to $\mathcal{R}_k$. The pruned subset $s_{\mathrm{new}}$ is then committed as the new $s_{\mathrm{com}}$, $\mathcal{B}$ is cleared, and $NoR$ resets to $0$.
\item \textbf{Speculative Buffering or Rejection:} If neither direct nor synergistic gain occurs, $NoR$ increments by $1$. Feature $f$ is appended to $\mathcal{B}$ if $|\mathcal{B}| + 1 < W$ and $|s_{\mathrm{com}}| + |\mathcal{B}| + 1 \leq k_{\max}$; otherwise, $\mathcal{B} \cup \{f\}$ is flushed to $\mathcal{R}_k$ and $\mathcal{B}$ is cleared. Any remaining features in $\mathcal{B}$ at episode termination are also appended to $\mathcal{R}_k$.
\end{enumerate}

\subsubsection{Counterfactual Leave-One-Out Advantage and Empirical Score Thresholding}

Rather than updating Beta parameters using the sign of one-step TD errors $\delta_{\mathrm{TD}}$ (which erode as value estimates converge) or rewarding every committed feature indiscriminately (\texttt{Immediate} credit), CATS evaluates an episodic \emph{Counterfactual Leave-One-Out (LOO) Advantage} on the terminal committed subset $s_L$:
\begin{equation}
A_{\mathrm{CF}}(f; s_L) := \mathcal{M}(s_L) - \mathcal{M}(s_L \setminus \{f\}), \qquad f \in s_L,
\label{eq:cf_advantage}
\end{equation}
where ``counterfactual'' follows the RL credit-assignment sense of contrasting terminal utility against the leave-one-feature-out baseline rather than causal potential outcomes. Each feature $f \in s_L$ receives a positive update $\alpha_f \leftarrow \alpha_f + 1$ if $A_{\mathrm{CF}}(f; s_L) > 0$ and a negative update $\beta_f \leftarrow \beta_f + 1$ if $A_{\mathrm{CF}}(f; s_L) \leq 0$; every rejected feature $g \in \mathcal{R}_k$ receives $\beta_g \leftarrow \beta_g + 1$. Because sampling within an episode is without replacement and $s_L \cap \mathcal{R}_k = \emptyset$, each coordinate is probed and updated at most once per episode, giving the exact pull--update identity
\begin{equation}
N_i(k) = \bigl(\alpha_i(k) - \alpha_0\bigr) + \bigl(\beta_i(k) - \beta_0\bigr), \qquad \forall i \in \mathcal{F},\; k \geq 0.
\label{eq:pull_update_id}
\end{equation}

Equation~\eqref{eq:cf_advantage} confers two structural advantages. First, conditional on the terminal subset $s_L$, $A_{\mathrm{CF}}(f; s_L)$ depends solely on $s_L$ and the deterministic utility $\mathcal{M}(\cdot)$, making within-$s_L$ credit assignment invariant to insertion order and non-decaying across episodes. Second, consider a \emph{multi-parent composite decoy proxy} $Z$ correlated with multiple active covariates simultaneously, which therefore has higher univariate correlation with $y$ than any single true predictor and enters $s_{\mathrm{com}}$ first. Forward-only \texttt{Immediate} credit rewards $Z$ whenever it enters $s_L$; by contrast, once the true parent covariates join $s_L$, $Z$ becomes conditionally redundant and receives $A_{\mathrm{CF}}(Z; s_L) \leq 0$, driving $\bar{\theta}_Z$ below $0.5$. Under near-perfect collinearity or very low signal-to-noise ratio, conditional LOO contributions of both true and proxy variables can diminish together, reflecting a natural identifiability boundary.

After training terminates, the selected feature subset is obtained by thresholding empirical inclusion scores at $0.5$:
\begin{equation*}
\mathcal{S}_{\mathrm{final}} = \left\{ i \in \mathcal{F} : \frac{\alpha_i}{\alpha_i + \beta_i} > 0.5 \right\}.
\end{equation*}
For feature ranking benchmarks (Section~\ref{sec:real}), features are ordered directly by their raw scores $\bar{\theta}_i$ with uniform random tie-breaking matching all competing selectors.

\subsection{Coverage-Aware Dual Early Stopping and Algorithm Summary}
\label{subsec:early_stopping}

To combine computational efficiency with reliable high-dimensional exploration, CATS implements a dual-layer stopping mechanism:
\begin{itemize}
\item \textbf{Dimension-Scaled Within-Episode Patience:} An episode halts once $NoR \geq H$ consecutive probes yield neither direct nor synergistic utility gain, where $H = \max\bigl(5, \lceil \sqrt{p}/2 \rceil\bigr)$ scales sublinearly with $p$ and committed subset size is capped at $T = \min(25, p)$.
\item \textbf{Coverage-Gated Across-Episode Stability Stopping:} After each episode $k$, let $S_k = \{i \in \mathcal{F} : \bar{\theta}_i(k) > 0.5\}$ and check the minimum-coverage gate $\mathcal{C}_{\mathrm{cov}}(k) := \bigl\{\min_{i \in \mathcal{F}} N_i(k) \geq m_{\min}\bigr\}$ (default $m_{\min} = 2$). The stability counter updates as
\begin{equation}
NoI \leftarrow
\begin{cases}
NoI + 1, & \text{if } \mathcal{C}_{\mathrm{cov}}(k) \text{ holds, } S_k = S_{k-1}, \text{ and } S_k \neq \emptyset, \\
0, & \text{otherwise},
\end{cases}
\label{eq:coverage_gated_stopping}
\end{equation}
and the algorithm terminates once $NoI \geq P$ ($P = 30$) or $k = K$ ($K = 300$). Gating stability on $\mathcal{C}_{\mathrm{cov}}(k)$ prevents premature stopping before every high-dimensional coordinate has been probed at least $m_{\min}$ times.
\end{itemize}

The complete CATS procedure is summarized in Algorithm~\ref{alg:cats}.

\begin{algorithm}[htbp]
\caption{Counterfactual Advantage-Guided Thompson Sampling (CATS)}
\label{alg:cats}
\begin{algorithmic}[1]
\STATE \textbf{Input:} Data $(\mathbf{X}, \mathbf{y})$ ($p$ features), max episodes $K$, max committed size $T$, Beta prior $(\alpha_0, \beta_0)$, lookahead window $W$, EBIC parameter $\gamma_{\mathrm{ebic}}$, min coverage $m_{\min}$, within-episode patience $H = \max(5, \lceil \sqrt{p}/2 \rceil)$, stability patience $P$
\STATE \textbf{Initialize:} $\alpha_i \leftarrow \alpha_0$, $\beta_i \leftarrow \beta_0$, $N_i \leftarrow 0$ ($\forall i \in \mathcal{F}$); utility cache $\mathcal{C} \leftarrow \{(\emptyset, 0)\}$; $S_{\mathrm{prev}} \leftarrow \emptyset$, $NoI \leftarrow 0$
\FOR{$k = 0, 1, \ldots, K-1$}
\STATE $s_{\mathrm{com}} \leftarrow \emptyset$, $u_{\mathrm{com}} \leftarrow 0$, $\mathcal{B} \leftarrow []$, $\mathcal{A} \leftarrow \mathrm{shuffle}(\mathcal{F})$, $\mathcal{R}_k \leftarrow []$, $NoR \leftarrow 0$, $m_{\mathrm{cov}} \leftarrow \max(m_{\min}, \lfloor 0.4 \ln(k + 2) \rfloor)$
\WHILE{$\mathcal{A} \neq \emptyset$ \AND $|s_{\mathrm{com}}| < \min(T, p)$ \AND $NoR < H$}
\STATE Sample $\hat{\theta}_i \sim \mathrm{Beta}(\alpha_i, \beta_i)$ for $i \in \mathcal{A}$; if $N_i < m_{\mathrm{cov}}$, set $\hat{\theta}_i \leftarrow \max(\hat{\theta}_i, u_i)$ with $u_i \sim \mathrm{Uniform}(0.45, 0.75)$
\STATE Select $f \leftarrow \arg\max_{i \in \mathcal{A}} \hat{\theta}_i$; remove $f$ from $\mathcal{A}$; set $N_f \leftarrow N_f + 1$
\STATE Evaluate $u_{\mathrm{dir}} \leftarrow \mathcal{M}(s_{\mathrm{com}} \cup \{f\})$ via Eq.~\eqref{eq:hier_ebic_utility} using cache $\mathcal{C}$
\IF{$u_{\mathrm{dir}} > u_{\mathrm{com}}$}
\STATE Append $\mathcal{B}$ to $\mathcal{R}_k$; clear $\mathcal{B}$; set $s_{\mathrm{com}} \leftarrow s_{\mathrm{com}} \cup \{f\}$, $u_{\mathrm{com}} \leftarrow u_{\mathrm{dir}}$, $NoR \leftarrow 0$
\ELSE
\STATE \textbf{Synergy lookahead:} If $W > 1$, $\mathcal{B} \neq \emptyset$, $|s_{\mathrm{com}}| + |\mathcal{B}| + 1 \leq k_{\max}$, and $\mathcal{M}(s_{\mathrm{com}} \cup \mathcal{B} \cup \{f\}) > u_{\mathrm{com}}$, initialize $s_{\mathrm{new}} \leftarrow s_{\mathrm{com}} \cup \mathcal{B} \cup \{f\}$, prune passenger features $g \in \mathcal{B}$ whose removal does not decrease $\mathcal{M}$ (appending pruned $g$ to $\mathcal{R}_k$), set $s_{\mathrm{com}} \leftarrow s_{\mathrm{new}}$, $u_{\mathrm{com}} \leftarrow \mathcal{M}(s_{\mathrm{new}})$, clear $\mathcal{B}$, $NoR \leftarrow 0$
\STATE \textbf{Otherwise:} $NoR \leftarrow NoR + 1$; append $f$ to $\mathcal{B}$ if $|\mathcal{B}| + 1 < W$ and $|s_{\mathrm{com}}| + |\mathcal{B}| + 1 \leq k_{\max}$, else flush $\mathcal{B} \cup \{f\}$ to $\mathcal{R}_k$ and clear $\mathcal{B}$
\ENDIF
\ENDWHILE
\STATE Flush any remaining $\mathcal{B}$ to $\mathcal{R}_k$; for each $g \in \mathcal{R}_k$, set $\beta_g \leftarrow \beta_g + 1$
\FOR{each $f \in s_{\mathrm{com}}$}
\STATE Compute counterfactual LOO advantage $A_{\mathrm{CF}}(f; s_{\mathrm{com}}) = u_{\mathrm{com}} - \mathcal{M}(s_{\mathrm{com}} \setminus \{f\})$ using cache $\mathcal{C}$
\STATE If $A_{\mathrm{CF}}(f; s_{\mathrm{com}}) > 0$ then $\alpha_f \leftarrow \alpha_f + 1$ else $\beta_f \leftarrow \beta_f + 1$
\ENDFOR
\STATE $S_k \leftarrow \{i \in \mathcal{F} : \alpha_i / (\alpha_i + \beta_i) > 0.5\}$; update $NoI$ via coverage-gated rule~\eqref{eq:coverage_gated_stopping}
\STATE If $NoI \geq P$, \textbf{break}
\ENDFOR
\STATE \textbf{Output:} Empirical inclusion scores $\bar{\theta}_i = \alpha_i / (\alpha_i + \beta_i)$ ($\forall i \in \mathcal{F}$) and selected subset $\mathcal{S}_{\mathrm{final}} = \{i \in \mathcal{F} : \bar{\theta}_i > 0.5\}$
\end{algorithmic}
\end{algorithm}

\subsection{Theoretical Analysis}
\label{subsec:theory}

We now establish the theoretical properties of CATS. Complete proofs of Propositions~\ref{prop:det_advantage}--\ref{prop:dgp_sufficient}, Theorem~\ref{theorem:consistency_stopping}, and Proposition~\ref{prop:complexity} are provided in Appendix~\ref{app:theory}.

\begin{proposition}[Fixed-Design Spectral LOOCV and Non-Collapsing Separation]
\label{prop:det_advantage}
Under the stateful search and utility construction of Sections~\ref{subsec:problem_formulation}--\ref{subsec:cats}, the following properties hold:
\begin{enumerate}[label=(\roman*)]
\item \emph{Exact fixed-design spectral LOOCV and strict leverage bound:} For any fixed column-centered basis block $\mathbf{\Phi}_c \in \mathbb{R}^{n_{\mathrm{eff}} \times d}$ with Gram eigendecomposition $\mathbf{\Phi}_c^\top \mathbf{\Phi}_c = \mathbf{U}\operatorname{diag}(\mu_1,\dots,\mu_d)\mathbf{U}^\top$ ($\mu_{\max} = \max_\ell \mu_\ell$) and $\mathbf{Z} = \mathbf{\Phi}_c \mathbf{U}$, for every $\lambda > 0$ the ridge leave-one-out residual matrix equals Eq.~\eqref{eq:spectral_loocv} exactly with $h_i(\lambda) \leq n_{\mathrm{eff}}^{-1} + \frac{\mu_{\max}}{\mu_{\max}+\lambda}(1 - n_{\mathrm{eff}}^{-1}) < 1$, computable in $O(n_{\mathrm{eff}} d^2 + d^3)$ time for the eigendecomposition plus $O(n_{\mathrm{eff}} d m_y)$ per $\lambda \in \Lambda$.
\item \emph{Non-collapsing separation vs.\ Bellman-limit TD vanishing:} Fix a dataset $(\mathbf{X}, \mathbf{y})$ and let $\mathcal{S}^* \subseteq \mathcal{F}$ be the true relevant subset. If the utility $\mathcal{M}(\cdot)$ satisfies finite-sample marginal separation on visited committed states---namely, $\mathcal{M}(s_L) > \mathcal{M}(s_L \setminus \{i\})$ for all $i \in s_L \cap \mathcal{S}^*$ and $\mathcal{M}(s \cup \{j\}) \leq \mathcal{M}(s)$ for all $j \notin \mathcal{S}^*$ and $s \subseteq \mathcal{F} \setminus \{j\}$---then for every committed feature $i \in \mathcal{S}^*$, $A_{\mathrm{CF}}(i; s_L) > 0$ deterministically across all episodes, and every noise feature $j \notin \mathcal{S}^*$ receives binary feedback $\gamma_{j,m} = 0$ on every pull. By contrast, in the idealized Bellman limit where a state-value table converges to $V(s) = V^\pi(s)$ along a deterministic optimal trajectory, the one-step TD error vanishes identically ($\delta_{\mathrm{TD}} = 0$), collapsing $\mathbb{I}(\delta_{\mathrm{TD}} > 0)$ to $0$.
\end{enumerate}
\end{proposition}

To analyze the bandit dynamics when finite-sample noise or partial trajectories introduce stochasticity in feedback signs, let $\tau_{i,m}$ denote the episode index of the $m$-th Beta update for feature $i \in \mathcal{F}$ in the idealized unstopped process ($K = \infty$), $E_{i,m} = \{\tau_{i,m} < \infty\}$, and $\gamma_{i,m} \in \{0, 1\}$ the counterfactual binary feedback (with $\gamma_{i,m} := 0$ on $E_{i,m}^c$). Define the filtration $\mathcal{G}_{i,0} = \sigma(E_{i,1})$ and $\mathcal{G}_{i,m} = \sigma(\mathcal{G}_{i,m-1}, \gamma_{i,m}, E_{i,m+1})$ for $m \geq 1$, and let $p_{i,m} := \mathbb{P}(\gamma_{i,m} = 1 \mid \mathcal{G}_{i,m-1})$.

\begin{assumption}[Uniform Adaptive Feedback Margin]
\label{assumption:identify}
There exists a margin $\tau \in (0, 0.5]$ such that for every feature $i \in \mathcal{F}$ and every update index $m \geq 1$, on the event $E_{i,m}$,
\begin{equation*}
p_{i,m} \geq 0.5 + \tau \quad (\forall i \in \mathcal{S}^*),
\qquad
p_{i,m} \leq 0.5 - \tau \quad (\forall i \notin \mathcal{S}^*).
\end{equation*}
\end{assumption}

Before establishing algorithmic convergence under Assumption~\ref{assumption:identify}, we verify that Assumption~\ref{assumption:identify} arises from classical high-dimensional linear-model conditions along safe direct trajectories ($W = 1$) using the linear-level penalized LOOCV utility $\mathcal{M}_{\mathrm{lin}}(s) = G(\tilde{\mathbf{X}}_s; \Lambda_1) - |s|\,\frac{\log n + 2\gamma_{\mathrm{ebic}}\log p}{n}$, where $\underline{\lambda} := \min \Lambda_1 = 10^{-3} \ll n$.

\begin{proposition}[High-Dimensional Gaussian Linear Sufficient Condition]
\label{prop:dgp_sufficient}
Consider the Gaussian linear model $\mathbf{y} = \tilde{\mathbf{X}}_{\mathcal{S}^*}\boldsymbol{\beta}^* + \boldsymbol{\varepsilon}$ with $\boldsymbol{\varepsilon} \sim \mathcal{N}(\mathbf{0}, \sigma^2 \mathbf{I}_n)$, fixed sparsity $|\mathcal{S}^*| = s^* \leq T < n/2$, polynomial dimension scaling $p = \lfloor c_p n^\kappa \rfloor$ ($\kappa > 0$, $c_p > 0$), and column-standardized design $\tilde{\mathbf{X}} \in \mathbb{R}^{n \times p}$ ($\mathbf{1}_n^\top \tilde{\mathbf{X}} = \mathbf{0}$, $\|\tilde{\mathbf{x}}_j\|_2^2 = n$). Let $\sigma_y^2 := n^{-1}\|\tilde{\mathbf{X}}_{\mathcal{S}^*}\boldsymbol{\beta}^*\|_2^2 + \sigma^2$ and $\delta_n := (\log n + 2\gamma_{\mathrm{ebic}}\log p)/n$. Suppose:
\begin{enumerate}[label=(\alph*)]
\item \emph{Sparse eigenvalues and bounded leverage on active + single-noise subsets:} There exist $0 < \kappa_{\min} \leq \kappa_{\max} < \infty$ such that $\kappa_{\min} \leq \lambda_{\min}(n^{-1}\tilde{\mathbf{X}}_s^\top \tilde{\mathbf{X}}_s) \leq \lambda_{\max}(n^{-1}\tilde{\mathbf{X}}_s^\top \tilde{\mathbf{X}}_s) \leq \kappa_{\max}$ for every $s = s_+ \cup \{j\}$ ($s_+ \subseteq \mathcal{S}^*$, $j \in \mathcal{F}$), with $s^*\log p = o(n)$, $h_{\max} := \max_{i \in [n],\, s = s_+ \cup \{j\}} h_{s,i}(0) = o(\delta_n)$, and $\underline{\lambda}/(n\kappa_{\min}) = o(\sqrt{\delta_n})$;
\item \emph{Block-orthogonal noise and Chen--Chen EBIC calibration:} $\tilde{\mathbf{X}}_{\mathcal{S}^*}^\top \tilde{\mathbf{X}}_{\mathcal{S}^{*c}} = \mathbf{0}$, $\sigma_y^2 / \sigma^2 = O(1)$, and
\begin{equation*}
\gamma_{\mathrm{ebic}} > 1 - \frac{1}{2\kappa}
\end{equation*}
(matching the classical EBIC consistency threshold of \citealp{chen2008ebic}, without requiring mutual orthogonality among noise columns);
\item \emph{Active faithfulness and beta-min separation:} Every $s \subseteq \mathcal{S}^*$ and $i \in s$ satisfies $n^{-1/2}\bigl|\mathbf{u}_{s\setminus\{i\}, i}^\top \tilde{\mathbf{X}}_{\mathcal{S}^*}\boldsymbol{\beta}^*\bigr| \geq \sqrt{\kappa_{\min}}\,\beta_{\min}$ (where $\mathbf{u}_{s', i} = (\mathbf{I}-\mathbf{P}_{s'})\tilde{\mathbf{x}}_i / \|(\mathbf{I}-\mathbf{P}_{s'})\tilde{\mathbf{x}}_i\|_2$, automatic whenever $\tilde{\mathbf{X}}_{\mathcal{S}^*}^\top \tilde{\mathbf{X}}_{\mathcal{S}^*} = n\mathbf{I}_{s^*}$ or $s = \mathcal{S}^*$), with
\begin{equation*}
\beta_{\min} := \min_{i \in \mathcal{S}^*} |\beta_i^*| \geq \frac{3}{\sqrt{\kappa_{\min}}}\,\sigma_y \sqrt{\frac{\log n + 2\gamma_{\mathrm{ebic}}\log p}{n}}.
\end{equation*}
\end{enumerate}
Then there exists a constant $c > 0$ depending only on $(\kappa, \gamma_{\mathrm{ebic}})$ such that, for all sufficiently large $n$, there is a dataset event $\mathcal{E}_{\mathcal{D}}$ with $\mathbb{P}(\mathcal{E}_{\mathcal{D}}) \geq 1 - 4 p^{-c}$ on which $\mathcal{M}_{\mathrm{lin}}(\cdot)$ satisfies strict safe-trajectory marginal separation across all $s \subseteq \mathcal{S}^*$:
\begin{equation*}
\mathcal{M}_{\mathrm{lin}}(s) > \mathcal{M}_{\mathrm{lin}}(s \setminus \{i\}) \;\; (\forall i \in s),
\qquad
\mathcal{M}_{\mathrm{lin}}(s \cup \{j\}) < \mathcal{M}_{\mathrm{lin}}(s) \;\; (\forall j \notin \mathcal{S}^*).
\end{equation*}
Consequently, conditional on $\mathcal{E}_{\mathcal{D}}$, CATS with $\mathcal{M}_{\mathrm{lin}}$ and safe direct transitions ($W=1$) maintains $s_{\mathrm{com}} \subseteq \mathcal{S}^*$ throughout every episode and satisfies Assumption~\ref{assumption:identify} with margin $\tau = 0.5$.
\end{proposition}

\begin{remark}[Theoretical Scope vs.\ Engineering Defaults]
\label{rem:scope_assumption}
Under $\mathcal{M}_{\mathrm{lin}}$, the default exponent $\gamma_{\mathrm{ebic}} = 0.35$ satisfies Proposition~\ref{prop:dgp_sufficient}(b) whenever $\kappa < \frac{1}{2(1 - 0.35)} \approx 0.77$ (e.g., $n=500, p=100$ gives $\kappa = 0.74$ and $1 - (2\kappa)^{-1} = 0.325 < 0.35$). In ultra-high dimensions ($p > n$, $\kappa > 1$), $\gamma_{\mathrm{ebic}} = 0.35$ serves as a recall-favoring finite-sample default below the asymptotic threshold $1 - (2\kappa)^{-1}$ (sensitivity at $\gamma_{\mathrm{ebic}} = 0.50$ is reported in Table~\ref{tab:ablation_sens}). For the full three-level nonlinear and multi-class surrogate utility~\eqref{eq:hier_ebic_utility} with $W = 5$, Theorem~\ref{theorem:consistency_stopping} provides an algorithmic convergence guarantee conditional on Assumption~\ref{assumption:identify}.
\end{remark}

\begin{theorem}[Martingale Concentration, Persistent Exploration, and Stopping]
\label{theorem:consistency_stopping}
Suppose Assumption~\ref{assumption:identify} holds with margin $\tau \in (0, 0.5]$ and symmetric Beta priors $\alpha_0 = \beta_0 > 0$, and assume $1 \leq |\mathcal{S}^*| < \min(T, p)$. Let $\bar{\theta}_{i,m} = (\alpha_0 + \sum_{\ell=1}^m \gamma_{i,\ell}) / (2\alpha_0 + m)$ be the empirical inclusion score of feature $i$ immediately after its $m$-th update (on $E_{i,m}$). Then:
\begin{enumerate}[label=(\roman*)]
\item \emph{Finite-pull martingale concentration:} For every $i \in \mathcal{F}$ and deterministic integer $m \geq 1$,
\begin{equation*}
\mathbb{P}\!\left(E_{i,m} \cap \left\{\mathbb{I}(\bar{\theta}_{i,m} > 0.5) \neq \mathbb{I}(i \in \mathcal{S}^*)\right\}\right) \leq \exp(-2m\tau^2).
\end{equation*}
\item \emph{Uniform post-threshold identification:} For any $\delta \in (0, 1)$, if
\begin{equation*}
m_0 \geq \left\lceil \frac{1}{2\tau^2}\log\!\left(\frac{p}{\delta\bigl(1 - \exp(-2\tau^2)\bigr)}\right) \right\rceil,
\end{equation*}
then with probability at least $1 - \delta$, $\mathbb{I}(\bar{\theta}_{i,m} > 0.5) = \mathbb{I}(i \in \mathcal{S}^*)$ holds simultaneously for all $i \in \mathcal{F}$ and all $m \geq m_0$ on $E_{i,m}$.
\item \emph{Persistent exploration, support recovery, and almost-sure stopping:} Assume further that $H > |\mathcal{S}^*|$ and $m_{\min} \geq 1$. Under the asymptotic logarithmic coverage bridge Eq.~\eqref{eq:log_coverage}, the idealized unstopped process ($K=\infty$) probes every feature $i \in \mathcal{F}$ infinitely often almost surely ($\lim_{k\to\infty} N_i(k) = \infty$ a.s.), and consequently $\mathbb{P}(\lim_{k\to\infty} S_k = \mathcal{S}^*) = 1$. Under these same assumptions, for any $m_{\min} \geq 1$ and patience $P \geq 1$, the coverage-gated stability stopping rule in Eq.~\eqref{eq:coverage_gated_stopping} terminates in finite time almost surely.
\end{enumerate}
\end{theorem}

\begin{proposition}[Cached Time and Working-Memory Complexity]
\label{prop:complexity}
Let $n_{\mathrm{eff}} = \min(n, n_{\max})$ be the working sample size, $K_{\mathrm{eff}} \leq K$ the number of episodes executed prior to stopping, $\bar{L}$ the mean number of probes per episode under patience $H = \max(5, \lceil \sqrt{p}/2 \rceil)$, $N_{\mathrm{unique}} = |\mathcal{C}|$ the number of unique subsets evaluated, and $d_{\max}$ the maximum basis width among evaluated subsets (at most $2T$ for additive quadratic and $2k_{\max} + \binom{k_{\max}}{2}$ when pairwise interactions are active). The total time complexity of CATS is
\begin{equation*}
O\!\left(N_{\mathrm{unique}}\bigl(n_{\mathrm{eff}} d_{\max}^2 + d_{\max}^3\bigr) + K_{\mathrm{eff}} \bar{L} p\right),
\end{equation*}
and the total working memory footprint is $O\bigl(n_{\mathrm{eff}}(p + d_{\max}) + N_{\mathrm{unique}} T\bigr)$, comprising precomputed standardized and quadratic working matrices of size $O(n_{\mathrm{eff}}p)$, transient basis blocks of size $O(n_{\mathrm{eff}}d_{\max})$, and the canonical subset cache of size $O(N_{\mathrm{unique}} T)$.
\end{proposition}

\section{Simulation Experiments}
\label{sec:sim}

\subsection{Experimental Setup}
\label{subsec:sim_setup}

To evaluate CATS across diverse statistical regimes, we consider seven synthetic data-generating processes (DGPs): Datasets~1--4 cover correlated nonlinear regression and multi-class/binary classification (with binary Dataset~4 deferred to Appendix~\ref{apdx:extra_class_results}), while Datasets~5--7 serve as targeted structural stress tests for collinear proxies, zero-main-effect interactions, and multi-parent composite decoys.
\begin{itemize}
\item \textbf{Dataset 1 (Correlated Nonlinear Regression, \citealp{liang2018bnn}):} Generate correlated covariates $x_{ij} = \Phi\bigl((e_i + z_{ij})/2\bigr)$ with $e_i, z_{ij} \overset{\text{i.i.d.}}{\sim} \mathcal{N}(0, 1)$ (pairwise correlation $\approx 0.5$) and
\[
y_i = \frac{10 x_{i2}}{1 + x_{i1}^2} + 5 \sin(x_{i3} x_{i4}) + 2 x_{i5} + \varepsilon_i, \qquad \varepsilon_i \sim \mathcal{N}(0, 2^2), \quad \mathcal{S}^* = \{1,\ldots,5\}.
\]
\item \textbf{Dataset 2 (Multi-Class Classification):} Draw $x_{ij} \overset{\text{i.i.d.}}{\sim} \mathcal{N}(0, 1)$ and compute three class logits $s_{ic} = \mathrm{lin}_{ic} + \mathrm{nl}_{ic}$ ($c \in \{0, 1, 2\}$) with
\begin{align*}
\mathrm{lin}_{i0} &= 3.2 x_{i1} + 2.8 x_{i2} - 1.5 x_{i3} + 2.1 x_{i4} - 1.8 x_{i5} + \varepsilon_{i0} + 2, \\
\mathrm{lin}_{i1} &= -2.5 x_{i1} + 1.9 x_{i2} + 2.3 x_{i3} - 1.7 x_{i4} + 2.0 x_{i5} + \varepsilon_{i1}, \\
\mathrm{lin}_{i2} &= -1.8 x_{i1} - 2.2 x_{i2} + 1.2 x_{i3} - 2.4 x_{i4} - 1.5 x_{i5} + \varepsilon_{i2} - 2,
\end{align*}
$\mathrm{nl}_{i0} = 0.8\sin(\pi x_{i1} x_{i2}) + 0.5 x_{i3}^2$, $\mathrm{nl}_{i1} = 0.6\cos(\pi x_{i3} x_{i4}) + 0.4 x_{i5}^2$, $\mathrm{nl}_{i2} = 0.7\sin(\pi x_{i5} x_{i1}) + 0.3 x_{i2}^2$, $\varepsilon_{ic} \sim \mathcal{N}(0, 3^2)$, and $y_i \sim \mathrm{Categorical}(\mathrm{softmax}(\mathbf{s}_i))$, $\mathcal{S}^* = \{1,\ldots,5\}$.
\item \textbf{Dataset 3 (Friedman Nonlinear Regression, \citealp{friedman1991mars}):} Draw $x_{ij} \overset{\text{i.i.d.}}{\sim} \mathrm{Uniform}(0, 1)$ and
\[
y_i = 10\sin(\pi x_{i1} x_{i2}) + 20(x_{i3} - 0.5)^2 + 10 x_{i4} + 5 x_{i5} + \varepsilon_i, \qquad \varepsilon_i \sim \mathcal{N}(0, 1), \quad \mathcal{S}^* = \{1,\ldots,5\}.
\]
\item \textbf{Dataset 4 (Binary Classification):} Detailed in Appendix~\ref{apdx:extra_class_results} alongside its $R=50$ benchmarks and large-sample scaling study.
\item \textbf{Dataset 5 (Redundant-Friedman Collinear Proxy Stress Test):} Identical to Dataset~3 except that three noise covariates are replaced by strongly collinear proxies ($r \approx 0.90$) of active predictors: $x_{i6} = \operatorname{clip}(x_{i1} + 0.14\xi_{i1}, 0, 1)$, $x_{i7} = \operatorname{clip}(x_{i3} + 0.14\xi_{i2}, 0, 1)$, and $x_{i8} = \operatorname{clip}(x_{i4} + 0.14\xi_{i3}, 0, 1)$ with $\xi_{im} \overset{\text{i.i.d.}}{\sim} \mathcal{N}(0, 1)$, while $\mathcal{S}^* = \{1,\ldots,5\}$ remains unchanged.
\item \textbf{Dataset 6 (Pure-XOR Two-Way Interaction Stress Test):} Draw $x_{ij} \overset{\text{i.i.d.}}{\sim} \mathcal{N}(0, 1)$ and
\[
y_i = 4 x_{i1} x_{i2} + 4 x_{i3} x_{i4} + \varepsilon_i, \qquad \varepsilon_i \sim \mathcal{N}(0, 1), \quad \mathcal{S}^* = \{1, 2, 3, 4\},
\]
where every active covariate has strictly zero marginal linear and quadratic correlation with $y$.
\item \textbf{Dataset 7 (Composite Multi-Parent Proxy Trap):} Used in Section~\ref{subsec:ablation_runtime} to separate \texttt{Counterfactual} from \texttt{Immediate} credit assignment: draw $x_{ij} \overset{\text{i.i.d.}}{\sim} \mathcal{N}(0, 1)$ ($j \notin \{5, 6\}$), generate $y_i = 4(x_{i1} + x_{i2} + x_{i3} + x_{i4}) + \varepsilon_i$ with $\varepsilon_i \sim \mathcal{N}(0, 1)$ ($\mathcal{S}^* = \{1, 2, 3, 4\}$), and replace two noise columns with multi-parent composite decoys $x_{i5} = (x_{i1} + x_{i2})/\sqrt{2} + 0.45\xi_{i1}$ and $x_{i6} = (x_{i3} + x_{i4})/\sqrt{2} + 0.45\xi_{i2}$ ($\xi_{im} \overset{\text{i.i.d.}}{\sim} \mathcal{N}(0, 1)$). Each decoy has higher univariate marginal correlation with $y$ ($\approx 0.64$) than any individual true predictor ($\approx 0.50$), so forward search enters decoys early, yet both become conditionally redundant once $\{1,2,3,4\}$ enter the committed state.
\end{itemize}

\paragraph{Competing Methods and Evaluation Protocol.}
We compare CATS against ten main competitors spanning shared-utility local search, reinforcement learning, Thompson sampling, Bayesian trees, and penalized shrinkage:
\begin{enumerate}[label=(\roman*)]
\item \emph{Shared-utility local search and MDP-based RL selectors:} A shared-utility control \textbf{RS-Greedy-H} (exact forward stepwise selection with deterministic backward pruning plus four randomized top-3 restarts maximizing the same cached utility $\mathcal{M}(\cdot)$), together with adapted \textbf{FSTD-H} \citep{2013Using} and \textbf{FUSE-H} (UCT with progressive widening and g-RAVE) \citep{2010Feature}. Sharing $\mathcal{M}(\cdot)$ isolates search and credit assignment from reward specification; original cross-validated variants (\textbf{FSTD-CV} and \textbf{FUSE-CV}) are evaluated separately in Appendix~\ref{apdx:sens_budget}.
\item \emph{Thompson sampling selectors:} On continuous regression, we evaluate both native R selectors from the official \citet{2020Variable} \texttt{Tvar} package: \textbf{TVS-BART} and \textbf{TVS-SSL} (Spike-and-Slab Lasso with unknown variance). Because \texttt{Tvar} supports only continuous outcomes, on classification tasks we evaluate \textbf{TVS-RF (adapted)}, combining the official Bernoulli rescaling rule ($r_j \sim \mathrm{Bernoulli}(\mathrm{imp}_j / \max_\ell \mathrm{imp}_\ell)$) with Random Forests.
\item \emph{Bayesian trees, forests, and $L_1$ shrinkage:} Native R \textbf{DART} \citep{linero2018dart}, selecting predictors whose median-probability-model posterior inclusion probability exceeds $0.5$; native R \textbf{SSLASSO} \citep{Rockova2018The} under CRAN's default unknown-variance continuation path; 5-fold cross-validated \textbf{LASSO} / \textbf{$L_1$-Logistic}; and \textbf{Random Forest (RF)} ($100$ trees; selecting features exceeding $\mathrm{mean} + 1\,\mathrm{SD}$ importance). Both DART and TVS-BART use each reference implementation's default MCMC settings.
\end{enumerate}
Complete hyperparameter specifications appear in Appendix~\ref{apdx:hyperparams}. Selection accuracy is evaluated over $R=50$ independent replications per setting using Precision, Recall, F1 Score, Hamming Distance ($\mathrm{FP} + \mathrm{FN}$), and False Discovery Proportion ($\mathrm{FDP} = \mathrm{FP}/\max(1, |\hat{S}|)$), accompanied by two-sided paired Wilcoxon signed-rank tests with Holm--Bonferroni adjustment across all ten synthetic regimes. Throughout all accuracy tables, only the comprehensive metrics (F1 Score and Hamming Distance) highlight the best method in bold. Complete test logs and reproducing Python/R code are publicly available at \url{https://github.com/leyuanheart/CATS}.

\subsection{Performance on Correlated Nonlinear Regression and Multi-Class Classification}

\begin{table}[htbp]
\centering
\caption{Feature selection performance on Dataset~1 (correlated nonlinear regression, mean $\pm$ SD over $R=50$ replications). Best results in F1 Score and Hamming Distance are highlighted in bold.}
\label{tab:comparison_continuous_main}
\small
\begin{tabular}{lcccc}
\toprule
\textbf{Method} & \textbf{Precision} & \textbf{Recall} & \textbf{F1 Score} & \textbf{Hamming Distance} \\
\midrule
\multicolumn{5}{c}{\textbf{Dataset 1 ($n=500$, $p=100$)}} \\
\midrule
CATS        & $0.9780 \pm 0.0671$ & $0.8320 \pm 0.1731$ & $0.8890 \pm 0.1236$      & $0.94 \pm 0.98$ \\
RS-Greedy-H & $0.9713 \pm 0.0728$ & $0.8560 \pm 0.1459$ & $\bm{0.9030 \pm 0.1017}$ & $\bm{0.86 \pm 0.86}$ \\
FSTD-H      & $0.9833 \pm 0.0673$ & $0.5600 \pm 0.1340$ & $0.7040 \pm 0.1121$      & $2.26 \pm 0.72$ \\
FUSE-H      & $0.8367 \pm 0.2265$ & $0.3280 \pm 0.1325$ & $0.4572 \pm 0.1417$      & $3.76 \pm 0.87$ \\
TVS-BART    & $0.7354 \pm 0.1586$ & $0.9120 \pm 0.1288$ & $0.8037 \pm 0.1237$      & $2.32 \pm 1.52$ \\
TVS-SSL     & $1.0000 \pm 0.0000$ & $0.2240 \pm 0.0657$ & $0.3619 \pm 0.0782$      & $3.88 \pm 0.33$ \\
LASSO       & $0.3135 \pm 0.1156$ & $0.9920 \pm 0.0396$ & $0.4652 \pm 0.1286$      & $13.32 \pm 7.67$ \\
RF          & $0.9450 \pm 0.1332$ & $0.4400 \pm 0.1278$ & $0.5888 \pm 0.1303$      & $2.96 \pm 0.75$ \\
DART        & $0.5947 \pm 0.1884$ & $0.9000 \pm 0.1229$ & $0.6987 \pm 0.1450$      & $4.30 \pm 2.77$ \\
SSLASSO     & $1.0000 \pm 0.0000$ & $0.2960 \pm 0.1009$ & $0.4476 \pm 0.1202$      & $3.52 \pm 0.50$ \\
\midrule
\multicolumn{5}{c}{\textbf{Dataset 1 ($n=200$, $p=500$)}} \\
\midrule
CATS        & $0.8117 \pm 0.2398$ & $0.3560 \pm 0.1358$ & $0.4876 \pm 0.1594$      & $3.66 \pm 1.10$ \\
RS-Greedy-H & $0.7897 \pm 0.2285$ & $0.4000 \pm 0.1761$ & $\bm{0.5162 \pm 0.1819}$ & $\bm{3.56 \pm 1.21}$ \\
FSTD-H      & $0.8533 \pm 0.2707$ & $0.2520 \pm 0.1199$ & $0.3769 \pm 0.1475$      & $4.08 \pm 1.05$ \\
FUSE-H      & $0.6733 \pm 0.4259$ & $0.1640 \pm 0.0964$ & $0.2574 \pm 0.1492$      & $4.94 \pm 1.41$ \\
TVS-BART    & $0.4839 \pm 0.2351$ & $0.5040 \pm 0.1772$ & $0.4629 \pm 0.1489$      & $6.04 \pm 2.42$ \\
TVS-SSL     & $1.0000 \pm 0.0000$ & $0.2080 \pm 0.0396$ & $0.3429 \pm 0.0471$      & $3.96 \pm 0.20$ \\
LASSO       & $0.2199 \pm 0.1114$ & $0.7560 \pm 0.1680$ & $0.3268 \pm 0.1223$      & $18.34 \pm 11.27$ \\
RF          & $0.2559 \pm 0.1553$ & $0.4040 \pm 0.2080$ & $0.3003 \pm 0.1570$      & $9.92 \pm 4.03$ \\
DART        & $0.4585 \pm 0.2764$ & $0.2920 \pm 0.1627$ & $0.3408 \pm 0.1820$      & $5.66 \pm 1.86$ \\
SSLASSO     & $0.9650 \pm 0.1238$ & $0.2600 \pm 0.1010$ & $0.3990 \pm 0.1142$      & $3.78 \pm 0.55$ \\
\bottomrule
\end{tabular}
\end{table}

Table~\ref{tab:comparison_continuous_main} summarizes selection performance on Dataset~1 across moderate-dimensional ($n > p$) and high-dimensional ($n < p$) regimes. Both shared-utility methods (CATS and RS-Greedy-H) outperform all external baselines in both regimes, confirming the effectiveness of the hierarchical ridge LOOCV utility under correlated nonlinear signals. Between the two shared-utility searchers, restarted stepwise search (RS-Greedy-H) attains slightly higher mean F1 and lower Hamming distance, though neither difference is significant after Holm adjustment ($p_{\mathrm{Holm}} \geq 0.25$). Meanwhile, CATS achieves slightly lower false-discovery proportion ($\mathrm{FDP} = 0.022$ vs.\ $0.029$ at $p=100$; $0.188$ vs.\ $0.210$ at $p=500$) while using $2.3\times$--$2.7\times$ fewer unique subset evaluations and $1.7\times$--$2.1\times$ less runtime (Table~\ref{tab:runtime_comparison}). Relative to external baselines, CATS significantly outperforms TVS-BART, DART, FSTD-H, and SSLASSO across the two regimes (notably slashing Hamming distance relative to TVS-BART at $p=500$, $p = 1.1 \times 10^{-6}$), while linear-surrogate TVS-SSL suffers severe nonlinear misspecification and low recall.

\begin{table}[htbp]
\centering
\caption{Feature selection performance on Dataset~2 (multi-class classification, mean $\pm$ SD over $R=50$ replications). Best results in F1 Score and Hamming Distance are highlighted in bold.}
\label{tab:comparison_classification_main}
\small
\begin{tabular}{lcccc}
\toprule
\textbf{Method} & \textbf{Precision} & \textbf{Recall} & \textbf{F1 Score} & \textbf{Hamming Distance} \\
\midrule
\multicolumn{5}{c}{\textbf{Dataset 2 ($n=400$, $p=100$)}} \\
\midrule
CATS             & $1.0000 \pm 0.0000$ & $1.0000 \pm 0.0000$ & $\bm{1.0000 \pm 0.0000}$ & $\bm{0.00 \pm 0.00}$ \\
RS-Greedy-H      & $1.0000 \pm 0.0000$ & $1.0000 \pm 0.0000$ & $\bm{1.0000 \pm 0.0000}$ & $\bm{0.00 \pm 0.00}$ \\
FSTD-H           & $1.0000 \pm 0.0000$ & $1.0000 \pm 0.0000$ & $\bm{1.0000 \pm 0.0000}$ & $\bm{0.00 \pm 0.00}$ \\
FUSE-H           & $0.8964 \pm 0.1134$ & $0.8720 \pm 0.1386$ & $0.8717 \pm 0.0825$      & $1.26 \pm 0.80$ \\
TVS-RF (adapted) & $0.9960 \pm 0.0283$ & $0.9000 \pm 0.1294$ & $0.9404 \pm 0.0796$      & $0.52 \pm 0.68$ \\
$L_1$-Logistic   & $0.1424 \pm 0.1080$ & $1.0000 \pm 0.0000$ & $0.2388 \pm 0.1159$      & $37.36 \pm 14.74$ \\
RF               & $1.0000 \pm 0.0000$ & $0.9920 \pm 0.0396$ & $0.9956 \pm 0.0220$      & $0.04 \pm 0.20$ \\
\midrule
\multicolumn{5}{c}{\textbf{Dataset 2 ($n=300$, $p=400$)}} \\
\midrule
CATS             & $1.0000 \pm 0.0000$ & $0.9960 \pm 0.0283$ & $\bm{0.9978 \pm 0.0157}$ & $\bm{0.02 \pm 0.14}$ \\
RS-Greedy-H      & $1.0000 \pm 0.0000$ & $0.9960 \pm 0.0283$ & $\bm{0.9978 \pm 0.0157}$ & $\bm{0.02 \pm 0.14}$ \\
FSTD-H           & $1.0000 \pm 0.0000$ & $0.9280 \pm 0.1051$ & $0.9594 \pm 0.0602$      & $0.36 \pm 0.53$ \\
FUSE-H           & $0.9727 \pm 0.0845$ & $0.4000 \pm 0.1565$ & $0.5464 \pm 0.1505$      & $3.10 \pm 0.74$ \\
TVS-RF (adapted) & $0.9960 \pm 0.0283$ & $0.7560 \pm 0.2032$ & $0.8428 \pm 0.1468$      & $1.24 \pm 1.02$ \\
$L_1$-Logistic   & $0.1023 \pm 0.1475$ & $0.9960 \pm 0.0283$ & $0.1647 \pm 0.1511$      & $72.86 \pm 35.75$ \\
RF               & $0.4706 \pm 0.1369$ & $0.9920 \pm 0.0396$ & $0.6267 \pm 0.1255$      & $6.60 \pm 3.74$ \\
\bottomrule
\end{tabular}
\end{table}

Table~\ref{tab:comparison_classification_main} reports the multi-class classification results. When $n > p$, CATS, RS-Greedy-H, and FSTD-H all achieve exact support recovery across all 50 replications ($\mathrm{FDP} = 0$), whereas $L_1$-logistic regression admits heavy false positives under nonlinear class boundaries. Once $p > n$ ($n=300, p=400$), CATS and RS-Greedy-H both recover the exact support in 49 of 50 replications ($\mathrm{FDP} = 0$), with CATS requiring $2.8\times$ fewer unique subset evaluations and $1.9\times$ less runtime while significantly outperforming FSTD-H ($p = 9.6 \times 10^{-5}$) and all other baselines. Binary classification (Dataset~4), sample-size scaling, and high-dimensional scaling up to $p = 2000$ are deferred to Appendix~\ref{apdx:extra_class_results}.

\subsection{Nonlinear Friedman and Structural Stress Tests}

\begin{table}[htbp]
\centering
\caption{Feature selection performance on Dataset~3 (Friedman nonlinear regression, mean $\pm$ SD over $R=50$ replications). Best results in F1 Score and Hamming Distance are highlighted in bold.}
\label{tab:comparison_friedman}
\small
\begin{tabular}{lcccc}
\toprule
\textbf{Method} & \textbf{Precision} & \textbf{Recall} & \textbf{F1 Score} & \textbf{Hamming Distance} \\
\midrule
\multicolumn{5}{c}{\textbf{Friedman Dataset 3 ($n=500$, $p=100$)}} \\
\midrule
CATS        & $1.0000 \pm 0.0000$ & $1.0000 \pm 0.0000$ & $\bm{1.0000 \pm 0.0000}$ & $\bm{0.00 \pm 0.00}$ \\
RS-Greedy-H & $1.0000 \pm 0.0000$ & $1.0000 \pm 0.0000$ & $\bm{1.0000 \pm 0.0000}$ & $\bm{0.00 \pm 0.00}$ \\
FSTD-H      & $1.0000 \pm 0.0000$ & $1.0000 \pm 0.0000$ & $\bm{1.0000 \pm 0.0000}$ & $\bm{0.00 \pm 0.00}$ \\
FUSE-H      & $0.6583 \pm 0.2143$ & $0.7040 \pm 0.1726$ & $0.6419 \pm 0.1052$      & $4.00 \pm 1.65$ \\
TVS-BART    & $1.0000 \pm 0.0000$ & $1.0000 \pm 0.0000$ & $\bm{1.0000 \pm 0.0000}$ & $\bm{0.00 \pm 0.00}$ \\
TVS-SSL     & $1.0000 \pm 0.0000$ & $0.6400 \pm 0.1143$ & $0.7746 \pm 0.0866$      & $1.80 \pm 0.57$ \\
LASSO       & $0.3627 \pm 0.1415$ & $0.8280 \pm 0.0701$ & $0.4882 \pm 0.1383$      & $10.24 \pm 6.04$ \\
RF          & $1.0000 \pm 0.0000$ & $0.7640 \pm 0.0875$ & $0.8633 \pm 0.0593$      & $1.18 \pm 0.44$ \\
DART        & $0.9092 \pm 0.1161$ & $1.0000 \pm 0.0000$ & $0.9484 \pm 0.0673$      & $0.60 \pm 0.81$ \\
SSLASSO     & $1.0000 \pm 0.0000$ & $0.8000 \pm 0.0000$ & $0.8889 \pm 0.0000$      & $1.00 \pm 0.00$ \\
\midrule
\multicolumn{5}{c}{\textbf{Friedman Dataset 3 ($n=200$, $p=500$)}} \\
\midrule
CATS        & $0.9567 \pm 0.0738$ & $1.0000 \pm 0.0000$ & $0.9764 \pm 0.0403$      & $0.26 \pm 0.44$ \\
RS-Greedy-H & $0.9476 \pm 0.0825$ & $1.0000 \pm 0.0000$ & $0.9712 \pm 0.0456$      & $0.32 \pm 0.51$ \\
FSTD-H      & $0.9893 \pm 0.0428$ & $0.9040 \pm 0.1087$ & $0.9407 \pm 0.0643$      & $0.54 \pm 0.58$ \\
FUSE-H      & $0.9329 \pm 0.1913$ & $0.3160 \pm 0.1405$ & $0.4413 \pm 0.1379$      & $3.84 \pm 1.22$ \\
TVS-BART    & $0.9967 \pm 0.0236$ & $0.9680 \pm 0.0741$ & $\bm{0.9804 \pm 0.0423}$ & $\bm{0.18 \pm 0.39}$ \\
TVS-SSL     & $1.0000 \pm 0.0000$ & $0.5320 \pm 0.1253$ & $0.6853 \pm 0.1156$      & $2.34 \pm 0.63$ \\
LASSO       & $0.2759 \pm 0.1488$ & $0.8120 \pm 0.0480$ & $0.3911 \pm 0.1556$      & $16.62 \pm 11.45$ \\
RF          & $0.9481 \pm 0.1050$ & $0.7760 \pm 0.1188$ & $0.8454 \pm 0.0860$      & $1.40 \pm 0.81$ \\
DART        & $0.8157 \pm 0.1979$ & $0.7760 \pm 0.1791$ & $0.7872 \pm 0.1743$      & $2.14 \pm 1.85$ \\
SSLASSO     & $1.0000 \pm 0.0000$ & $0.8000 \pm 0.0000$ & $0.8889 \pm 0.0000$      & $1.00 \pm 0.00$ \\
\bottomrule
\end{tabular}
\end{table}

Table~\ref{tab:comparison_friedman} evaluates the Friedman nonlinear benchmark. At $n=500, p=100$, CATS, RS-Greedy-H, FSTD-H, and native TVS-BART achieve exact recovery on every replication, whereas linear penalties (SSLASSO, TVS-SSL) miss the symmetric quadratic term $20(x_3 - 0.5)^2$. At $n=200, p=500$, CATS maintains perfect recall across all 50 runs ($\mathrm{FDP} = 0.043$) and is statistically indistinguishable from TVS-BART ($p_{\mathrm{Holm}} = 1.00$) while running $2.9\times$ faster. Moreover, CATS significantly outperforms shared-utility RS-Greedy-H in F1 ($p = 2.9 \times 10^{-4}$; $\mathrm{FDP} = 0.043$ vs.\ $0.052$) with $3.4\times$ fewer unique evaluations and $2.4\times$ less runtime, while clearly surpassing FSTD-H, SSLASSO, RF, DART, TVS-SSL, and FUSE-H.

\begin{table}[htbp]
\centering
\caption{Structural stress tests on Dataset~5 (Redundant-Friedman with collinear proxies) and Dataset~6 (Pure-XOR two-way interactions), mean $\pm$ SD over $R=50$ replications. Best results in F1 Score and Hamming Distance are highlighted in bold.}
\label{tab:comparison_stress}
\small
\begin{tabular}{lcccc}
\toprule
\textbf{Method} & \textbf{Precision} & \textbf{Recall} & \textbf{F1 Score} & \textbf{Hamming Distance} \\
\midrule
\multicolumn{5}{c}{\textbf{Dataset 5: Redundant-Friedman ($n=300$, $p=200$)}} \\
\midrule
CATS        & $0.9867 \pm 0.0457$ & $1.0000 \pm 0.0000$ & $0.9927 \pm 0.0249$      & $0.08 \pm 0.27$ \\
RS-Greedy-H & $0.9967 \pm 0.0236$ & $1.0000 \pm 0.0000$ & $\bm{0.9982 \pm 0.0129}$ & $\bm{0.02 \pm 0.14}$ \\
FSTD-H      & $0.7107 \pm 0.0543$ & $1.0000 \pm 0.0000$ & $0.8295 \pm 0.0433$      & $2.10 \pm 0.89$ \\
FUSE-H      & $0.6031 \pm 0.2586$ & $0.5080 \pm 0.1904$ & $0.5090 \pm 0.1578$      & $5.02 \pm 2.47$ \\
TVS-BART    & $0.7933 \pm 0.1119$ & $1.0000 \pm 0.0000$ & $0.8806 \pm 0.0677$      & $1.42 \pm 0.86$ \\
TVS-SSL     & $1.0000 \pm 0.0000$ & $0.6320 \pm 0.1236$ & $0.7675 \pm 0.0954$      & $1.84 \pm 0.62$ \\
LASSO       & $0.2778 \pm 0.1316$ & $0.8120 \pm 0.0480$ & $0.3975 \pm 0.1347$      & $14.84 \pm 8.12$ \\
RF          & $0.6516 \pm 0.0301$ & $0.7560 \pm 0.0929$ & $0.6988 \pm 0.0581$      & $3.22 \pm 0.46$ \\
DART        & $0.8648 \pm 0.1362$ & $0.9920 \pm 0.0396$ & $0.9189 \pm 0.0887$      & $0.96 \pm 1.11$ \\
SSLASSO     & $0.9933 \pm 0.0471$ & $0.6320 \pm 0.1019$ & $0.7684 \pm 0.0810$      & $1.86 \pm 0.57$ \\
\midrule
\multicolumn{5}{c}{\textbf{Dataset 6: Pure-XOR Interactions ($n=400$, $p=50$)}} \\
\midrule
CATS        & $0.9600 \pm 0.1979$ & $0.5500 \pm 0.2082$ & $0.6867 \pm 0.1833$      & $1.82 \pm 0.90$ \\
RS-Greedy-H & $0.1000 \pm 0.3030$ & $0.0600 \pm 0.1927$ & $0.0733 \pm 0.2263$      & $3.80 \pm 0.81$ \\
FSTD-H      & $0.8700 \pm 0.3321$ & $0.6400 \pm 0.3356$ & $0.7133 \pm 0.3087$      & $1.52 \pm 1.37$ \\
FUSE-H      & $0.7790 \pm 0.3625$ & $0.4900 \pm 0.2573$ & $0.5679 \pm 0.2343$      & $2.60 \pm 0.99$ \\
TVS-BART    & $0.9713 \pm 0.0948$ & $0.8250 \pm 0.2328$ & $0.8729 \pm 0.1616$      & $0.82 \pm 1.04$ \\
TVS-SSL     & $0.0000 \pm 0.0000$ & $0.0000 \pm 0.0000$ & $0.0000 \pm 0.0000$      & $4.00 \pm 0.00$ \\
LASSO       & $0.0863 \pm 0.2134$ & $0.1000 \pm 0.1890$ & $0.0731 \pm 0.1360$      & $5.80 \pm 3.87$ \\
RF          & $0.9533 \pm 0.0992$ & $0.9850 \pm 0.0784$ & $\bm{0.9649 \pm 0.0782}$ & $\bm{0.30 \pm 0.65}$ \\
DART        & $0.8055 \pm 0.2281$ & $0.8050 \pm 0.2639$ & $0.7800 \pm 0.2106$      & $1.76 \pm 1.72$ \\
SSLASSO     & $0.0000 \pm 0.0000$ & $0.0000 \pm 0.0000$ & $0.0000 \pm 0.0000$      & $4.00 \pm 0.00$ \\
\bottomrule
\end{tabular}
\end{table}

Table~\ref{tab:comparison_stress} sharply separates the competing architectures. On Redundant-Friedman (Dataset~5), both CATS ($46/50$ exact recoveries, $\mathrm{FDP} = 0.013$) and RS-Greedy-H ($49/50$, $\mathrm{FDP} = 0.003$; difference not significant, $p_{\mathrm{Holm}} = 0.91$) decisively outperform every external competitor---including DART ($p = 5.6 \times 10^{-5}$), TVS-BART, SSLASSO, TVS-SSL, and utility-matched FSTD-H---while CATS requires $4.7\times$ fewer unique evaluations than RS-Greedy-H (Table~\ref{tab:ablation_budget}). On Pure-XOR (Dataset~6), by contrast, myopic stepwise search fails catastrophically despite sharing CATS's exact interaction-aware utility: RS-Greedy-H collapses completely, whereas CATS's bounded speculative lookahead delivers nearly tenfold higher F1 ($\mathrm{FDP} = 0.020$; paired Wilcoxon $p = 3.8 \times 10^{-10}$ vs.\ RS-Greedy-H). Linear shrinkage baselines fail entirely, while full-feature tree ensembles (RF, TVS-BART, DART) retain a clear advantage on low-dimensional pure-XOR landscapes by jointly partitioning interacting coordinates in a single pass. Across Datasets~1--6, the RS-Greedy-H control confirms that while the hierarchical utility drives strong additive and collinear accuracy, CATS's bandit search, speculative lookahead, and counterfactual credit architecture provide the $2.3\times$--$4.7\times$ evaluation savings at high $p$, significantly higher accuracy on high-dimensional D3 and D4, and decisive gains on pure interactions.

\subsection{Ablation Studies, Credit-Assignment Diagnostics, and Single-Threaded Efficiency}
\label{subsec:ablation_runtime}

All ablation and wall-clock runtime benchmarks in this subsection were executed sequentially on an unloaded workstation (8-core Hygon C86 3250 CPU; full software versions in Appendix~\ref{apdx:hyperparams}) with BLAS and OpenMP threads pinned to one to ensure clean single-threaded timing.

\subsubsection{Dual Early-Stopping and Coverage-Gate Ablation}

\begin{table}[htbp]
\centering
\caption{Ablation of dimension-scaled within-episode patience ($H$), coverage-gated across-episode patience ($P$), and minimum pull coverage ($m_{\min}$) under single-threaded execution (mean $\pm$ SD; $R=15$ on D1, $R=10$ on D3 and D2; budgets $K=150$ on D1 and $K=200$ on D3/D2). When $H$ is disabled, episodes use a fixed probe cap $T_{\mathrm{probe}}=25$. Best results in F1 Score, Hamming Distance, Episodes, Unique Evals, and Time are highlighted in bold.}
\label{tab:ablation_es}
\adjustbox{max width=\textwidth}{%
\small
\begin{tabular}{llccccc}
\toprule
\textbf{Dataset} & \textbf{Variant} & \textbf{F1 Score} & \textbf{Hamming Dist.} & \textbf{Episodes} & \textbf{Unique Evals} & \textbf{Time (s)} \\
\midrule
\multirow{5}{*}{\begin{tabular}[c]{@{}l@{}}Dataset 1\\($n=500, p=100$)\end{tabular}}
& Full CATS ($m_{\min}=2$)                 & $\bm{0.9033 \pm 0.1027}$ & $\bm{0.87 \pm 0.92}$ & $67.9 \pm 9.2$       & $733.3 \pm 83.4$       & $1.44 \pm 0.22$ \\
& No Coverage ($m_{\min}=0$)               & $0.8806 \pm 0.1016$      & $1.07 \pm 0.88$      & $64.3 \pm 21.1$      & $\bm{692.7 \pm 173.8}$ & $\bm{1.29 \pm 0.38}$ \\
& Within-Only ($P=\infty$)                 & $0.8973 \pm 0.0992$      & $0.93 \pm 0.88$      & $150.0 \pm 0.0$      & $1080.1 \pm 76.0$      & $2.36 \pm 0.26$ \\
& Across-Only ($T_{\mathrm{probe}}=25$)    & $0.8973 \pm 0.0992$      & $0.93 \pm 0.88$      & $\bm{42.9 \pm 4.0}$  & $1092.0 \pm 122.4$     & $2.46 \pm 0.39$ \\
& No ES ($T_{\mathrm{probe}}=25, P=\infty$)& $0.8973 \pm 0.0992$      & $0.93 \pm 0.88$      & $150.0 \pm 0.0$      & $2800.1 \pm 112.9$     & $6.82 \pm 0.68$ \\
\midrule
\multirow{5}{*}{\begin{tabular}[c]{@{}l@{}}Friedman D3\\($n=200, p=500$)\end{tabular}}
& Full CATS ($m_{\min}=2$)                 & $\bm{0.9727 \pm 0.0439}$ & $\bm{0.30 \pm 0.48}$ & $118.2 \pm 3.1$      & $2439.5 \pm 129.1$     & $4.17 \pm 0.20$ \\
& No Coverage ($m_{\min}=0$)               & $0.9707 \pm 0.0475$      & $\bm{0.30 \pm 0.48}$ & $\bm{67.1 \pm 11.1}$ & $\bm{1684.5 \pm 219.4}$& $\bm{2.38 \pm 0.44}$ \\
& Within-Only ($P=\infty$)                 & $0.9636 \pm 0.0469$      & $0.40 \pm 0.52$      & $200.0 \pm 0.0$      & $3202.6 \pm 218.0$     & $6.16 \pm 0.23$ \\
& Across-Only ($T_{\mathrm{probe}}=25$)    & $0.9636 \pm 0.0469$      & $0.40 \pm 0.52$      & $91.7 \pm 7.1$       & $2777.3 \pm 262.6$     & $4.92 \pm 0.46$ \\
& No ES ($T_{\mathrm{probe}}=25, P=\infty$)& $0.9636 \pm 0.0469$      & $0.40 \pm 0.52$      & $200.0 \pm 0.0$      & $4372.1 \pm 229.6$     & $8.69 \pm 0.34$ \\
\midrule
\multirow{5}{*}{\begin{tabular}[c]{@{}l@{}}Dataset 2\\($n=300, p=400$)\end{tabular}}
& Full CATS ($m_{\min}=2$)                 & $\bm{1.0000 \pm 0.0000}$ & $\bm{0.00 \pm 0.00}$ & $113.4 \pm 4.7$      & $2045.1 \pm 109.3$     & $4.54 \pm 0.18$ \\
& No Coverage ($m_{\min}=0$)               & $0.9667 \pm 0.0537$      & $0.30 \pm 0.48$      & $\bm{62.7 \pm 16.2}$ & $\bm{1352.1 \pm 286.5}$& $\bm{2.53 \pm 0.62}$ \\
& Within-Only ($P=\infty$)                 & $\bm{1.0000 \pm 0.0000}$ & $\bm{0.00 \pm 0.00}$ & $200.0 \pm 0.0$      & $2783.6 \pm 146.7$     & $7.05 \pm 0.20$ \\
& Across-Only ($T_{\mathrm{probe}}=25$)    & $\bm{1.0000 \pm 0.0000}$ & $\bm{0.00 \pm 0.00}$ & $77.1 \pm 2.1$       & $2295.1 \pm 173.3$     & $5.37 \pm 0.24$ \\
& No ES ($T_{\mathrm{probe}}=25, P=\infty$)& $\bm{1.0000 \pm 0.0000}$ & $\bm{0.00 \pm 0.00}$ & $200.0 \pm 0.0$      & $4276.0 \pm 173.9$     & $11.65 \pm 0.23$ \\
\bottomrule
\end{tabular}%
}
\end{table}

Table~\ref{tab:ablation_es} verifies each component of the coverage-aware dual early-stopping rule. Relative to the conservative fixed-horizon \texttt{No ES} baseline ($T_{\mathrm{probe}}=25, P=\infty$), combining both within-episode and across-episode stopping reduces unique subset evaluations by $44\%$--$74\%$ and accelerates runtime by $2.1\times$--$4.7\times$ while achieving the highest F1 score and lowest Hamming distance on all three datasets. Note that \texttt{Within-Only}, \texttt{Across-Only}, and \texttt{No ES} exhibit identical four-decimal F1 and Hamming scores on each dataset because under matched data seeds all three converge to the exact same terminal thresholded subset once coverage is complete; by contrast, removing the coverage gate ($m_{\min}=0$) triggers premature stopping on high-dimensional Dataset~2 and Dataset~1, degrading accuracy.

\subsubsection{Decoupled Mechanism, Utility, Composite-Proxy, and TD-Collapse Diagnostics}

\begin{table}[htbp]
\centering
\caption{Decoupled factorial ablation of (a) credit assignment (\texttt{CF} vs.\ \texttt{Immediate} vs.\ \texttt{TD-Error}), lookahead window ($W \in \{1, 5\}$), and optional $Q$-guidance ($\lambda_Q = 0.25$ vs.\ default $\lambda_Q = 0$) ($R=20$), and (b) subset utility estimators ($R=15$ on D3/D1, $R=20$ on Pure-XOR D6, $R=5$ on D2), mean $\pm$ SD under single-threaded execution. Best results in F1 Score, Hamming Distance, Unique Evals, and Time are highlighted in bold.}
\label{tab:ablation_mech_util}
\adjustbox{max width=\textwidth}{%
\scriptsize
\begin{tabular}{llcccccc}
\toprule
\textbf{Dataset} & \textbf{Variant} & \textbf{Precision} & \textbf{Recall} & \textbf{F1 Score} & \textbf{Hamming Dist.} & \textbf{Unique Evals} & \textbf{Time (s)} \\
\midrule
\multicolumn{8}{c}{\textbf{(a) Decoupled Factorial Mechanism Ablation (Credit $\times$ Lookahead $W$ $\times$ Optional $\lambda_Q$)}} \\
\midrule
\multirow{7}{*}{\begin{tabular}[c]{@{}l@{}}Dataset 1\\($n=200, p=500$)\end{tabular}}
& Full CATS (CF, $W=5$)              & $0.7708 \pm 0.2431$ & $0.3500 \pm 0.1277$ & $0.4752 \pm 0.1536$      & $3.80 \pm 1.06$      & $2796 \pm 405$ & $4.13 \pm 0.53$ \\
& With $Q$-Guidance ($\lambda_Q=0.25$)& $0.7583 \pm 0.2371$ & $0.3500 \pm 0.1433$ & $0.4720 \pm 0.1639$      & $3.80 \pm 1.06$      & $2993 \pm 646$ & $4.57 \pm 1.02$ \\
& Counterfactual ($W=1$)             & $0.7708 \pm 0.2431$ & $0.3500 \pm 0.1277$ & $0.4752 \pm 0.1536$      & $3.80 \pm 1.06$      & $\bm{1543 \pm 238}$ & $\bm{2.35 \pm 0.35}$ \\
& Immediate ($W=5$)                  & $0.7717 \pm 0.2647$ & $0.3800 \pm 0.1281$ & $0.4951 \pm 0.1437$      & $3.85 \pm 1.18$      & $3050 \pm 424$ & $4.62 \pm 0.63$ \\
& Immediate ($W=1$)                  & $0.7842 \pm 0.2570$ & $0.3900 \pm 0.1373$ & $\bm{0.5062 \pm 0.1481}$ & $\bm{3.75 \pm 1.16}$ & $1591 \pm 315$ & $2.55 \pm 0.44$ \\
& TD-Error ($W=5$)                   & $0.7375 \pm 0.2422$ & $0.3500 \pm 0.1433$ & $0.4661 \pm 0.1598$      & $3.90 \pm 1.07$      & $2867 \pm 303$ & $4.29 \pm 0.55$ \\
& TD-Error ($W=1$)                   & $0.7375 \pm 0.2422$ & $0.3500 \pm 0.1433$ & $0.4661 \pm 0.1598$      & $3.90 \pm 1.07$      & $1563 \pm 183$ & $2.41 \pm 0.31$ \\
\midrule
\multirow{7}{*}{\begin{tabular}[c]{@{}l@{}}Redundant D5\\($n=300, p=200$)\end{tabular}}
& Full CATS (CF, $W=5$)              & $0.9833 \pm 0.0513$ & $1.0000 \pm 0.0000$ & $\bm{0.9909 \pm 0.0280}$ & $\bm{0.10 \pm 0.31}$ & $1025 \pm 52$ & $1.84 \pm 0.09$ \\
& With $Q$-Guidance ($\lambda_Q=0.25$)& $0.9833 \pm 0.0513$ & $1.0000 \pm 0.0000$ & $\bm{0.9909 \pm 0.0280}$ & $\bm{0.10 \pm 0.31}$ & $1024 \pm 59$ & $1.92 \pm 0.10$ \\
& Counterfactual ($W=1$)             & $0.9833 \pm 0.0513$ & $1.0000 \pm 0.0000$ & $\bm{0.9909 \pm 0.0280}$ & $\bm{0.10 \pm 0.31}$ & $\bm{491 \pm 55}$ & $\bm{0.80 \pm 0.09}$ \\
& Immediate ($W=5$)                  & $0.9833 \pm 0.0513$ & $1.0000 \pm 0.0000$ & $\bm{0.9909 \pm 0.0280}$ & $\bm{0.10 \pm 0.31}$ & $1039 \pm 57$ & $1.88 \pm 0.10$ \\
& Immediate ($W=1$)                  & $0.9833 \pm 0.0513$ & $1.0000 \pm 0.0000$ & $\bm{0.9909 \pm 0.0280}$ & $\bm{0.10 \pm 0.31}$ & $498 \pm 49$ & $0.82 \pm 0.09$ \\
& TD-Error ($W=5$)                   & $0.9900 \pm 0.0447$ & $0.9700 \pm 0.0733$ & $0.9789 \pm 0.0542$      & $0.20 \pm 0.52$      & $1777 \pm 324$ & $2.82 \pm 0.60$ \\
& TD-Error ($W=1$)                   & $0.9900 \pm 0.0447$ & $0.9700 \pm 0.0733$ & $0.9789 \pm 0.0542$      & $0.20 \pm 0.52$      & $978 \pm 141$ & $1.42 \pm 0.24$ \\
\midrule
\multirow{7}{*}{\begin{tabular}[c]{@{}l@{}}Pure-XOR D6\\($n=400, p=50$)\end{tabular}}
& Full CATS (CF, $W=5$)              & $0.9000 \pm 0.3078$ & $0.5000 \pm 0.2294$ & $\bm{0.6333 \pm 0.2394}$ & $\bm{2.05 \pm 1.05}$ & $693 \pm 269$ & $0.98 \pm 0.40$ \\
& With $Q$-Guidance ($\lambda_Q=0.25$)& $0.9000 \pm 0.3078$ & $0.5000 \pm 0.2294$ & $\bm{0.6333 \pm 0.2394}$ & $\bm{2.05 \pm 1.05}$ & $669 \pm 244$ & $0.96 \pm 0.36$ \\
& Counterfactual ($W=1$)             & $0.1000 \pm 0.3078$ & $0.0500 \pm 0.1539$ & $0.0667 \pm 0.2052$      & $3.90 \pm 0.72$      & $\bm{63 \pm 26}$ & $\bm{0.18 \pm 0.03}$ \\
& Immediate ($W=5$)                  & $0.8833 \pm 0.3111$ & $0.5000 \pm 0.2294$ & $0.6286 \pm 0.2396$      & $2.10 \pm 1.07$      & $701 \pm 260$ & $0.99 \pm 0.37$ \\
& Immediate ($W=1$)                  & $0.1000 \pm 0.3078$ & $0.0500 \pm 0.1539$ & $0.0667 \pm 0.2052$      & $3.90 \pm 0.72$      & $\bm{63 \pm 26}$ & $\bm{0.18 \pm 0.03}$ \\
& TD-Error ($W=5$)                   & $0.8833 \pm 0.3111$ & $0.5000 \pm 0.2294$ & $0.6286 \pm 0.2396$      & $2.10 \pm 1.07$      & $699 \pm 263$ & $0.99 \pm 0.38$ \\
& TD-Error ($W=1$)                   & $0.1000 \pm 0.3078$ & $0.0500 \pm 0.1539$ & $0.0667 \pm 0.2052$      & $3.90 \pm 0.72$      & $\bm{63 \pm 25}$ & $\bm{0.18 \pm 0.02}$ \\
\midrule
\multirow{7}{*}{\begin{tabular}[c]{@{}l@{}}Dataset 2\\($n=300, p=400$)\end{tabular}}
& Full CATS (CF, $W=5$)              & $1.0000 \pm 0.0000$ & $0.9900 \pm 0.0447$ & $\bm{0.9944 \pm 0.0248}$ & $\bm{0.05 \pm 0.22}$ & $1997 \pm 120$ & $4.51 \pm 0.22$ \\
& With $Q$-Guidance ($\lambda_Q=0.25$)& $1.0000 \pm 0.0000$ & $0.9900 \pm 0.0447$ & $\bm{0.9944 \pm 0.0248}$ & $\bm{0.05 \pm 0.22}$ & $2045 \pm 117$ & $4.66 \pm 0.22$ \\
& Counterfactual ($W=1$)             & $1.0000 \pm 0.0000$ & $0.9900 \pm 0.0447$ & $\bm{0.9944 \pm 0.0248}$ & $\bm{0.05 \pm 0.22}$ & $988 \pm 115$ & $1.98 \pm 0.20$ \\
& Immediate ($W=5$)                  & $1.0000 \pm 0.0000$ & $0.9900 \pm 0.0447$ & $\bm{0.9944 \pm 0.0248}$ & $\bm{0.05 \pm 0.22}$ & $1995 \pm 118$ & $4.48 \pm 0.20$ \\
& Immediate ($W=1$)                  & $1.0000 \pm 0.0000$ & $0.9900 \pm 0.0447$ & $\bm{0.9944 \pm 0.0248}$ & $\bm{0.05 \pm 0.22}$ & $\bm{986 \pm 114}$ & $\bm{1.97 \pm 0.20}$ \\
& TD-Error ($W=5$)                   & $1.0000 \pm 0.0000$ & $0.8800 \pm 0.1508$ & $0.9292 \pm 0.0921$      & $0.60 \pm 0.75$      & $2633 \pm 355$ & $5.01 \pm 0.87$ \\
& TD-Error ($W=1$)                   & $1.0000 \pm 0.0000$ & $0.8800 \pm 0.1508$ & $0.9292 \pm 0.0921$      & $0.60 \pm 0.75$      & $1398 \pm 182$ & $2.48 \pm 0.40$ \\
\midrule
\multicolumn{8}{c}{\textbf{(b) Subset Utility Estimator Ablation}} \\
\midrule
\multirow{4}{*}{\begin{tabular}[c]{@{}l@{}}Friedman D3\\($n=200, p=500$)\end{tabular}}
& Hierarchical EBIC     & $0.9556 \pm 0.0763$ & $1.0000 \pm 0.0000$ & $\bm{0.9758 \pm 0.0416}$ & $\bm{0.27 \pm 0.46}$ & $\bm{2456 \pm 138}$ & $4.72 \pm 0.24$ \\
& Poly2 EBIC            & $0.9556 \pm 0.0763$ & $1.0000 \pm 0.0000$ & $\bm{0.9758 \pm 0.0416}$ & $\bm{0.27 \pm 0.46}$ & $2461 \pm 123$      & $2.84 \pm 0.11$ \\
& Linear EBIC           & $0.8978 \pm 0.1178$ & $0.8000 \pm 0.0000$ & $0.8426 \pm 0.0543$      & $1.53 \pm 0.64$      & $2522 \pm 371$      & $\bm{1.77 \pm 0.25}$ \\
& Legacy Linear CV      & $0.5528 \pm 0.1227$ & $0.8000 \pm 0.0000$ & $0.6465 \pm 0.0872$      & $4.60 \pm 1.80$      & $3218 \pm 658$      & $7.32 \pm 1.78$ \\
\midrule
\multirow{4}{*}{\begin{tabular}[c]{@{}l@{}}Dataset 1\\($n=500, p=100$)\end{tabular}}
& Hierarchical EBIC     & $0.9700 \pm 0.0797$ & $0.8533 \pm 0.1407$ & $\bm{0.9033 \pm 0.1027}$ & $\bm{0.87 \pm 0.92}$ & $\bm{733 \pm 83}$ & $1.54 \pm 0.19$ \\
& Poly2 EBIC            & $0.9567 \pm 0.0904$ & $0.8533 \pm 0.1407$ & $0.8974 \pm 0.1061$      & $0.93 \pm 0.96$      & $736 \pm 83$      & $0.83 \pm 0.09$ \\
& Linear EBIC           & $0.9567 \pm 0.0904$ & $0.8533 \pm 0.1407$ & $0.8974 \pm 0.1061$      & $0.93 \pm 0.96$      & $736 \pm 83$      & $\bm{0.46 \pm 0.05}$ \\
& Legacy Linear CV      & $0.8332 \pm 0.1586$ & $0.9067 \pm 0.1280$ & $0.8597 \pm 0.1179$      & $1.53 \pm 1.30$      & $751 \pm 107$     & $1.81 \pm 0.25$ \\
\midrule
\multirow{4}{*}{\begin{tabular}[c]{@{}l@{}}Pure-XOR D6\\($n=400, p=50$)\end{tabular}}
& Hierarchical EBIC     & $0.9000 \pm 0.3078$ & $0.5000 \pm 0.2294$ & $\bm{0.6333 \pm 0.2394}$ & $\bm{2.05 \pm 1.05}$ & $\bm{693 \pm 269}$ & $1.13 \pm 0.45$ \\
& Poly2 EBIC            & $0.1000 \pm 0.3078$ & $0.0250 \pm 0.0769$ & $0.0400 \pm 0.1231$      & $4.00 \pm 0.46$      & $1034 \pm 375$     & $1.04 \pm 0.38$ \\
& Linear EBIC           & $0.0500 \pm 0.2236$ & $0.0125 \pm 0.0559$ & $0.0200 \pm 0.0894$      & $4.00 \pm 0.32$      & $1124 \pm 284$     & $\bm{0.65 \pm 0.17}$ \\
& Legacy Linear CV      & $0.0500 \pm 0.2236$ & $0.0125 \pm 0.0559$ & $0.0200 \pm 0.0894$      & $4.05 \pm 0.39$      & $1078 \pm 337$     & $2.15 \pm 0.67$ \\
\midrule
\multirow{3}{*}{\begin{tabular}[c]{@{}l@{}}Dataset 2\\($n=300, p=400$)\end{tabular}}
& Hierarchical EBIC     & $1.0000 \pm 0.0000$ & $1.0000 \pm 0.0000$ & $\bm{1.0000 \pm 0.0000}$ & $\bm{0.00 \pm 0.00}$ & $2068 \pm 114$     & $4.99 \pm 0.17$ \\
& Linear EBIC           & $1.0000 \pm 0.0000$ & $1.0000 \pm 0.0000$ & $\bm{1.0000 \pm 0.0000}$ & $\bm{0.00 \pm 0.00}$ & $\bm{2026 \pm 99}$ & $\bm{1.72 \pm 0.07}$ \\
& Legacy $L_1$-Log.\ CV & $0.9667 \pm 0.0745$ & $0.8800 \pm 0.1095$ & $0.9152 \pm 0.0482$      & $0.80 \pm 0.45$      & $2183 \pm 205$     & $38.38 \pm 3.71$ \\
\bottomrule
\end{tabular}%
}
\end{table}

\begin{figure}[htbp]
\centering
\includegraphics[width=0.92\textwidth]{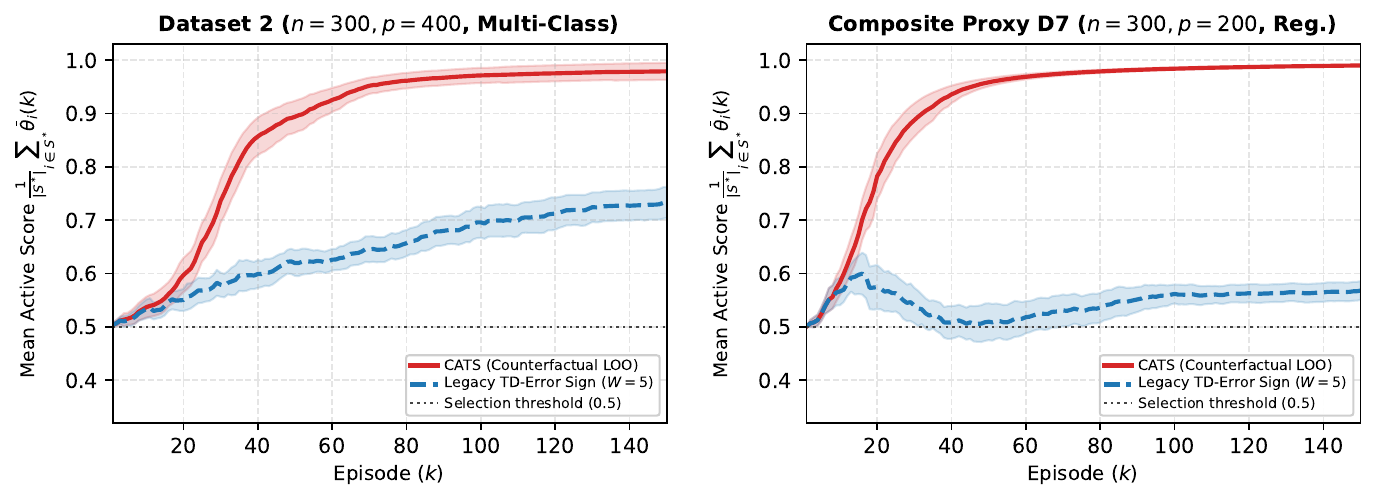}
\caption{Empirical inclusion score trajectories of true active features across episodes: $\frac{1}{|\mathcal{S}^*|}\sum_{i\in\mathcal{S}^*}\bar{\theta}_i(k)$ (mean $\pm 1.96\,\mathrm{SE}$ over all $R=20$ replications). Under \texttt{CATS (CF)}, true active scores climb smoothly toward $1.0$ ($0.979$ on D2 and $0.990$ on D7 at episode 150); under \texttt{TD-Error}, tabular $V(s)$ convergence erodes positive TD feedback and stalls active scores at $0.733$ (D2) and $0.568$ (D7).}
\label{fig:td_collapse}
\end{figure}

Table~\ref{tab:ablation_mech_util} disentangles each algorithmic factor. In Panel~(a), holding credit assignment fixed isolates the \textbf{lookahead effect} ($W=5$ vs.\ $W=1$): bounded lookahead lifts Pure-XOR F1 nearly tenfold across all credit modes at roughly twice the subset evaluations, whereas on non-XOR tasks (D1, D2, D5), $W=1$ matches $W=5$ accuracy at half the evaluation cost---confirming that $W>1$ functions specifically as an interaction-discovery mechanism. Enabling optional $Q$-guidance ($\lambda_Q = 0.25$) yields no accuracy gain across all four benchmarks because the unscaled logistic transform maps typical small EBIC utilities into a narrow band near $0.5$, supporting the parsimonious omission of $V(s)$. Holding $W$ fixed isolates \textbf{TD signal erosion}: replacing counterfactual LOO with \texttt{TD-Error} inflates Hamming distance twelvefold on Dataset~2 and doubles it on D5 while increasing unique evaluations by $32\%$--$73\%$. Figure~\ref{fig:td_collapse} illustrates this mechanism across all $R=20$ replications: under \texttt{Counterfactual} LOO, the mean active-feature inclusion score climbs smoothly toward $1.0$, whereas under \texttt{TD-Error} value convergence suppresses positive TD residuals and stalls active scores near the $0.5$ threshold on D7 ($0.568$) and well below convergence on D2 ($0.733$).

In Panel~(b), closed-form \texttt{Hierarchical EBIC} leads or ties for first across all four benchmarks. The gap is widest on Pure-XOR D6, where additive quadratic and linear utilities collapse while \texttt{Hierarchical EBIC} lifts F1 to $0.6333$; on multi-class Dataset~2, it also attains exact recovery while running $7.7\times$ faster than 5-fold $L_1$-logistic cross-validation.

\begin{table}[htbp]
\centering
\caption{Composite Multi-Parent Proxy Trap (Dataset~7, $n=300, p=200$, $R=50$ replications), isolating counterfactual LOO credit assignment (\texttt{CF}) from forward-only \texttt{Immediate} and \texttt{TD-Error} credit, alongside shared-utility \texttt{RS-Greedy-H} and native \texttt{TVS-SSL}. ``Decoys'' reports the mean number of composite decoy proxies $\{x_5, x_6\}$ falsely selected (ideal: $0$). Best overall results in F1 Score, Hamming Distance, and Decoys are highlighted in bold.}
\label{tab:composite_proxy}
\adjustbox{max width=\textwidth}{%
\small
\begin{tabular}{lcccccc}
\toprule
\textbf{Method / Credit Variant} & \textbf{Precision} & \textbf{Recall} & \textbf{F1 Score} & \textbf{Hamming Dist.} & \textbf{Decoys} & \textbf{Unique Evals} \\
\midrule
CATS (CF, $W=5$)  & $0.9213 \pm 0.1032$ & $1.0000 \pm 0.0000$ & $0.9560 \pm 0.0581$      & $0.40 \pm 0.53$      & $0.24 \pm 0.48$      & $1125 \pm 146$ \\
Immediate ($W=5$) & $0.8554 \pm 0.1250$ & $1.0000 \pm 0.0000$ & $0.9172 \pm 0.0740$      & $0.78 \pm 0.74$      & $0.64 \pm 0.63$      & $1130 \pm 157$ \\
TD-Error ($W=5$)  & $0.7538 \pm 0.1919$ & $0.8550 \pm 0.2530$ & $0.7907 \pm 0.2051$      & $1.70 \pm 1.47$      & $1.10 \pm 0.76$      & $2184 \pm 566$ \\
\midrule
CATS (CF, $W=1$)  & $0.9213 \pm 0.1032$ & $1.0000 \pm 0.0000$ & $0.9560 \pm 0.0581$      & $0.40 \pm 0.53$      & $0.24 \pm 0.48$      & $559 \pm 105$ \\
Immediate ($W=1$) & $0.8514 \pm 0.1234$ & $1.0000 \pm 0.0000$ & $0.9150 \pm 0.0731$      & $0.80 \pm 0.73$      & $0.66 \pm 0.63$      & $569 \pm 115$ \\
TD-Error ($W=1$)  & $0.7770 \pm 0.1848$ & $0.9000 \pm 0.2259$ & $0.8272 \pm 0.1931$      & $1.44 \pm 1.42$      & $1.02 \pm 0.77$      & $1175 \pm 264$ \\
\midrule
RS-Greedy-H       & $0.9640 \pm 0.0776$ & $1.0000 \pm 0.0000$ & $\bm{0.9800 \pm 0.0431}$ & $\bm{0.18 \pm 0.39}$ & $\bm{0.02 \pm 0.14}$ & $4167 \pm 423$ \\
TVS-SSL           & $0.6467 \pm 0.3774$ & $0.5800 \pm 0.3828$ & $0.6086 \pm 0.3783$      & $2.52 \pm 2.30$      & $0.84 \pm 0.77$      & --- \\
\bottomrule
\end{tabular}%
}
\end{table}

On Dataset~5, safe committed transitions already block most single-parent proxies because each proxy is marginally weaker than its parent predictor, explaining why \texttt{Immediate} matches \texttt{CF} in Table~\ref{tab:ablation_mech_util}. Table~\ref{tab:composite_proxy} removes that shield via the Composite Multi-Parent Proxy Trap (Dataset~7, $R=50$), where composite decoys correlate more strongly with $y$ than any single true covariate and therefore enter $s_{\mathrm{com}}$ first. Once the true parent covariates join $s_{\mathrm{com}}$, episodic counterfactual LOO identifies the decoys as conditionally redundant: at identical evaluation cost, \texttt{CATS (CF)} cuts false decoy selection by $62.5\%$ relative to \texttt{Immediate} ($p = 1.8 \times 10^{-4}$ for decoys, $p = 2.4 \times 10^{-4}$ for F1) and substantially surpasses \texttt{TD-Error} ($p = 1.1 \times 10^{-6}$) and native \texttt{TVS-SSL}, with the same margin persisting at $W=1$. Exhaustive backward pruning in \texttt{RS-Greedy-H} achieves the lowest decoy rate on this linear-additive trap, but at $3.7\times$--$7.4\times$ higher subset-evaluation cost.

\subsubsection{Single-Threaded Wall-Clock Runtime Comparison}

\begin{table}[htbp]
\centering
\caption{Single-threaded unloaded wall-clock runtime in seconds (mean $\pm$ SD; $R=10$ on all synthetic datasets and LSVT Voice, $R=8$ on PAH and Tecator NIR, $R=5$ on Madelon) with paired TVS-BART/TVS-RF over CATS speedup ratios and 95\% bootstrap CIs. Fastest runtime per dataset is highlighted in bold.}
\label{tab:runtime_comparison}
\adjustbox{max width=\textwidth}{%
\scriptsize
\begin{tabular}{l@{\hspace{4pt}}c@{\hspace{4pt}}c@{\hspace{4pt}}c@{\hspace{4pt}}c@{\hspace{4pt}}c@{\hspace{4pt}}c@{\hspace{4pt}}c@{\hspace{4pt}}c@{\hspace{4pt}}c@{\hspace{4pt}}c@{\hspace{4pt}}c}
\toprule
\textbf{Dataset} & \textbf{CATS} & \textbf{RS-Grd-H} & \textbf{FSTD-H} & \textbf{FUSE-H} & \textbf{TVS-B/RF} & \textbf{TVS-SSL} & \textbf{LASSO/$L_1$} & \textbf{RF} & \textbf{DART} & \textbf{SSLASSO} & \textbf{TVS/CATS [95\% CI]} \\
\midrule
D1 ($500, 100$)   & $1.43 \pm 0.19$ & $2.95 \pm 1.02$ & $3.45 \pm 0.24$ & $0.52 \pm 0.03$ & $32.66 \pm 17.18$ & $0.17 \pm 0.02$ & $0.71 \pm 0.12$ & $1.67 \pm 0.10$ & $3.76 \pm 0.08$ & $\bm{0.10 \pm 0.01}$ & $22.9\times$ [$16.8, 29.9$] \\
D1 ($200, 500$)   & $4.11 \pm 0.43$ & $7.00 \pm 2.62$ & $2.01 \pm 0.12$ & $\bm{0.57 \pm 0.02}$ & $40.14 \pm 12.77$ & $1.20 \pm 0.32$ & $11.90 \pm 2.14$ & $2.46 \pm 0.11$ & $3.48 \pm 0.11$ & $3.40 \pm 0.46$ & $9.8\times$ [$8.1, 11.7$] \\
D2 ($400, 100$)   & $1.38 \pm 0.07$ & $2.40 \pm 0.21$ & $2.57 \pm 0.14$ & $0.65 \pm 0.03$ & $21.11 \pm 10.15$ & --- & $0.79 \pm 0.07$ & $\bm{0.55 \pm 0.03}$ & --- & --- & $15.3\times$ [$11.5, 19.5$] \\
D2 ($300, 400$)   & $4.56 \pm 0.23$ & $8.80 \pm 1.67$ & $2.04 \pm 0.13$ & $0.71 \pm 0.04$ & $23.55 \pm 10.37$ & --- & $1.02 \pm 0.10$ & $\bm{0.68 \pm 0.03}$ & --- & --- & $5.2\times$ [$3.9, 6.6$] \\
D3 ($200, 500$)   & $4.19 \pm 0.21$ & $10.07 \pm 1.64$ & $1.50 \pm 0.07$ & $0.59 \pm 0.03$ & $12.15 \pm 2.19$ & $\bm{0.44 \pm 0.04}$ & $0.86 \pm 0.10$ & $2.48 \pm 0.05$ & $3.60 \pm 0.08$ & $0.92 \pm 0.42$ & $2.9\times$ [$2.6, 3.2$] \\
\midrule
Madelon ($2600, 500$)   & $12.15 \pm 1.89$ & $20.96 \pm 3.45$ & $2.20 \pm 0.14$ & $\bm{0.73 \pm 0.03}$ & $97.62 \pm 11.29$ & --- & $46.79 \pm 0.89$ & $4.78 \pm 0.11$ & --- & --- & $8.0\times$ [$6.6, 9.7$] \\
LSVT ($126, 307$)       & $2.91 \pm 0.54$  & $3.13 \pm 0.77$  & $1.78 \pm 0.07$ & $0.51 \pm 0.02$ & $32.10 \pm 3.79$  & --- & $\bm{0.10 \pm 0.00}$ & $0.29 \pm 0.01$ & --- & --- & $11.0\times$ [$9.6, 12.7$] \\
PAH ($80, 112$)         & $1.86 \pm 0.55$  & $1.38 \pm 0.26$  & $2.45 \pm 0.16$ & $0.47 \pm 0.04$ & $54.60 \pm 8.27$  & $0.54 \pm 0.08$ & $2.96 \pm 0.10$ & $\bm{0.34 \pm 0.03}$ & $2.46 \pm 0.09$ & $1.08 \pm 0.04$ & $29.4\times$ [$23.1, 37.1$] \\
Tecator ($240, 100$)    & $3.19 \pm 0.90$  & $4.72 \pm 0.42$  & $4.96 \pm 0.13$ & $0.49 \pm 0.02$ & $68.79 \pm 12.10$ & $1.20 \pm 0.22$ & $2.79 \pm 0.06$ & $0.70 \pm 0.03$ & $3.17 \pm 0.07$ & $\bm{0.20 \pm 0.02}$ & $21.6\times$ [$15.9, 28.0$] \\
\bottomrule
\end{tabular}%
}
\par\vspace{3pt}\noindent\parbox{\textwidth}{\footnotesize Note: ``TVS-B/RF'' reports official native TVS-BART on regression and TVS-RF (adapted) on classification; ``RS-Grd-H'' abbreviates RS-Greedy-H; ``---'' denotes regression-only methods. Native R baselines report internal R \texttt{proc.time()} excluding subprocess startup and I/O (giving conservative lower bounds on TVS/CATS speedups). On Madelon ($n=2600$), RL/TVS methods use $K=200$ and the shared utility subsamples $n_{\mathrm{eff}}=2000$. Detailed unique evaluation counts across all nine benchmarks are archived in the public repository.}
\end{table}

Table~\ref{tab:runtime_comparison} compares single-threaded wall-clock runtimes across all nine synthetic and real-world benchmarks. CATS is $2.9\times$--$29.4\times$ faster than native TVS-BART on regression and $5.2\times$--$15.3\times$ faster than adapted TVS-RF on classification (with all 95\% bootstrap CIs strictly above $1$). Against shared-utility RS-Greedy-H, CATS runs $1.1\times$--$2.4\times$ faster on eight of the nine datasets (trailing slightly only on small $n=80, p=112$ PAH) and scales linearly rather than quadratically in $p$ (Appendix~\ref{apdx:extra_class_results}, Table~\ref{tab:dim_scaling}). Linear shrinkage selectors (SSLASSO, TVS-SSL, LASSO) and RF remain faster in wall-clock time on most settings, but incur markedly higher selection error on nonlinear and high-dimensional tasks. Although FUSE-H runs quickly at $K=300$ because each UCT iteration evaluates only one terminal subset, Appendix~\ref{apdx:sens_budget} verifies that CATS still outperforms budget-matched FUSE-H ($K=2500$) and CV-reward RL baselines by a wide margin.

\section{Real Data Analysis}
\label{sec:real}

\subsection{Datasets and Evaluation Protocol}
\label{subsec:real_setup}

To evaluate out-of-sample generalization under realistic feature noise, strong collinearity, and nonlinearity, we test CATS and all competing selectors on four high-dimensional ($p \geq 100$) benchmark datasets spanning two classification and two regression domains---including one true $p > n$ problem in each task family---summarized in Table~\ref{tab:datasets}:
\begin{itemize}
\item \textbf{Madelon} (OpenML ID~1485, NIPS 2003 Feature Selection Challenge; $n=2600, p=500$, combining the 2000 training and 600 validation samples): nonlinear high-dimensional binary classification with $5$ informative hypercube coordinates, $15$ linear redundant copies, and $480$ pure noise covariates.
\item \textbf{LSVT Voice Rehabilitation} (UCI ID~282 / OpenML ID~1484, \citealp{tsanas2014lsvt}; $n=126, p=307$, $p > n$): clinical dysphonia signal measurements collected across $14$ distinct Parkinson's disease subjects ($9$ phonations per subject: $3$ acceptable [$y=0$, $42$ total] vs.\ $6$ unacceptable [$y=1$, $84$ total]; removing the three zero-variance OpenML columns \texttt{V26}--\texttt{V28} leaves $p=307$).
\item \textbf{PAH} (OpenML ID~424; $n=80, p=112$, $p > n$): quantitative structure--activity relationship (QSAR) regression predicting the biological activity of polycyclic aromatic hydrocarbons from $112$ molecular descriptors.
\item \textbf{Tecator NIR} (OpenML ID~505; $n=240, p=100$): near-infrared (NIR) absorbance spectroscopy regression predicting meat fat content from $100$ highly collinear wavelength channels (retaining the $100$ raw spectral channels and omitting derived principal components and auxiliary chemical assays).
\end{itemize}

\begin{table}[htbp]
\centering
\caption{Summary of the four high-dimensional real-world benchmark datasets ($p \geq 100$) and their outer cross-validation protocols.}
\label{tab:datasets}
\adjustbox{max width=\textwidth}{%
\small
\begin{tabular}{lcccc}
\toprule
\textbf{Dataset (Source ID)} & \textbf{Samples ($n$)} & \textbf{Features ($p$)} & \textbf{Task Type} & \textbf{Outer CV Protocol} \\
\midrule
Madelon (OpenML~1485)        & 2600 & 500 & Binary Classification         & $1 \times 5$-fold Stratified (5 folds) \\
LSVT Voice (UCI~282 / 1484)  & 126  & 307 & Clinical Binary ($p > n$)     & 14-fold Leave-One-Subject-Out (LOSO) \\
PAH (OpenML~424)             & 80   & 112 & QSAR Regression ($p > n$)     & $3 \times 5$-fold Repeated (15 folds) \\
Tecator NIR (OpenML~505)     & 240  & 100 & NIR Spectroscopy Regression   & $3 \times 5$-fold Repeated (15 folds) \\
\bottomrule
\end{tabular}%
}
\end{table}

\paragraph{Leakage-Controlled Outer Cross-Validation and Symmetric Ranking Protocol.}
To prevent both selection-stage leakage and repeated-measure speaker leakage, we evaluate \textbf{LSVT Voice} via \emph{14-fold Leave-One-Subject-Out (LOSO) outer CV} holding out all $9$ recordings of each subject per fold, \textbf{PAH} and \textbf{Tecator NIR} via repeated $3 \times 5$-fold outer CV ($15$ folds), and \textbf{Madelon} ($n=2600$) via $1 \times 5$-fold stratified CV ($5$ folds). Within each outer fold $(\mathbf{X}_{\mathrm{tr}}, \mathbf{y}_{\mathrm{tr}}), (\mathbf{X}_{\mathrm{te}}, \mathbf{y}_{\mathrm{te}})$, every selector is fitted exclusively on $(\mathbf{X}_{\mathrm{tr}}, \mathbf{y}_{\mathrm{tr}})$ to output its thresholded subset $\hat{S}$ and primary feature ranking $\mathrm{rk}$ (on Madelon, shared-utility selectors subsample $n_{\mathrm{eff}} = 2000$ from the $2080$-sample training fold during search, while downstream models train and evaluate on the complete folds).

For cross-method fairness, primary-score ties in any selector (including CATS's $\bar{\theta}_j$, unvisited features in RS-Greedy-H, or zero coefficients in LASSO/SSLASSO) are broken identically via a fold-seeded random permutation; we also report each method's raw top-30 tie count (\textbf{Raw Ties@30}). Each selected subset is evaluated with two decoupled downstream learners fitted inside $(\mathbf{X}_{\mathrm{tr}}, \mathbf{y}_{\mathrm{tr}})$: a nonlinear radial-basis kernel model (\texttt{SVC(kernel='rbf')} / target-standardized \texttt{SVR(kernel='rbf')}) and a regularized linear model (\texttt{LogisticRegressionCV} with $L_2$ penalty / target-standardized \texttt{RidgeCV}). Out-of-sample accuracy (classification) and $R^2$ (regression) are summarized under three protocols:
\begin{enumerate}[label=(\arabic*)]
\item \textbf{Automatic Subset Selection:} directly evaluating each method's thresholded subset $\hat{S}$ (zero $k$-tuning), alongside mean cardinality $|\hat{S}|$, pairwise cross-fold Jaccard stability $J \in [0, 1]$, and \emph{cross-fold collinear subspace similarity} $\mathrm{Corr} \in [0, 1]$, defined for each fold pair $(\hat{S}_a, \hat{S}_b)$ as $\frac{1}{2}\bigl(|\hat{S}_a|^{-1}\sum_{i \in \hat{S}_a}\max_{j \in \hat{S}_b}|r_{ij}| + |\hat{S}_b|^{-1}\sum_{j \in \hat{S}_b}\max_{i \in \hat{S}_a}|r_{ij}|\bigr)$, distinguishing noise instability from swaps among strongly collinear surrogates;
\item \textbf{Outer-Training Ranking with Inner 3-Fold CV for $k$:} choosing $k_{\mathrm{in}}^* \in \{1, \ldots, 30\}$ inside $(\mathbf{X}_{\mathrm{tr}}, \mathbf{y}_{\mathrm{tr}})$ via inner 3-fold CV along the fold's fixed ranking $\mathrm{rk}$ (using subject-grouped \texttt{StratifiedGroupKFold} on LSVT LOSO), refitting on $(\mathbf{X}_{\mathrm{tr}}, \mathbf{y}_{\mathrm{tr}})$, and evaluating once on $(\mathbf{X}_{\mathrm{te}}, \mathbf{y}_{\mathrm{te}})$;
\item \textbf{Descriptive Top-$k$ Ranking Curves:} tracing fixed-$k$ outer RBF performance over $k \in \{1, \ldots, 30\}$ (Figure~\ref{fig:real_results}), reporting compact-regime mean ($k \leq 15$), full-curve mean ($k \leq 30$), and descriptive curve peak.
\end{enumerate}
For valid paired inference under overlapping repeated-CV folds, we apply the \textbf{Nadeau--Bengio corrected resampled $t$-test} \citep{nadeau2003inference} on Madelon, PAH, and Tecator ($\rho = n_{\mathrm{te}}/n_{\mathrm{tr}} = 1/4$) and exact paired $t$-tests across the $14$ held-out subjects on LSVT LOSO, with Holm--Bonferroni family-wise adjustment.

\subsection{Predictive Performance and Stability Analysis}
\label{subsec:real_results}

\begin{figure}[htbp]
\centering
\begin{subfigure}[b]{0.48\textwidth}
\centering
\includegraphics[width=\textwidth]{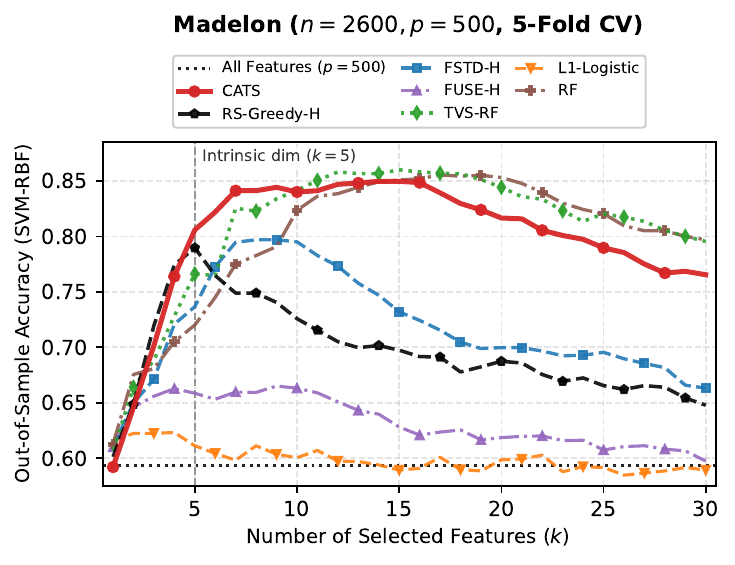}
\label{fig:real_madelon}
\end{subfigure}
\hfill
\begin{subfigure}[b]{0.48\textwidth}
\centering
\includegraphics[width=\textwidth]{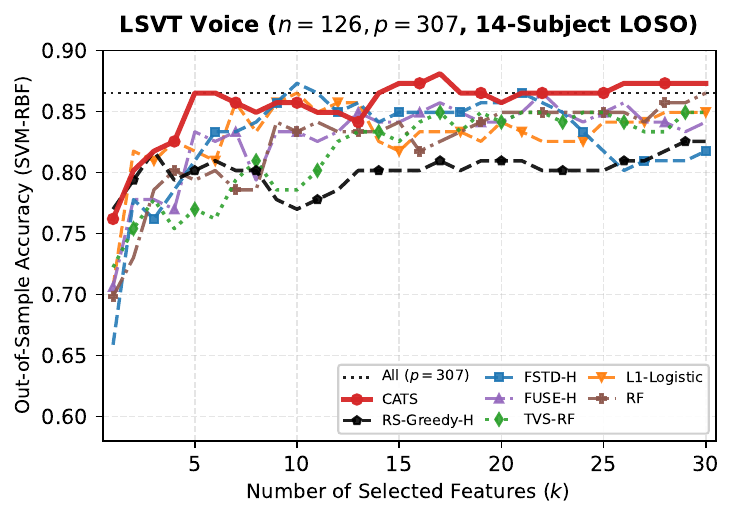}
\label{fig:real_lsvt}
\end{subfigure}
\\[6pt]
\begin{subfigure}[b]{0.48\textwidth}
\centering
\includegraphics[width=\textwidth]{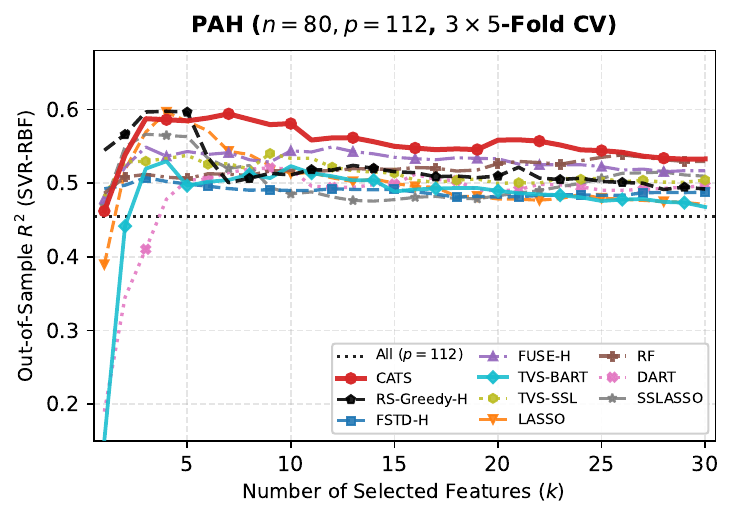}
\label{fig:real_pah}
\end{subfigure}
\hfill
\begin{subfigure}[b]{0.48\textwidth}
\centering
\includegraphics[width=\textwidth]{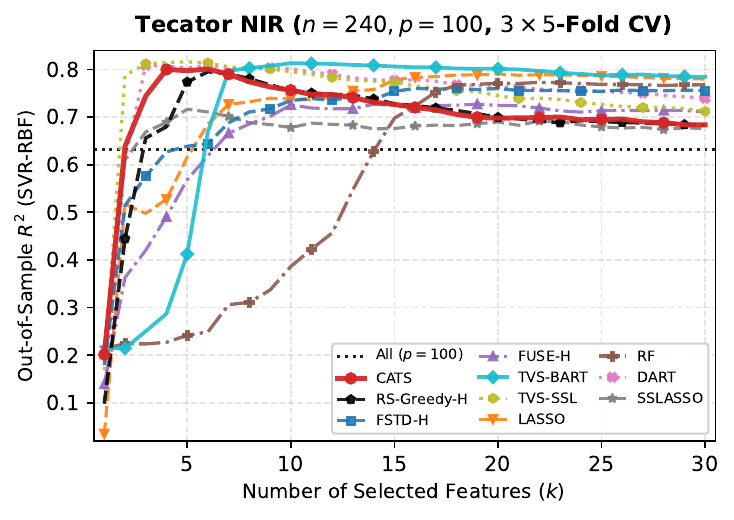}
\label{fig:real_tecator}
\end{subfigure}
\caption{Out-of-sample RBF-kernel predictive performance across top-$k$ selected features ($k \in \{1,\dots,30\}$) under symmetric random tie-breaking (14-fold LOSO on LSVT Voice, $3 \times 5 = 15$ folds on PAH and Tecator NIR, $1 \times 5 = 5$ folds on Madelon; dotted line denotes the all-features baseline).}
\label{fig:real_results}
\end{figure}

\begin{table}[htbp]
\centering
\caption{Out-of-sample generalization on four high-dimensional real-world benchmarks under leakage-controlled outer CV ($1 \times 5$ CV on Madelon; 14-fold LOSO on LSVT Voice; $3 \times 5$ CV on PAH and Tecator NIR; mean $\pm$ SD across outer folds) with symmetric random tie-breaking. Columns report automatic subset performance (\textbf{Auto}), inner-CV tuned-$k$ performance (\textbf{Inner}), mean cardinalities ($|\hat{S}| / k_{\mathrm{in}}^*$ for RBF), cross-fold Jaccard and collinear subspace similarity ($J / \mathrm{Corr}$), and raw top-30 tie counts (\textbf{Raw Ties@30}). Best predictive performance per column is highlighted in bold.}
\label{tab:real_unbiased}
\adjustbox{max width=\textwidth}{%
\scriptsize
\begin{tabular}{lccccccc}
\toprule
\textbf{Method} & \textbf{Auto RBF (SD)} & \textbf{Inner RBF (SD)} & \textbf{Auto Lin.\ (SD)} & \textbf{Inner Lin.\ (SD)} & \textbf{$|\hat{S}| / k_{\mathrm{in}}^*$} & \textbf{$J$ / Corr} & \textbf{Raw Ties@30} \\
\midrule
\multicolumn{8}{c}{\textbf{(a) Madelon ($n=2600, p=500$, 5 folds; All-features: RBF $0.5931 \pm 0.0162$, Lin.\ $0.5985 \pm 0.0215$)}} \\
\midrule
CATS             & $0.8065 \pm 0.0117$      & $0.8481 \pm 0.0195$      & $0.6131 \pm 0.0250$      & $0.6065 \pm 0.0320$      & $5.4 / 14.2$  & $0.23 / 0.85$ & $19.0$ \\
RS-Greedy-H      & $0.7946 \pm 0.0381$      & $0.7946 \pm 0.0381$      & $0.6131 \pm 0.0295$      & $0.6142 \pm 0.0269$      & $4.4 / 4.4$   & $0.23 / 0.89$ & $25.6$ \\
FSTD-H           & $0.7808 \pm 0.0204$      & $0.8288 \pm 0.0309$      & $0.6112 \pm 0.0257$      & $\bm{0.6146 \pm 0.0285}$ & $5.6 / 8.0$   & $0.34 / 0.88$ & $21.8$ \\
FUSE-H           & $0.6723 \pm 0.0588$      & $0.6781 \pm 0.0549$      & $0.6023 \pm 0.0328$      & $0.6081 \pm 0.0360$      & $3.0 / 5.4$   & $0.12 / 0.61$ & $5.2$  \\
TVS-RF (adapted) & $\bm{0.8542 \pm 0.0175}$ & $\bm{0.8554 \pm 0.0206}$ & $0.6108 \pm 0.0277$      & $0.6119 \pm 0.0250$      & $17.8 / 16.2$ & $0.89 / 1.00$ & $5.6$  \\
$L_1$-Logistic   & $0.6231 \pm 0.0256$      & $0.6185 \pm 0.0282$      & $\bm{0.6212 \pm 0.0243}$ & $0.6127 \pm 0.0284$      & $2.2 / 3.6$   & $0.52 / 0.88$ & $27.8$ \\
RF               & $0.8523 \pm 0.0246$      & $0.8527 \pm 0.0229$      & $0.6077 \pm 0.0291$      & $0.6138 \pm 0.0277$      & $19.4 / 17.0$ & $0.96 / 0.98$ & $0.0$  \\
\midrule
\multicolumn{8}{c}{\textbf{(b) LSVT Voice ($n=126, p=307$, 14-fold LOSO; All-features: RBF $0.8651 \pm 0.1168$, Lin.\ $0.8413 \pm 0.1614$)}} \\
\midrule
CATS             & $0.8254 \pm 0.1042$      & $0.8492 \pm 0.1032$      & $0.8095 \pm 0.1188$      & $\bm{0.8571 \pm 0.1015}$ & $3.3 / 12.4$  & $0.19 / 0.70$ & $21.5$ \\
RS-Greedy-H      & $0.8095 \pm 0.1188$      & $0.8016 \pm 0.1390$      & $0.7778 \pm 0.1510$      & $0.7778 \pm 0.1571$      & $2.9 / 7.4$   & $0.23 / 0.74$ & $27.1$ \\
FSTD-H           & $0.7540 \pm 0.1390$      & $0.8333 \pm 0.1045$      & $0.7619 \pm 0.1368$      & $0.8254 \pm 0.1129$      & $2.1 / 22.6$  & $0.24 / 0.76$ & $0.6$  \\
FUSE-H           & $0.7698 \pm 0.1191$      & $0.7937 \pm 0.1436$      & $0.7540 \pm 0.1168$      & $0.8095 \pm 0.1338$      & $2.4 / 16.2$  & $0.23 / 0.75$ & $1.0$  \\
TVS-RF (adapted) & $0.8016 \pm 0.1083$      & $0.8016 \pm 0.0891$      & $0.8016 \pm 0.1168$      & $0.7937 \pm 0.1222$      & $11.9 / 14.2$ & $0.50 / 0.95$ & $3.1$  \\
$L_1$-Logistic   & $0.8413 \pm 0.1614$      & $\bm{0.8571 \pm 0.1536}$ & $\bm{0.8413 \pm 0.1614}$ & $0.8333 \pm 0.1494$      & $21.1 / 18.1$ & $0.55 / 0.85$ & $10.4$ \\
RF               & $\bm{0.8571 \pm 0.1105}$ & $0.8413 \pm 0.1042$      & $\bm{0.8413 \pm 0.1210}$ & $0.8175 \pm 0.1202$      & $31.9 / 17.4$ & $0.53 / 0.96$ & $0.0$  \\
\midrule
\multicolumn{8}{c}{\textbf{(c) PAH ($n=80, p=112$, 15 folds; All-features: RBF $0.4543 \pm 0.2094$, Lin.\ $0.6766 \pm 0.3823$)}} \\
\midrule
CATS             & $0.5474 \pm 0.1560$      & $0.5930 \pm 0.1354$      & $0.6674 \pm 0.1530$      & $0.7521 \pm 0.0843$      & $2.5 / 6.3$   & $0.22 / 0.91$ & $19.9$ \\
RS-Greedy-H      & $\bm{0.6062 \pm 0.1188}$ & $0.5910 \pm 0.1208$      & $\bm{0.7577 \pm 0.0866}$ & $0.7575 \pm 0.0735$      & $3.1 / 3.1$   & $0.26 / 0.93$ & $26.9$ \\
FSTD-H           & $0.4922 \pm 0.1892$      & $0.5282 \pm 0.1437$      & $0.6193 \pm 0.1084$      & $0.6578 \pm 0.3114$      & $1.0 / 7.9$   & $0.04 / 0.97$ & $0.0$  \\
FUSE-H           & $0.5601 \pm 0.1525$      & $0.5513 \pm 0.1704$      & $0.5848 \pm 0.2697$      & $0.7474 \pm 0.1503$      & $2.1 / 5.2$   & $0.09 / 0.93$ & $0.0$  \\
TVS-BART         & $0.4998 \pm 0.2220$      & $0.5346 \pm 0.2109$      & $0.6789 \pm 0.1202$      & $0.6339 \pm 0.2177$      & $7.0 / 4.1$   & $0.24 / 0.91$ & $4.7$  \\
TVS-SSL          & $0.5250 \pm 0.1626$      & $0.5613 \pm 0.1410$      & $0.6664 \pm 0.1749$      & $\bm{0.7676 \pm 0.0841}$ & $2.7 / 6.3$   & $0.18 / 0.98$ & $18.5$ \\
LASSO            & $0.4841 \pm 0.2117$      & $\bm{0.6125 \pm 0.1604}$ & $0.7149 \pm 0.1169$      & $0.7484 \pm 0.1109$      & $16.8 / 4.1$  & $0.47 / 0.95$ & $13.2$ \\
RF               & $0.5147 \pm 0.1424$      & $0.5170 \pm 0.1479$      & $0.7096 \pm 0.1370$      & $0.6693 \pm 0.1300$      & $9.0 / 7.1$   & $0.42 / 0.99$ & $0.0$  \\
DART             & $0.4364 \pm 0.2403$      & $0.5312 \pm 0.1963$      & $0.5247 \pm 0.2802$      & $0.6972 \pm 0.2003$      & $4.0 / 10.3$  & $0.09 / 0.80$ & $4.9$  \\
SSLASSO          & $0.5520 \pm 0.1906$      & $0.5513 \pm 0.1385$      & $0.6895 \pm 0.1677$      & $0.7329 \pm 0.1495$      & $3.5 / 3.5$   & $0.23 / 0.82$ & $26.5$ \\
\midrule
\multicolumn{8}{c}{\textbf{(d) Tecator NIR ($n=240, p=100$, 15 folds; All-features: RBF $0.6322 \pm 0.0664$, Lin.\ $0.9502 \pm 0.0165$)}} \\
\midrule
CATS             & $0.7933 \pm 0.0504$      & $0.8126 \pm 0.0552$      & $0.9358 \pm 0.0183$      & $0.9442 \pm 0.0160$      & $6.7 / 4.5$   & $0.22 / 1.00$ & $12.3$ \\
RS-Greedy-H      & $0.7935 \pm 0.0492$      & $0.8041 \pm 0.0482$      & $0.9327 \pm 0.0190$      & $0.9464 \pm 0.0163$      & $6.7 / 5.3$   & $0.39 / 1.00$ & $23.3$ \\
FSTD-H           & $0.6749 \pm 0.1307$      & $0.7808 \pm 0.0537$      & $0.9182 \pm 0.0267$      & $0.9422 \pm 0.0167$      & $6.1 / 13.3$  & $0.11 / 1.00$ & $0.0$  \\
FUSE-H           & $0.7219 \pm 0.1032$      & $0.7575 \pm 0.0919$      & $0.9332 \pm 0.0182$      & $\bm{0.9471 \pm 0.0155}$ & $7.2 / 12.6$  & $0.09 / 1.00$ & $0.0$  \\
TVS-BART         & $0.8057 \pm 0.0483$      & $0.8161 \pm 0.0464$      & $0.9237 \pm 0.0224$      & $0.9392 \pm 0.0153$      & $15.3 / 9.7$  & $0.51 / 1.00$ & $1.8$  \\
TVS-SSL          & $\bm{0.8197 \pm 0.0467}$ & $\bm{0.8263 \pm 0.0407}$ & $0.8798 \pm 0.0309$      & $0.9432 \pm 0.0167$      & $3.0 / 4.4$   & $0.41 / 1.00$ & $19.7$ \\
LASSO            & $0.6874 \pm 0.0581$      & $0.7909 \pm 0.0519$      & $\bm{0.9499 \pm 0.0164}$ & $0.9415 \pm 0.0169$      & $73.9 / 21.5$ & $0.95 / 1.00$ & $0.0$  \\
RF               & $0.3313 \pm 0.1757$      & $0.7759 \pm 0.0507$      & $0.9267 \pm 0.0217$      & $0.9351 \pm 0.0180$      & $9.1 / 23.5$  & $0.68 / 1.00$ & $0.0$  \\
DART             & $0.8041 \pm 0.0526$      & $0.8182 \pm 0.0463$      & $0.9184 \pm 0.0306$      & $0.9414 \pm 0.0173$      & $7.6 / 3.5$   & $0.15 / 1.00$ & $4.7$  \\
SSLASSO          & $0.2152 \pm 0.1220$      & $0.7761 \pm 0.0743$      & $0.2609 \pm 0.1101$      & $0.9438 \pm 0.0178$      & $1.0 / 5.3$   & $0.87 / 1.00$ & $29.0$ \\
\bottomrule
\end{tabular}%
}
\par\vspace{3pt}\noindent\parbox{\textwidth}{\footnotesize Note: \texttt{Raw Ties@30} reports the mean number of primary-score ties among the top-30 ranked features prior to fold-seeded random tie-breaking. Full per-fold results and Nadeau--Bengio tests are available in the public repository.}
\end{table}

\begin{table}[htbp]
\centering
\caption{Descriptive summary of the plotted top-$k$ outer-CV RBF ranking curves ($k \in \{1,\dots,30\}$, Figure~\ref{fig:real_results}) under symmetric random tie-breaking: compact-regime mean ($k \leq 15$), full-curve mean ($k \leq 30$), and descriptive curve peak (mean $\pm$ SD at the post-hoc peak $k_{\mathrm{peak}}$). Best values per performance column are highlighted in bold.}
\label{tab:real_datasets}
\adjustbox{max width=\textwidth}{%
\small
\begin{tabular}{lcccc}
\toprule
\textbf{Method} & \textbf{Mean ($k \leq 15$)} & \textbf{Mean ($k \leq 30$)} & \textbf{Curve Peak (SD)} & \textbf{Peak $k_{\mathrm{peak}}$} \\
\midrule
\multicolumn{5}{c}{\textbf{(a) Madelon ($n=2600, p=500$; All-features RBF accuracy: $0.5931 \pm 0.0162$)}} \\
\midrule
CATS             & $\bm{0.7955}$ & $0.7987$      & $0.8496 \pm 0.0192$      & 15 \\
RS-Greedy-H      & $0.7187$      & $0.6957$      & $0.7896 \pm 0.0416$      & 5  \\
FSTD-H           & $0.7425$      & $0.7181$      & $0.7969 \pm 0.0487$      & 8  \\
FUSE-H           & $0.6502$      & $0.6323$      & $0.6650 \pm 0.0329$      & 9  \\
TVS-RF (adapted) & $0.7882$      & $\bm{0.8083}$ & $\bm{0.8600 \pm 0.0216}$ & 15 \\
$L_1$-Logistic   & $0.6064$      & $0.5993$      & $0.6231 \pm 0.0210$      & 4  \\
RF               & $0.7686$      & $0.7993$      & $0.8554 \pm 0.0206$      & 17 \\
\midrule
\multicolumn{5}{c}{\textbf{(b) LSVT Voice ($n=126, p=307$, 14-fold LOSO; All-features RBF accuracy: $0.8651 \pm 0.1168$)}} \\
\midrule
CATS             & $\bm{0.8423}$ & $\bm{0.8556}$ & $\bm{0.8810 \pm 0.0811}$ & 17 \\
RS-Greedy-H      & $0.7937$      & $0.8013$      & $0.8254 \pm 0.1358$      & 29 \\
FSTD-H           & $0.8196$      & $0.8275$      & $0.8730 \pm 0.0856$      & 10 \\
FUSE-H           & $0.8116$      & $0.8294$      & $0.8651 \pm 0.1083$      & 22 \\
TVS-RF (adapted) & $0.7889$      & $0.8164$      & $0.8492 \pm 0.0935$      & 17 \\
$L_1$-Logistic   & $0.8270$      & $0.8317$      & $0.8651 \pm 0.1390$      & 10 \\
RF               & $0.8026$      & $0.8241$      & $0.8651 \pm 0.1083$      & 30 \\
\midrule
\multicolumn{5}{c}{\textbf{(c) PAH ($n=80, p=112$; All-features RBF $R^2$: $0.4543 \pm 0.2094$)}} \\
\midrule
CATS             & $\bm{0.5649}$ & $\bm{0.5550}$ & $0.5939 \pm 0.1223$      & 7  \\
RS-Greedy-H      & $0.5374$      & $0.5210$      & $\bm{0.5974 \pm 0.1120}$ & 4  \\
FSTD-H           & $0.4941$      & $0.4892$      & $0.5073 \pm 0.1542$      & 3  \\
FUSE-H           & $0.5347$      & $0.5298$      & $0.5490 \pm 0.1772$      & 12 \\
TVS-BART         & $0.4802$      & $0.4815$      & $0.5295 \pm 0.1945$      & 4  \\
TVS-SSL          & $0.5237$      & $0.5133$      & $0.5400 \pm 0.1204$      & 9  \\
LASSO            & $0.5250$      & $0.5026$      & $0.5962 \pm 0.1620$      & 4  \\
RF               & $0.5118$      & $0.5197$      & $0.5381 \pm 0.1381$      & 26 \\
DART             & $0.4656$      & $0.4807$      & $0.5204 \pm 0.1884$      & 9  \\
SSLASSO          & $0.5111$      & $0.5036$      & $0.5662 \pm 0.1296$      & 3  \\
\midrule
\multicolumn{5}{c}{\textbf{(d) Tecator NIR ($n=240, p=100$; All-features RBF $R^2$: $0.6322 \pm 0.0664$)}} \\
\midrule
CATS             & $0.7173$      & $0.7075$      & $0.8006 \pm 0.0508$      & 6  \\
RS-Greedy-H      & $0.6835$      & $0.6902$      & $0.7953 \pm 0.0487$      & 6  \\
FSTD-H           & $0.6491$      & $0.7030$      & $0.7604 \pm 0.0563$      & 16 \\
FUSE-H           & $0.5990$      & $0.6584$      & $0.7273 \pm 0.0949$      & 19 \\
TVS-BART         & $0.6211$      & $0.7077$      & $0.8132 \pm 0.0478$      & 10 \\
TVS-SSL          & $\bm{0.7543}$ & $0.7453$      & $\bm{0.8159 \pm 0.0471}$ & 5  \\
LASSO            & $0.6389$      & $0.7123$      & $0.7905 \pm 0.0506$      & 20 \\
RF               & $0.3647$      & $0.5649$      & $0.7729 \pm 0.0477$      & 22 \\
DART             & $0.7385$      & $\bm{0.7482}$ & $0.8093 \pm 0.0494$      & 6  \\
SSLASSO          & $0.6512$      & $0.6667$      & $0.7165 \pm 0.0940$      & 5  \\
\bottomrule
\end{tabular}%
}
\end{table}

Figure~\ref{fig:real_results} and Tables~\ref{tab:real_unbiased}--\ref{tab:real_datasets} summarize dual-learner generalization and top-$k$ trajectories across the four benchmarks. High cross-fold collinear subspace similarity ($\mathrm{Corr} = 0.70$--$1.00$) shows that CATS's modest index-level Jaccard overlap ($0.19$--$0.23$) stems from parsimonious swapping among collinear surrogates rather than noise instability. Key patterns across benchmarks are as follows:
\begin{itemize}
\item \textbf{Madelon ($p=500$):} CATS automatically selects $|\hat{S}| = 5.4$ features---closely matching the intrinsic dimension of $5$---ranks first in the compact-regime curve average ($k \leq 15$), and improves over the all-features RBF baseline by $+21.3$ percentage points (Nadeau--Bengio $p_{\mathrm{Holm}} = 9.7 \times 10^{-4}$). Dense forest selectors (RF, adapted TVS-RF) retain nearly all $20$ redundant copies to gain higher automatic RBF accuracy, whereas inner-CV tuning brings CATS statistically level with TVS-RF ($p_{\mathrm{Holm}} = 0.71$) and $+5.3$ percentage points ahead of RS-Greedy-H while running $8.0\times$ faster than TVS-RF.
\item \textbf{LSVT Voice ($n=126, p=307$, 14-fold LOSO):} Under leave-one-subject-out evaluation, between-subject variance is naturally wide and no selector differs significantly from the strong all-features baselines ($p > 0.19$). Nevertheless, CATS surpasses shared-utility RS-Greedy-H across all four unbiased evaluation columns, achieves the highest Inner Linear accuracy overall, and leads all three descriptive RBF curve metrics.
\item \textbf{PAH ($n=80, p=112$):} CATS ranks first on both RBF curve averages and exceeds TVS-BART on both inner-CV learners at $29.4\times$ faster speed. Given the small sample size ($n=80$, all pairwise Nadeau--Bengio $p > 0.07$), margins among top selectors remain modest, with linear-friendly RS-Greedy-H, LASSO, and native TVS-SSL also performing competitively on this largely linear QSAR task.
\item \textbf{Tecator NIR ($n=240, p=100$):} Selecting only $6.7$ wavelengths, CATS significantly improves over the all-features RBF baseline under both Auto and Inner-CV ($p_{\mathrm{Holm}} \leq 9.0 \times 10^{-5}$), closely matching DART, TVS-SSL, and TVS-BART while running $21.6\times$ faster than TVS-BART. Under linear Ridge, CATS's compact subset significantly exceeds TVS-SSL on Auto Linear ($p_{\mathrm{Holm}} = 0.0066$) and TVS-BART on Inner Linear ($p_{\mathrm{Holm}} = 0.022$), while full-spectrum Ridge retains a slight $0.006$ edge because fat absorbance spans the entire NIR continuum.
\end{itemize}

\section{Conclusion}
\label{sec:conclusion}

This paper presented CATS, a hybrid counterfactual advantage-guided Thompson sampling framework for high-dimensional feature selection. By coupling a closed-form EBIC-inspired hierarchical orthogonalized ridge LOOCV utility with safe committed-state transitions, bounded speculative synergy lookahead and passenger pruning, episodic counterfactual LOO credit assignment, and coverage-gated dual early stopping, CATS directly addresses the utility, search, and credit-assignment bottlenecks of existing sequential and bandit selectors without maintaining a tabular state-value function. Our theory establishes exact fixed-design spectral LOOCV, a Chen--Chen-type finite-sample linear-model sufficiency condition, martingale concentration and conditional support recovery, almost-sure persistent exploration and finite-time termination, and cached computational complexity. Across seven synthetic regimes, high-dimensional scaling up to $p=2000$, and four leakage-controlled real-world benchmarks under single-threaded timing, CATS delivers strong sparse support recovery and false-discovery control. In particular, it achieves $2.9\times$--$29.4\times$ speedups over native TVS-BART ($5.2\times$--$15.3\times$ over adapted TVS-RF), requires $2.3\times$--$4.7\times$ fewer unique subset evaluations than shared-utility RS-Greedy-H at high $p$, and delivers nearly tenfold higher F1 than myopic greedy search on pure pairwise interactions.

Our empirical findings also highlight three limitations and directions for future work. First, on low-dimensional pure-XOR landscapes without main effects, full-feature tree ensembles (RF, TVS-BART) retain an accuracy edge over sequential subset selectors, whereas on linear-friendly or strongly additive tasks with modest $p$, restarted stepwise search (RS-Greedy-H) or linear Thompson sampling (TVS-SSL) can match or slightly exceed CATS (at higher evaluation cost for RS-Greedy-H, or at the cost of nonlinear misspecification for TVS-SSL); integrating lightweight interaction screening, adaptive lookahead windows, or higher-order bases beyond $k_{\max}=10$ could further strengthen sequential discovery. Second, extending the closed-form hierarchical ridge LOOCV surrogate to formal generalized linear likelihoods, survival outcomes, and structured group or network sparsity would broaden CATS to richer statistical modeling regimes. Third, extending the linear-model sufficiency analysis of Proposition~\ref{prop:dgp_sufficient} to nonparametric and nonlinear data-generating processes remains an open theoretical challenge.


\section*{Declaration of generative AI and AI-assisted technologies in the research and manuscript preparation process}
During the preparation and revision of this work, the authors used Antigravity (Gemini) to assist with code implementation, experimental execution and validation, figure generation, and manuscript drafting and language editing. The authors defined the research problem, formulated the core methodological ideas, determined the experimental and theoretical scope, reviewed and verified all code, proofs, and empirical results, and take full responsibility for the content of the published article.

\bibliographystyle{plainnat}

\bibliography{cas-refs}

\appendix
\section{Theoretical Analysis of the CATS Algorithm}
\label{app:theory}

This appendix provides complete proofs for Propositions~\ref{prop:det_advantage}--\ref{prop:dgp_sufficient}, Theorem~\ref{theorem:consistency_stopping}, and Proposition~\ref{prop:complexity} from Section~\ref{sec:methodology}.

\subsection{Proof of Proposition~\ref{prop:det_advantage}}
\label{apdx:prop_det_proof}

\begin{proof}
\emph{Part (i):} Let $\mathbf{\Phi}_c \in \mathbb{R}^{n_{\mathrm{eff}} \times d}$ have zero-mean columns ($\mathbf{1}_{n_{\mathrm{eff}}}^\top \mathbf{\Phi}_c = \mathbf{0}$) and consider ridge regression with intercept on $(\mathbf{\Phi}_c, \mathbf{Y})$, where $\mathbf{Y}$ is centered columnwise ($\mathbf{1}_{n_{\mathrm{eff}}}^\top \mathbf{Y} = \mathbf{0}$). Because the constant column $\mathbf{1}_{n_{\mathrm{eff}}}$ is orthogonal to $\mathbf{\Phi}_c$, the regularized projection (hat) matrix is
\begin{equation*}
\mathbf{H}(\lambda) = \frac{1}{n_{\mathrm{eff}}}\mathbf{1}_{n_{\mathrm{eff}}} \mathbf{1}_{n_{\mathrm{eff}}}^\top + \mathbf{\Phi}_c (\mathbf{\Phi}_c^\top \mathbf{\Phi}_c + \lambda \mathbf{I}_d)^{-1} \mathbf{\Phi}_c^\top.
\end{equation*}
Substituting the eigendecomposition $\mathbf{\Phi}_c^\top \mathbf{\Phi}_c = \mathbf{U}\operatorname{diag}(\mu_1,\dots,\mu_d)\mathbf{U}^\top$ ($\mu_{\max} = \max_\ell \mu_\ell$) and $\mathbf{Z} = \mathbf{\Phi}_c \mathbf{U}$ yields $\mathbf{H}(\lambda) = n_{\mathrm{eff}}^{-1}\mathbf{1}_{n_{\mathrm{eff}}} \mathbf{1}_{n_{\mathrm{eff}}}^\top + \mathbf{Z}\operatorname{diag}(\mu_\ell + \lambda)^{-1}\mathbf{Z}^\top$, whose diagonal entries are $h_i(\lambda) = n_{\mathrm{eff}}^{-1} + \sum_{\ell=1}^d Z_{i\ell}^2 / (\mu_\ell + \lambda)$. For each $\ell$ with $\mu_\ell > 0$, define the unit vector $\mathbf{v}_\ell := \mu_\ell^{-1/2}\mathbf{\Phi}_c \mathbf{u}_\ell$; the vectors $\{\mathbf{v}_\ell\}$ are orthonormal and orthogonal to $\mathbf{1}_{n_{\mathrm{eff}}}$, so $\sum_{\ell:\mu_\ell>0}\mathbf{v}_\ell\mathbf{v}_\ell^\top = \mathbf{P}_{\mathbf{\Phi}_c} \preceq \mathbf{I}_{n_{\mathrm{eff}}} - n_{\mathrm{eff}}^{-1}\mathbf{1}_{n_{\mathrm{eff}}}\mathbf{1}_{n_{\mathrm{eff}}}^\top$. Since $\mu_\ell / (\mu_\ell + \lambda) \leq \mu_{\max}/(\mu_{\max}+\lambda)$ for every $\lambda > 0$,
\begin{equation*}
\mathbf{\Phi}_c(\mathbf{\Phi}_c^\top \mathbf{\Phi}_c + \lambda \mathbf{I}_d)^{-1}\mathbf{\Phi}_c^\top
= \sum_{\ell:\mu_\ell>0} \frac{\mu_\ell}{\mu_\ell + \lambda}\mathbf{v}_\ell \mathbf{v}_\ell^\top
\preceq \frac{\mu_{\max}}{\mu_{\max} + \lambda}\left(\mathbf{I}_{n_{\mathrm{eff}}} - \frac{1}{n_{\mathrm{eff}}}\mathbf{1}_{n_{\mathrm{eff}}}\mathbf{1}_{n_{\mathrm{eff}}}^\top\right).
\end{equation*}
Taking the $i$-th diagonal entry yields $h_i(\lambda) \leq n_{\mathrm{eff}}^{-1} + \frac{\mu_{\max}}{\mu_{\max}+\lambda}(1 - n_{\mathrm{eff}}^{-1}) = 1 - \frac{\lambda}{\mu_{\max}+\lambda}(1 - n_{\mathrm{eff}}^{-1}) < 1$ for every $\lambda > 0$ and $n_{\mathrm{eff}} \geq 2$ (even when $d \geq n_{\mathrm{eff}}$). The fitted values satisfy $\widehat{\mathbf{Y}}(\lambda) = \mathbf{H}(\lambda)\mathbf{Y} = \mathbf{Z}\operatorname{diag}(\mu_\ell + \lambda)^{-1}\mathbf{Z}^\top \mathbf{Y}$. By the Sherman--Morrison--Woodbury rank-one downdate identity \citep{rippa1999loo}, deleting observation $i$ rescales its in-sample residual by $(1 - h_i(\lambda))^{-1}$, proving Eq.~\eqref{eq:spectral_loocv}. Forming $\mathbf{\Phi}_c^\top \mathbf{\Phi}_c$, its eigendecomposition, and $\mathbf{Z} = \mathbf{\Phi}_c \mathbf{U}$ costs $O(n_{\mathrm{eff}} d^2 + d^3)$ once per basis block; evaluating Eq.~\eqref{eq:spectral_loocv} for each $\lambda \in \Lambda$ requires only elementwise scaling and matrix-vector products in $O(n_{\mathrm{eff}} d m_y)$ time.

\emph{Part (ii):} Under the stated finite-sample separation property of $\mathcal{M}$, for every terminal committed subset $s_L$ and any active feature $i \in s_L \cap \mathcal{S}^*$, Eq.~\eqref{eq:cf_advantage} gives $A_{\mathrm{CF}}(i; s_L) = \mathcal{M}(s_L) - \mathcal{M}(s_L \setminus \{i\}) > 0$, independent of any value-function estimate. Conversely, for any noise feature $j \notin \mathcal{S}^*$, every probe produces $\mathcal{M}(s_{\mathrm{com}} \cup \{j\}) \leq \mathcal{M}(s_{\mathrm{com}})$; even if $j$ briefly enters the speculative buffer $\mathcal{B}$, backward passenger pruning removes $j$ whenever $\mathcal{M}(s_{\mathrm{new}} \setminus \{j\}) \geq \mathcal{M}(s_{\mathrm{new}})$ (which holds by $\mathcal{M}(s \cup \{j\}) \leq \mathcal{M}(s)$), routing $j$ to $\mathcal{R}_k$ and yielding $\gamma_{j,m} = 0$ (and even if $j$ were present in $s_L$, $A_{\mathrm{CF}}(j; s_L) \leq 0$). By contrast, for one-step TD-error feedback along a converged deterministic policy $\pi$ with optimal action $a^*$ at state $s$, the Bellman equation $V^\pi(s) = Q^\pi(s, a^*) = r(s, a^*, s') + \gamma V^\pi(s')$ forces $\delta_{\mathrm{TD}} = r(s, a^*, s') + \gamma V^\pi(s') - V^\pi(s) = 0$, causing $\mathbb{I}(\delta_{\mathrm{TD}} > 0)$ to collapse to $0$.
\end{proof}

\subsection{Proof of Proposition~\ref{prop:dgp_sufficient}}
\label{apdx:prop_dgp_proof}

\begin{proof}
Let $\mathbf{P}_\perp := \mathbf{I}_n - n^{-1}\mathbf{1}_n\mathbf{1}_n^\top$, $\boldsymbol{\mu} := \tilde{\mathbf{X}}_{\mathcal{S}^*}\boldsymbol{\beta}^*$ (already centered since $\mathbf{1}_n^\top \tilde{\mathbf{X}} = \mathbf{0}$), and $\mathbf{e} := \mathbf{P}_\perp \boldsymbol{\varepsilon} \sim \mathcal{N}(\mathbf{0}, \sigma^2 \mathbf{P}_\perp)$, so the centered response is $\mathbf{y}_c = \boldsymbol{\mu} + \mathbf{e}$. Define the active-plus-single-coordinate family $\mathcal{U} := \{s_+ \cup \{j\} : s_+ \subseteq \mathcal{S}^*,\; j \in \mathcal{F}\} \cup \{s_+ : s_+ \subseteq \mathcal{S}^*\}$. For any $s \in \mathcal{U}$, set $\mathrm{RSS}_s := \|(\mathbf{I}_n - \mathbf{P}_s)\mathbf{y}_c\|_2^2$ and $\mathrm{LOO}_s(\lambda) := \sum_{i=1}^n \bigl[(y_{c,i} - \hat{y}_{c,i}(\lambda)) / (1 - h_{s,i}(\lambda))\bigr]^2$, where $\mathbf{P}_s = \tilde{\mathbf{X}}_s(\tilde{\mathbf{X}}_s^\top \tilde{\mathbf{X}}_s)^{-1}\tilde{\mathbf{X}}_s^\top$ and $\mathbf{H}_s^0(\lambda) = \tilde{\mathbf{X}}_s(\tilde{\mathbf{X}}_s^\top \tilde{\mathbf{X}}_s + \lambda\mathbf{I}_{|s|})^{-1}\tilde{\mathbf{X}}_s^\top$. Recall that $G(\tilde{\mathbf{X}}_s; \Lambda_1) = \log\|\mathbf{y}_c\|_2^2 - \log\bigl(\min_{\lambda \in \Lambda_1}\mathrm{LOO}_s(\lambda)\bigr)$.

\emph{Step 1 (High-probability concentration event $\mathcal{E}_{\mathcal{D}}$):} Because $\gamma_{\mathrm{ebic}} > 1 - (2\kappa)^{-1}$, we have $\kappa^{-1} + 2\gamma_{\mathrm{ebic}} > 2$, so we may fix constants $\epsilon \in (0, 1/4)$ and $c > 0$ depending only on $(\kappa, \gamma_{\mathrm{ebic}})$ such that
\begin{equation}
\frac{2(1 + c)}{1 - \epsilon} < \frac{1}{\kappa} + 2\gamma_{\mathrm{ebic}}.
\label{eq:dgp_margin_calib}
\end{equation}
Because $\|\mathbf{e}\|_2^2 / \sigma^2 \sim \chi^2_{n-1}$ and $\boldsymbol{\mu}^\top \mathbf{e} \sim \mathcal{N}(0, \sigma^2 \|\boldsymbol{\mu}\|_2^2)$ with $\sigma_y^2 / \sigma^2 = O(1)$, chi-square and Gaussian tail bounds imply that
\begin{equation*}
\mathcal{E}_1 := \Bigl\{\bigl(1 - \tfrac{\epsilon}{2}\bigr) n\sigma^2 \leq \|\mathbf{e}\|_2^2 \leq \bigl(1 + \tfrac{\epsilon}{2}\bigr) n\sigma^2,\;\;
|\boldsymbol{\mu}^\top \mathbf{e}| \leq \tfrac{\epsilon}{8} n\sigma^2\Bigr\}
\end{equation*}
satisfies $\mathbb{P}(\mathcal{E}_1^c) \leq 4\exp(-c_1 \epsilon^2 n)$ for a constant $c_1 > 0$. Next, consider the finite collection of unit residualized directions $\mathcal{V} := \{\mathbf{u}_{s, r} := (\mathbf{I}_n - \mathbf{P}_s)\tilde{\mathbf{x}}_r / \|(\mathbf{I}_n - \mathbf{P}_s)\tilde{\mathbf{x}}_r\|_2 : s \subseteq \mathcal{S}^*,\; r \in \mathcal{F} \setminus s\}$, whose cardinality satisfies $|\mathcal{V}| \leq 2^{s^*} p$. For every $\mathbf{u} \in \mathcal{V}$, $\mathbf{u}^\top \mathbf{e} \sim \mathcal{N}(0, \sigma^2)$ (since $\|\mathbf{u}\|_2 = 1$ and $\mathbf{1}_n^\top \mathbf{u} = 0$). By a direct Gaussian union bound over $\mathcal{V}$,
\begin{equation}
\mathcal{E}_2 := \Bigl\{\max_{\mathbf{u} \in \mathcal{V}} (\mathbf{u}^\top \mathbf{e})^2 \leq 2\sigma^2\bigl((1 + c)\log p + s^*\log 2\bigr)\Bigr\}
\label{eq:noise_proj_bound}
\end{equation}
satisfies $\mathbb{P}(\mathcal{E}_2^c) \leq 2^{s^*} p \cdot 2\exp\bigl(-(1+c)\log p - s^*\log 2\bigr) = 2 p^{-c}$. Similarly, for any $s \in \mathcal{U}$, $\|\mathbf{P}_s \mathbf{e}\|_2^2$ is a sum of at most $s^* + 1$ squared projections along orthogonalized directions in $\mathcal{V}$ (by Gram--Schmidt along $s$), so on $\mathcal{E}_2$, $\|\mathbf{P}_s \mathbf{e}\|_2^2 \leq (s^* + 1) \cdot 2\sigma^2((1+c)\log p + s^*\log 2) = O(\sigma^2 s^*\log p) = o(n\sigma^2)$ and $|\boldsymbol{\mu}^\top \mathbf{P}_s \mathbf{e}| \leq \|\boldsymbol{\mu}\|_2 \|\mathbf{P}_s \mathbf{e}\|_2 = o(n\sigma^2)$. Setting $\mathcal{E}_{\mathcal{D}} := \mathcal{E}_1 \cap \mathcal{E}_2$ gives $\mathbb{P}(\mathcal{E}_{\mathcal{D}}) \geq 1 - 2 p^{-c} - 4\exp(-c_1 \epsilon^2 n) \geq 1 - 4 p^{-c}$ for large $n$, and on $\mathcal{E}_{\mathcal{D}}$ every $s \in \mathcal{U}$ obeys
\begin{equation}
(1 - \epsilon) n\sigma^2 \leq \mathrm{RSS}_s
= \|(\mathbf{I}_n - \mathbf{P}_s)\boldsymbol{\mu}\|_2^2 + \|\mathbf{e}\|_2^2 - \|\mathbf{P}_s\mathbf{e}\|_2^2 + 2\boldsymbol{\mu}^\top \mathbf{e} - 2\boldsymbol{\mu}^\top \mathbf{P}_s\mathbf{e}
\leq \|\mathbf{y}_c\|_2^2 \leq (1 + \epsilon) n\sigma_y^2.
\label{eq:rss_sandwich}
\end{equation}

\emph{Step 2 (Uniform log-ratio sandwich between $\min_{\lambda \in \Lambda_1} \mathrm{LOO}_s(\lambda)$ and $\mathrm{RSS}_s$):} Fix any $s \in \mathcal{U}$. For every $\lambda > 0$, $(1 - h_{s,i}(\lambda))^{-2} > 1$ and $\|\mathbf{y}_c - \mathbf{H}_s^0(\lambda)\mathbf{y}_c\|_2^2 \geq \mathrm{RSS}_s$, so $\min_{\lambda \in \Lambda_1}\mathrm{LOO}_s(\lambda) \geq \mathrm{RSS}_s$. Conversely, at $\underline{\lambda} = \min\Lambda_1$, orthogonality of $(\mathbf{I}_n - \mathbf{P}_s)\mathbf{y}_c$ and $(\mathbf{P}_s - \mathbf{H}_s^0(\underline{\lambda}))\mathbf{y}_c \in \mathrm{col}(\tilde{\mathbf{X}}_s)$ together with $\lambda_{\min}(n^{-1}\tilde{\mathbf{X}}_s^\top \tilde{\mathbf{X}}_s) \geq \kappa_{\min}$ gives
\begin{equation*}
\|\mathbf{y}_c - \mathbf{H}_s^0(\underline{\lambda})\mathbf{y}_c\|_2^2
= \mathrm{RSS}_s + \|(\mathbf{P}_s - \mathbf{H}_s^0(\underline{\lambda}))\mathbf{y}_c\|_2^2
\leq \mathrm{RSS}_s + \left(\frac{\underline{\lambda}}{n\kappa_{\min}}\right)^2 \|\mathbf{y}_c\|_2^2.
\end{equation*}
Dividing by $(1 - h_{\max})^2 \mathrm{RSS}_s$ and applying Eq.~\eqref{eq:rss_sandwich} yields
\begin{equation*}
1 \leq \frac{\min_{\lambda \in \Lambda_1}\mathrm{LOO}_s(\lambda)}{\mathrm{RSS}_s}
\leq \frac{1}{(1-h_{\max})^2}\!\left(1 + \frac{(1+\epsilon)\sigma_y^2}{(1-\epsilon)\sigma^2}\left(\frac{\underline{\lambda}}{n\kappa_{\min}}\right)^2\right)
=: 1 + \rho_n.
\end{equation*}
By assumption~(a) and $\sigma_y^2/\sigma^2 = O(1)$, $\log(1 + \rho_n) \leq \rho_n = o(\delta_n)$ uniformly over $s \in \mathcal{U}$.

\emph{Step 3 (Uniform noise rejection along active subsets):} Fix any $s \subseteq \mathcal{S}^*$ and $j \notin \mathcal{S}^*$. By block-orthogonality $\tilde{\mathbf{X}}_{\mathcal{S}^*}^\top \tilde{\mathbf{X}}_{\mathcal{S}^{*c}} = \mathbf{0}$, $\mathbf{u}_{s,j} = n^{-1/2}\tilde{\mathbf{x}}_j \in \mathcal{V}$ is orthogonal to $\boldsymbol{\mu}$, so $\mathrm{RSS}_s - \mathrm{RSS}_{s \cup \{j\}} = (\mathbf{u}_{s,j}^\top \mathbf{e})^2$. Since $p = \lfloor c_p n^\kappa \rfloor$ implies $\log n = \kappa^{-1}\log p + O(1)$ and $s^*$ is fixed, combining $\log(1 + x) \leq x$, Step~2, Eq.~\eqref{eq:noise_proj_bound}, Eq.~\eqref{eq:rss_sandwich}, and Eq.~\eqref{eq:dgp_margin_calib} gives
\begin{align*}
\mathcal{M}_{\mathrm{lin}}(s \cup \{j\}) - \mathcal{M}_{\mathrm{lin}}(s)
&= \log\!\left(\frac{\min_{\lambda \in \Lambda_1}\mathrm{LOO}_s(\lambda)}{\min_{\lambda \in \Lambda_1}\mathrm{LOO}_{s \cup \{j\}}(\lambda)}\right) - \delta_n
\leq \frac{(\mathbf{u}_{s,j}^\top \mathbf{e})^2}{\mathrm{RSS}_{s \cup \{j\}}} + \rho_n - \delta_n \\
&\leq \frac{\log p}{n}\!\left[\frac{2(1+c)}{1-\epsilon} - \left(\frac{1}{\kappa} + 2\gamma_{\mathrm{ebic}}\right) + o(1)\right] < 0
\end{align*}
for all sufficiently large $n$.

\emph{Step 4 (Uniform active retention and trajectory induction):} Fix any $s \subseteq \mathcal{S}^*$, $i \in s$, and $s' = s \setminus \{i\}$. Since $\mathbf{u}_{s',i} \in \mathcal{V}$, Eq.~\eqref{eq:noise_proj_bound}, Eq.~\eqref{eq:dgp_margin_calib}, and $\sigma \leq \sigma_y$ imply $|\mathbf{u}_{s',i}^\top \mathbf{e}| \leq \sigma_y\sqrt{n\delta_n}$ for large $n$ on $\mathcal{E}_{\mathcal{D}}$. By assumption~(c), $|\mathbf{u}_{s',i}^\top \boldsymbol{\mu}| \geq \sqrt{n\kappa_{\min}}\,\beta_{\min} \geq 3\sigma_y\sqrt{n\delta_n}$, so $\sqrt{\mathrm{RSS}_{s'} - \mathrm{RSS}_s} = |\mathbf{u}_{s',i}^\top(\boldsymbol{\mu} + \mathbf{e})| \geq 2\sigma_y\sqrt{n\delta_n}$. Using $\log(1 + x) \geq x / (1 + x)$, Eq.~\eqref{eq:rss_sandwich}, and Step~2 yields
\begin{equation*}
\mathcal{M}_{\mathrm{lin}}(s) - \mathcal{M}_{\mathrm{lin}}(s')
\geq \frac{\mathrm{RSS}_{s'} - \mathrm{RSS}_s}{\mathrm{RSS}_{s'}} - \rho_n - \delta_n
\geq \frac{4}{1+\epsilon}\delta_n - o(\delta_n) - \delta_n > 2\delta_n - o(\delta_n) > 0
\end{equation*}
for sufficiently large $n$. Finally, for CATS with $\mathcal{M}_{\mathrm{lin}}$ and safe direct transitions ($W = 1$), induction over probe steps starting from $s_0 = \emptyset \subseteq \mathcal{S}^*$ shows that on $\mathcal{E}_{\mathcal{D}}$ every noise probe $j \notin \mathcal{S}^*$ is rejected ($\gamma_{j,m} = 0$) and every active probe $i \in \mathcal{S}^* \setminus s_{\mathrm{com}}$ is committed, maintaining $s_{\mathrm{com}} \subseteq \mathcal{S}^*$ throughout every episode; at episode termination $s_L \subseteq \mathcal{S}^*$, every $i \in s_L$ satisfies $A_{\mathrm{CF}}(i; s_L) = \mathcal{M}_{\mathrm{lin}}(s_L) - \mathcal{M}_{\mathrm{lin}}(s_L \setminus \{i\}) > 0$ ($\gamma_{i,m} = 1$). Thus Assumption~\ref{assumption:identify} holds with $\tau = 0.5$.
\end{proof}

\subsection{Proof of Theorem~\ref{theorem:consistency_stopping}}
\label{apdx:early_stop_proof}

\begin{proof}
Fix any feature $i \in \mathcal{F}$. Recall that $E_{i,\ell} = \{\tau_{i,\ell} < \infty\}$, $\gamma_{i,\ell} \in \{0, 1\}$ (with $\gamma_{i,\ell} := 0$ on $E_{i,\ell}^c$), $\mathcal{G}_{i,0} = \sigma(E_{i,1})$, and $\mathcal{G}_{i,\ell} = \sigma(\mathcal{G}_{i,\ell-1}, \gamma_{i,\ell}, E_{i,\ell+1})$ for $\ell \geq 1$. Both $E_{i,\ell}$ and $p_{i,\ell} = \mathbb{P}(\gamma_{i,\ell} = 1 \mid \mathcal{G}_{i,\ell-1})$ are $\mathcal{G}_{i,\ell-1}$-measurable, while $\gamma_{i,\ell}$ is $\mathcal{G}_{i,\ell}$-measurable.

Define the martingale difference sequence $Z_{i,\ell} := (\gamma_{i,\ell} - p_{i,\ell})\mathbb{I}(E_{i,\ell})$ for $\ell \geq 1$. Then $\mathbb{E}[Z_{i,\ell} \mid \mathcal{G}_{i,\ell-1}] = 0$ a.s., and conditioned on $\mathcal{G}_{i,\ell-1}$, $Z_{i,\ell}$ lies in an interval of length at most $1$. By conditional Hoeffding's lemma, $\mathbb{E}[\exp(\lambda Z_{i,\ell}) \mid \mathcal{G}_{i,\ell-1}] \leq \exp(\lambda^2 / 8)$ a.s.\ for all $\lambda \in \mathbb{R}$. Iterating the tower property from $\ell = m$ down to $\ell = 1$ and optimizing the Chernoff bound yields, for any deterministic $m \geq 1$ and $t > 0$,
\begin{equation}
\mathbb{P}\!\left(\sum_{\ell=1}^m Z_{i,\ell} \geq t\right) \leq \exp\!\left(-\frac{2t^2}{m}\right), \qquad
\mathbb{P}\!\left(\sum_{\ell=1}^m Z_{i,\ell} \leq -t\right) \leq \exp\!\left(-\frac{2t^2}{m}\right).
\label{eq:azuma_hoeffding}
\end{equation}

\emph{Part (i):} Under symmetric priors $\alpha_0 = \beta_0 > 0$, on $E_{i,m}$ we have $\bar{\theta}_{i,m} > 0.5 \iff \sum_{\ell=1}^m \gamma_{i,\ell} > m/2$, and $E_{i,m} \subseteq E_{i,\ell}$ for all $1 \leq \ell \leq m$. If $i \in \mathcal{S}^*$, Assumption~\ref{assumption:identify} implies $p_{i,\ell} \geq 0.5 + \tau$ on $E_{i,\ell}$, so on $E_{i,m} \cap \{\bar{\theta}_{i,m} \leq 0.5\}$ we have $\sum_{\ell=1}^m Z_{i,\ell} \leq m/2 - m(0.5 + \tau) = -m\tau$. Applying Eq.~\eqref{eq:azuma_hoeffding} with $t = m\tau$ bounds the probability by $\exp(-2m\tau^2)$. Symmetrically, if $i \notin \mathcal{S}^*$, on $E_{i,m} \cap \{\bar{\theta}_{i,m} > 0.5\}$ we have $\sum_{\ell=1}^m Z_{i,\ell} > m\tau$, giving the same upper bound $\exp(-2m\tau^2)$.

\emph{Part (ii):} Let $B_{i,m} := E_{i,m} \cap \{\mathbb{I}(\bar{\theta}_{i,m} > 0.5) \neq \mathbb{I}(i \in \mathcal{S}^*)\}$. A union bound over $i \in \mathcal{F}$ and $m \geq m_0$ gives
\begin{equation*}
\mathbb{P}\!\left(\bigcup_{i \in \mathcal{F}}\bigcup_{m=m_0}^\infty B_{i,m}\right)
\leq \sum_{i \in \mathcal{F}} \sum_{m=m_0}^\infty \exp(-2m\tau^2)
= \frac{p \exp(-2m_0\tau^2)}{1 - \exp(-2\tau^2)} \leq \delta
\end{equation*}
whenever $m_0 \geq \left\lceil \frac{1}{2\tau^2}\log\!\left(\frac{p}{\delta(1-\exp(-2\tau^2))}\right) \right\rceil$.

\emph{Part (iii):} We prove persistent exploration $\lim_{k \to \infty} N_i(k) = \infty$ a.s.\ for all $i \in \mathcal{F}$ under $H > |\mathcal{S}^*|$, $T > |\mathcal{S}^*|$, and the logarithmic coverage bridge $m_{\mathrm{cov}}(k) = \max(m_{\min}, \lfloor 0.4\ln(k+2)\rfloor) \to \infty$. Recall the exact pull--update identity Eq.~\eqref{eq:pull_update_id}: $N_i(k) = (\alpha_i(k) - \alpha_0) + (\beta_i(k) - \beta_0)$ for every episode $k \geq 0$ (since each feature is sampled without replacement within an episode and enters exactly one of $s_L$ or $\mathcal{R}_k$). Let $\mathcal{F}_k$ denote the natural filtration through the end of episode $k$, and define the random under-explored set $U := \{i \in \mathcal{F} : \lim_{k\to\infty} N_i(k) < \infty\}$. By Part~(i) and the first Borel--Cantelli lemma, on a probability-$1$ event $\Omega_1$, every $j \in \mathcal{F} \setminus (U \cup \mathcal{S}^*)$ satisfies $\limsup_{k\to\infty} \bar{\theta}_j(k) \leq 0.5$ with $\alpha_j(k) + \beta_j(k) \to \infty$; hence by Chebyshev's inequality on the raw Beta draw $\tilde{\theta}_j \sim \operatorname{Beta}(\alpha_j(k), \beta_j(k))$ prior to the coverage floor (whose variance is at most $[4(\alpha_j(k)+\beta_j(k)+1)]^{-1} \to 0$), $\mathbb{P}(\tilde{\theta}_j \leq 0.72 \mid \mathcal{F}_k) \to 1$ on $\Omega_1$.

For any non-empty subset $U_0 \subseteq \mathcal{F}$, terminal parameter vector $(\mathbf{a}, \mathbf{b}) \in \mathbb{N}^{2|U_0|}$, and integer $K_0 \geq 1$, define the $\mathcal{F}_k$-measurable event
\begin{equation*}
\begin{aligned}
G_{U_0,\mathbf{a},\mathbf{b}}(k) := \Bigl\{ & \forall r \in U_0:\; (\alpha_r(k), \beta_r(k)) = (a_r, b_r) \text{ and } N_r(k) < m_{\mathrm{cov}}(k+1), \\
& \forall j \in \mathcal{F}\setminus(U_0\cup\mathcal{S}^*):\; \mathbb{P}(\tilde{\theta}_j \leq 0.72 \mid \mathcal{F}_k) \geq \tfrac{1}{2} \Bigr\},
\end{aligned}
\end{equation*}
and the $\mathcal{F}_k$-stopping time $\sigma := \sigma_{U_0,\mathbf{a},\mathbf{b},K_0} := \inf\{k \geq K_0 : G_{U_0,\mathbf{a},\mathbf{b}}(k)^c \text{ occurs}\} \in \{K_0, K_0+1, \dots, \infty\}$. On $\Omega_1 \cap \{U \neq \emptyset\}$, there exist $(U_0, \mathbf{a}, \mathbf{b}, K_0)$ such that $\sigma_{U_0,\mathbf{a},\mathbf{b},K_0} = \infty$; hence it suffices to prove $\mathbb{P}(\sigma = \infty) = 0$ for each fixed $(U_0, \mathbf{a}, \mathbf{b}, K_0)$.

Fix any $i \in U_0$ and any $k \geq K_0 + 1$. Note that $\{\sigma > k - 1\} = \bigcap_{\ell=K_0}^{k-1} G_{U_0,\mathbf{a},\mathbf{b}}(\ell)$ is strictly $\mathcal{F}_{k-1}$-measurable. Let $\mathcal{F}_{k,0} := \mathcal{F}_{k-1}$ and let $\mathcal{F}_{k,t} := \sigma(\mathcal{F}_{k,t-1}, f_t, \hat{\theta}^{(t)})$ denote the within-episode filtration after probe step $t \geq 1$ of episode $k$. At the start of episode $k$, the set $S_{\mathrm{hi}}(k) := \{r \in \mathcal{S}^* \setminus U_0 : \mathbb{P}(\tilde{\theta}_r > 0.72 \mid \mathcal{F}_{k-1}) \geq 1/2\}$ is $\mathcal{F}_{k-1}$-measurable with cardinality $m_k := |S_{\mathrm{hi}}(k)| \leq |\mathcal{S}^*| < \min(H, T)$. Define the $\mathcal{F}_{k,t}$-measurable step events $W_t := \{i \text{ probed by step } t\} \cup \{f_t \in S_{\mathrm{hi}}(k)\}$ for $1 \leq t \leq m_k$ and $W_{m_k+1} := \{i \text{ probed by step } m_k + 1\}$. Because the Beta and Uniform draws at step $t$ depend only on $(\alpha(k-1), \beta(k-1), N(k-1))$ and are conditionally independent of $\mathcal{F}_{k,t-1}$, on the $\mathcal{F}_{k,t-1}$-measurable event $\{\sigma > k - 1\} \cap \bigcap_{u=1}^{t-1} W_u$ (for $1 \leq t \leq m_k$): either $i$ has already been probed (so $W_t$ holds automatically), or $i \in \mathcal{A}_{t-1}$ and $S_{\mathrm{hi}}(k) \cap \mathcal{A}_{t-1} \neq \emptyset$. In the latter case, taking the smallest index $r_t \in S_{\mathrm{hi}}(k) \cap \mathcal{A}_{t-1}$ ($\mathcal{F}_{k,t-1}$-measurable), the event $\{\tilde{\theta}_{r_t} > 0.72\} \cap \bigcap_{q \in \mathcal{A}_{t-1}\setminus(S_{\mathrm{hi}}(k)\cup\{i\})}\{\hat{\theta}_q \leq 0.72\}$ implies $W_t$ and satisfies
\begin{equation*}
\mathbb{P}(W_t \mid \mathcal{F}_{k,t-1}) \geq \eta_1 := \tfrac{1}{2}(0.45)^p \prod_{r \in U_0} F_{\mathrm{Beta}(a_r, b_r)}(0.72) > 0
\end{equation*}
(using $\mathbb{P}(u_q \leq 0.72) = 0.9$ and $\mathbb{P}(\tilde{\theta}_q \leq 0.72 \mid \mathcal{F}_{k-1}) \geq 1/2$ for every $q \notin S_{\mathrm{hi}}(k) \cup U_0$). Similarly, on $\{\sigma > k - 1\} \cap \bigcap_{u=1}^{m_k} W_u$, either $i$ has already been probed or all $m_k$ elements of $S_{\mathrm{hi}}(k)$ have been removed from $\mathcal{A}_{m_k}$ while $|s_{\mathrm{com}}| \leq m_k < T$ and $NoR \leq m_k < H$, guaranteeing that the while-loop executes step $m_k + 1$; at that step, $\{u_i > 0.72\} \cap \bigcap_{q \in \mathcal{A}_{m_k}\setminus\{i\}}\{\hat{\theta}_q \leq 0.72\}$ selects $i$ with conditional probability
\begin{equation*}
\mathbb{P}(W_{m_k+1} \mid \mathcal{F}_{k,m_k}) \geq \eta_2 := 0.1\,(0.45)^p \prod_{r \in U_0} F_{\mathrm{Beta}(a_r, b_r)}(0.72) > 0.
\end{equation*}
Iterating the tower property from $\mathcal{F}_{k,m_k}$ down to $\mathcal{F}_{k,0} = \mathcal{F}_{k-1}$ gives, on $\{\sigma > k - 1\}$,
\begin{equation*}
\mathbb{P}(i \text{ is probed in episode } k \mid \mathcal{F}_{k-1}) \geq \eta_1^{m_k}\eta_2 \geq \eta_1^{|\mathcal{S}^*|}\eta_2 =: c_0 > 0.
\end{equation*}
Whenever $i \in U_0$ is probed in episode $k$, Eq.~\eqref{eq:pull_update_id} implies $(\alpha_i(k), \beta_i(k)) \neq (a_i, b_i)$, so $G_{U_0,\mathbf{a},\mathbf{b}}(k)$ fails and $\sigma \leq k$. Consequently, $\mathbb{P}(\sigma > k \mid \mathcal{F}_{k-1}) \leq (1 - c_0)\,\mathbb{I}(\sigma > k - 1)$ a.s.\ for every $k \geq K_0 + 1$. Taking expectations and iterating over $M$ episodes yields $\mathbb{P}(\sigma = \infty) \leq \mathbb{P}(\sigma > K_0 + M) \leq (1 - c_0)^M \to 0$ as $M \to \infty$. Taking the countable union over $(U_0, \mathbf{a}, \mathbf{b}, K_0)$ proves $\mathbb{P}(U = \emptyset) = 1$.

Finally, since $\sum_{m=1}^\infty \mathbb{P}(B_{i,m}) \leq \exp(-2\tau^2)/(1-\exp(-2\tau^2)) < \infty$ for every $i \in \mathcal{F}$, the first Borel--Cantelli lemma implies $\mathbb{P}(B_{i,m}\text{ i.o.}) = 0$. On the probability-$1$ event $\Omega_0$ where $U = \emptyset$ (every feature receives infinitely many updates by Eq.~\eqref{eq:pull_update_id}) and $B_{i,m}$ occurs only finitely often, there exists a finite episode $K_1(\omega)$ such that $S_k(\omega) = \mathcal{S}^* \neq \emptyset$ for all $k \geq K_1(\omega)$, establishing $\mathbb{P}(\lim_{k\to\infty} S_k = \mathcal{S}^*) = 1$. Likewise, since $\lim_{k\to\infty} \min_{i \in \mathcal{F}} N_i(k)(\omega) = \infty$, there exists a finite episode $K_2(\omega)$ such that $\mathcal{C}_{\mathrm{cov}}(k) = \{\min_{i \in \mathcal{F}} N_i(k) \geq m_{\min}\}$ holds for all $k \geq K_2(\omega)$. Setting $K^*(\omega) = \max(K_1(\omega), K_2(\omega))$, for all $k \geq K^*(\omega) + 1$ the conditions $\mathcal{C}_{\mathrm{cov}}(k)$, $S_k = S_{k-1} = \mathcal{S}^*$, and $S_k \neq \emptyset$ hold simultaneously on every episode; hence $NoI$ reaches $P$ no later than episode $K^*(\omega) + P$, proving almost-sure finite-time termination of Eq.~\eqref{eq:coverage_gated_stopping}.
\end{proof}

\subsection{Proof of Proposition~\ref{prop:complexity}}
\label{apdx:complexity_proof}

\begin{proof}
Across $K_{\mathrm{eff}} \leq K$ episodes averaging $\bar{L}$ probes each, Thompson sampling with logarithmic coverage floor and argmax selection over $\mathcal{A}$ cost $O(p)$ per probe, totaling $O(K_{\mathrm{eff}}\bar{L}p)$. Every subset utility evaluation queries the canonical sorted-tuple cache $\mathcal{C}$; hence at most $N_{\mathrm{unique}} = |\mathcal{C}|$ distinct subsets undergo the spectral LOOCV computation of Proposition~\ref{prop:det_advantage}(i) on the working sample of size $n_{\mathrm{eff}} = \min(n, n_{\max})$. Because each evaluated subset has basis width at most $d_{\max}$ across the three hierarchy levels and ridge grids have constant cardinality ($|\Lambda_1| + |\Lambda_2| + |\Lambda_3| = 13$), each cache miss costs $O(n_{\mathrm{eff}} d_{\max}^2 + d_{\max}^3)$ (for constant $m_y$), yielding total time complexity $O\bigl(N_{\mathrm{unique}}(n_{\mathrm{eff}} d_{\max}^2 + d_{\max}^3) + K_{\mathrm{eff}}\bar{L}p\bigr)$. Each entry of $\mathcal{C}$ stores a canonical integer tuple of length at most $T$ paired with a scalar utility value, requiring $O(N_{\mathrm{unique}} T)$ cache memory; adding the precomputed standardized and orthogonalized quadratic working matrices ($O(n_{\mathrm{eff}} p)$) and transient basis blocks ($O(n_{\mathrm{eff}} d_{\max})$) gives total working memory $O\bigl(n_{\mathrm{eff}}(p + d_{\max}) + N_{\mathrm{unique}} T\bigr)$.
\end{proof}

\section{Hyperparameter Specifications and Additional Experimental Results}
\label{app:hyperparams_more_results}

\subsection{Hyperparameter Specifications}
\label{apdx:hyperparams}

Table~\ref{tab:algorithm_params} summarizes the hyperparameter configurations used across all experiments.

\begin{table}[htbp]
\centering
\caption{Summary of algorithm hyperparameters used across all experiments.}
\label{tab:algorithm_params}
\adjustbox{max width=\textwidth}{%
\small
\begin{tabular}{llll}
\toprule
\textbf{Algorithm} & \textbf{Parameter (Code)} & \textbf{Symbol} & \textbf{Default / Setting} \\
\midrule
\multirow{11}{*}{CATS}
& \texttt{n\_episodes} & $K$ & $300$ ($200$ on Madelon) \\
& \texttt{max\_episode\_steps} & $T$ & $25$ (fixed probe cap $T_{\mathrm{probe}}=25$ only when $H$ disabled) \\
& \texttt{beta\_prior} & $(\alpha_0, \beta_0)$ & $(1.0, 1.0)$ \\
& \texttt{lookahead\_window} & $W$ & $5$ (with backward passenger pruning) \\
& \texttt{q\_blend} & $\lambda_Q$ & $0.0$ (omitted in main CATS; $\lambda_Q=0.25$ tested in ablation) \\
& \texttt{within\_episode\_patience} & $H$ & $\max(5, \lceil \sqrt{p}/2 \rceil)$ \\
& \texttt{early\_stopping\_patience} & $P$ & $30$ \\
& \texttt{min\_coverage\_pulls}, floor & $m_{\min}, m_{\mathrm{cov}}(k)$ & $m_{\min}=2$; $m_{\mathrm{cov}}(k) = \max(m_{\min}, \lfloor 0.4\ln(k+2)\rfloor)$ \\
& \texttt{utility\_mode}, \texttt{max\_n} & $k_{\max}, n_{\max}$ & \texttt{hierarchical\_ebic} ($k_{\max}=10$, working subsample cap $n_{\max}=2000$) \\
& \texttt{ebic\_gamma}, \texttt{nl\_block\_scale}, \texttt{inter\_pen\_factor} & $\gamma_{\mathrm{ebic}}, c_{\mathrm{nl}}, c_{\mathrm{int}}$ & $0.35, 0.5, 0.6$ \\
& \texttt{credit\_mode} & --- & \texttt{counterfactual} (episodic LOO advantage) \\
\midrule
RS-Greedy-H & \texttt{n\_restarts}, \texttt{max\_steps}, \texttt{top\_m} & --- & $5$ (1 exact greedy + 4 top-3 randomized restarts), $25$, $3$; backward prune; shared $\mathcal{M}(\cdot)$ \\
\midrule
\multirow{2}{*}{FSTD-H}
& \texttt{n\_episodes}, \texttt{max\_steps}, \texttt{decline\_patience} & --- & $300$ ($200$ on Madelon), $25$, $5$; shared $\mathcal{M}(\cdot)$ \\
& \texttt{alpha\_td}, \texttt{gamma}, \texttt{eps}, \texttt{pw\_b} & --- & $0.2, 0.9, 0.1, 0.7$ (UCG + AOR; CV variant: FSTD-CV) \\
\midrule
FUSE-H & \texttt{n\_iterations}, \texttt{c\_e}, \texttt{pw\_b}, \texttt{q\_stop}, \texttt{max\_depth} & --- & $300$ ($200$ on Madelon), $0.5, 0.7, 0.85, 20$; g-RAVE; shared $\mathcal{M}(\cdot)$ (CV variant: FUSE-CV) \\
\midrule
TVS-BART (reg.) & \texttt{maxnrep}, \texttt{stop\_crit}, \texttt{niter}, \texttt{ntree} & --- & Native R \texttt{Tvar} (\texttt{selector="bart"}): $300, 30, 200, 10$, \texttt{binary\_reward=TRUE} \\
\midrule
TVS-SSL (reg.) & \texttt{maxnrep}, \texttt{stop\_crit}, \texttt{selector} & --- & Native R \texttt{Tvar} (\texttt{selector="SSL"}, \texttt{variance="unknown"}): $300, 30$, \texttt{binary\_reward=TRUE} \\
\midrule
TVS-RF (adapted) & \texttt{n\_iter}, \texttt{stop\_crit}, \texttt{n\_estimators} & --- & $300$ ($200$ on Madelon), $30, 50$ (\texttt{max\_depth=12}, $r_j \sim \mathrm{Bernoulli}(\mathrm{imp}_j/\max \mathrm{imp})$) \\
\midrule
DART & \texttt{ndpost}, \texttt{nskip}, \texttt{ntree}, \texttt{sparse} & --- & Native R \texttt{BART::wbart}: $1000, 250, 50$, \texttt{TRUE} (MPM PIP $\mathrm{colMeans}(\mathrm{varcount}>0) > 0.5$) \\
\midrule
SSLASSO & \texttt{variance}, \texttt{penalty}, \texttt{lambda1}, \texttt{lambda0} & $\lambda_1, \lambda_0$ & Native R \texttt{SSLASSO} CRAN defaults: \texttt{"unknown"}, \texttt{"adaptive"}, $1$, $\mathrm{seq}(1, n, \mathrm{length}=100)$ \\
\midrule
LASSO / $L_1$-Log. & 5-fold CV & --- & \texttt{LassoCV} (reg.) / \texttt{LogisticRegressionCV} ($L_1$, \texttt{liblinear}, cls.) \\
\midrule
Random Forest & \texttt{n\_estimators}, threshold & --- & $100$ trees; select features with $\mathrm{imp}_j > \mathrm{mean}(\mathrm{imp}) + \mathrm{SD}(\mathrm{imp})$ \\
\bottomrule
\end{tabular}%
}
\par\vspace{3pt}\noindent\parbox{\textwidth}{\footnotesize Note: Legacy CV rewards (\texttt{FSTD-CV}, \texttt{FUSE-CV}) use 5-fold OLS CV $R^2$ on regression and 5-fold $L_1$-logistic accuracy gain ($C = 0.05$) on classification. DART (\texttt{ntree=50, ndpost=1000, nskip=250}; MPM PIP $\widehat{\mathrm{PIP}}_j = M^{-1}\sum_{m}\mathbb{I}(\mathrm{varcount}_{m,j}>0) > 0.5$, distinct from simplex splitting proportions \texttt{varprob}) and TVS-BART (\texttt{ntree=10, niter=200} per outer episode) retain reference MCMC defaults. Environment: Windows~10 (Hygon C86 3250 CPU), Python~3.12.11, NumPy~2.3.3, SciPy~1.16.2, scikit-learn~1.7.2, pandas~2.3.3, R~3.6.3, \texttt{BART}~2.9.9, \texttt{SSLASSO}~1.2.3 (locked versions in the public repository).}
\end{table}

\subsection{Additional Binary Classification, Sample-Size, and High-Dimensional Scaling Results}
\label{apdx:extra_class_results}

\textbf{Dataset 4 (Binary Classification):} Draw $x_{ij} \overset{\text{i.i.d.}}{\sim} \mathcal{N}(0, 1)$ and define class-specific linear and nonlinear components
\begin{align*}
\mathrm{lin}_{i,\mathrm{pos}} &= 2.5 x_{i1} + 2.0 x_{i2} - 1.2 x_{i3} + 1.8 x_{i4} - 1.5 x_{i5} + \varepsilon_{i0} + 1, \\
\mathrm{lin}_{i,\mathrm{neg}} &= -2.0 x_{i1} - 1.5 x_{i2} + 1.0 x_{i3} - 1.2 x_{i4} + 1.3 x_{i5} + \varepsilon_{i1} - 1, \\
\mathrm{nl}_{i,\mathrm{pos}} &= 0.6\sin(\pi x_{i1} x_{i2}) + 0.4\cos(2\pi x_{i3} x_{i4}) + 0.5(x_{i3}^2 - x_{i4}^2), \\
\mathrm{nl}_{i,\mathrm{neg}} &= 0.5\cos(\pi x_{i2} x_{i3}) + 0.3\sin(2\pi x_{i4}) + 0.4 x_{i1} x_{i5},
\end{align*}
with $\varepsilon_{i0}, \varepsilon_{i1} \overset{\text{i.i.d.}}{\sim} \mathcal{N}(0, 2^2)$, $p_{i,\mathrm{pos}} = \bigl(1 + \exp[-((\mathrm{lin}_{i,\mathrm{pos}} + \mathrm{nl}_{i,\mathrm{pos}}) - (\mathrm{lin}_{i,\mathrm{neg}} + \mathrm{nl}_{i,\mathrm{neg}}))]\bigr)^{-1}$, and $y_i \sim \mathrm{Bernoulli}(p_{i,\mathrm{pos}})$, $\mathcal{S}^* = \{1,\ldots,5\}$.

\newpage
\begin{table}[H]
\centering
\caption{Feature selection performance on Dataset~4 (binary classification, mean $\pm$ SD over $R=50$ replications). Best results in F1 Score and Hamming Distance are highlighted in bold.}
\label{tab:comparison_classification_appendix}
\small
\begin{tabular}{lcccc}
\toprule
\textbf{Method} & \textbf{Precision} & \textbf{Recall} & \textbf{F1 Score} & \textbf{Hamming Distance} \\
\midrule
\multicolumn{5}{c}{\textbf{Binary Classification Dataset 4 ($n=500$, $p=100$)}} \\
\midrule
CATS             & $0.9967 \pm 0.0236$ & $1.0000 \pm 0.0000$ & $\bm{0.9982 \pm 0.0129}$ & $\bm{0.02 \pm 0.14}$ \\
RS-Greedy-H      & $0.9967 \pm 0.0236$ & $1.0000 \pm 0.0000$ & $\bm{0.9982 \pm 0.0129}$ & $\bm{0.02 \pm 0.14}$ \\
FSTD-H           & $0.9910 \pm 0.0464$ & $1.0000 \pm 0.0000$ & $0.9948 \pm 0.0266$      & $0.06 \pm 0.31$ \\
FUSE-H           & $0.8244 \pm 0.1934$ & $0.7640 \pm 0.1699$ & $0.7602 \pm 0.1010$      & $2.46 \pm 1.34$ \\
TVS-RF (adapted) & $1.0000 \pm 0.0000$ & $0.7080 \pm 0.1861$ & $0.8150 \pm 0.1324$      & $1.46 \pm 0.93$ \\
$L_1$-Logistic   & $0.4613 \pm 0.3643$ & $1.0000 \pm 0.0000$ & $0.5516 \pm 0.3279$      & $16.78 \pm 16.83$ \\
RF               & $1.0000 \pm 0.0000$ & $0.9520 \pm 0.0953$ & $0.9728 \pm 0.0551$      & $0.24 \pm 0.48$ \\
\midrule
\multicolumn{5}{c}{\textbf{Binary Classification Dataset 4 ($n=300$, $p=500$)}} \\
\midrule
CATS             & $0.9412 \pm 0.0894$ & $0.9840 \pm 0.0548$ & $\bm{0.9590 \pm 0.0564}$ & $\bm{0.44 \pm 0.61}$ \\
RS-Greedy-H      & $0.9344 \pm 0.1043$ & $0.9840 \pm 0.0548$ & $0.9548 \pm 0.0666$      & $0.50 \pm 0.76$ \\
FSTD-H           & $0.9933 \pm 0.0330$ & $0.8760 \pm 0.1205$ & $0.9258 \pm 0.0696$      & $0.66 \pm 0.59$ \\
FUSE-H           & $0.8389 \pm 0.2455$ & $0.3480 \pm 0.1555$ & $0.4503 \pm 0.1348$      & $4.08 \pm 1.35$ \\
TVS-RF (adapted) & $1.0000 \pm 0.0000$ & $0.5360 \pm 0.2078$ & $0.6737 \pm 0.1850$      & $2.32 \pm 1.04$ \\
$L_1$-Logistic   & $0.2254 \pm 0.2744$ & $1.0000 \pm 0.0000$ & $0.3117 \pm 0.2576$      & $35.12 \pm 20.98$ \\
RF               & $0.2654 \pm 0.0867$ & $0.9480 \pm 0.0974$ & $0.4077 \pm 0.1070$      & $15.30 \pm 6.76$ \\
\bottomrule
\end{tabular}
\end{table}

Table~\ref{tab:comparison_classification_appendix} confirms that CATS ranks first in both F1 score and Hamming distance across moderate- and high-dimensional binary classification. At $p=100$, CATS recovers the exact support in 49 of 50 replications (matching RS-Greedy-H); at $n=300, p=500$, it significantly outperforms both shared-utility RS-Greedy-H ($p = 0.0055$, $p_{\mathrm{Holm}} = 0.049$ for F1; $\mathrm{FDP} = 0.059$ vs.\ $0.066$) and FSTD-H ($p = 0.0021$).

\begin{table}[H]
\centering
\caption{Large-sample selection consistency of CATS under varying sample sizes at fixed dimension $p=200$ (mean $\pm$ SD over $R=50$ replications). Best results in F1 Score and Hamming Distance per task are highlighted in bold.}
\label{tab:combined_performance}
\small
\begin{tabular}{llcccc}
\toprule
\textbf{Dataset} & \textbf{$n$} & \textbf{Precision} & \textbf{Recall} & \textbf{F1 Score} & \textbf{Hamming Distance} \\
\midrule
\multicolumn{6}{c}{\textbf{(a) Correlated Nonlinear Regression (Dataset 1)}} \\
\midrule
\multirow{5}{*}{Dataset 1}
& 150 & $0.8133 \pm 0.2275$ & $0.3360 \pm 0.1306$ & $0.4644 \pm 0.1534$ & $3.76 \pm 0.98$ \\
& 200 & $0.8680 \pm 0.2053$ & $0.4680 \pm 0.1963$ & $0.5866 \pm 0.1871$ & $3.08 \pm 1.26$ \\
& 250 & $0.8673 \pm 0.1876$ & $0.4840 \pm 0.2103$ & $0.6009 \pm 0.1851$ & $2.96 \pm 1.21$ \\
& 300 & $0.8850 \pm 0.1758$ & $0.5440 \pm 0.2062$ & $0.6549 \pm 0.1794$ & $2.66 \pm 1.26$ \\
& 400 & $0.9467 \pm 0.1254$ & $0.7240 \pm 0.2134$ & $\bm{0.8048 \pm 0.1702}$ & $\bm{1.60 \pm 1.36}$ \\
\midrule
\multicolumn{6}{c}{\textbf{(b) Multi-Class Classification (Dataset 2)}} \\
\midrule
\multirow{5}{*}{Dataset 2}
& 150 & $0.9960 \pm 0.0283$ & $0.8600 \pm 0.1471$ & $0.9158 \pm 0.0948$ & $0.72 \pm 0.76$ \\
& 200 & $1.0000 \pm 0.0000$ & $0.9800 \pm 0.0606$ & $0.9889 \pm 0.0337$ & $0.10 \pm 0.30$ \\
& 250 & $0.9967 \pm 0.0236$ & $0.9760 \pm 0.0657$ & $0.9848 \pm 0.0380$ & $0.14 \pm 0.35$ \\
& 300 & $1.0000 \pm 0.0000$ & $1.0000 \pm 0.0000$ & $\bm{1.0000 \pm 0.0000}$ & $\bm{0.00 \pm 0.00}$ \\
& 400 & $1.0000 \pm 0.0000$ & $1.0000 \pm 0.0000$ & $\bm{1.0000 \pm 0.0000}$ & $\bm{0.00 \pm 0.00}$ \\
\bottomrule
\end{tabular}
\end{table}

Table~\ref{tab:combined_performance} illustrates the empirical large-sample consistency of CATS at fixed $p=200$, showing steady gains in F1 and Hamming distance as $n$ increases from $150$ to $400$ and reaching exact recovery on Dataset~2 by $n=300$. Table~\ref{tab:dim_scaling} evaluates ultra-high-dimensional scaling across $p \in \{500, 1000, 2000\}$ at fixed $n=250$ ($R=15$). As $p$ quadruples from $500$ to $2000$, CATS sustains near-exact recovery on both Friedman~D3 and Multi-class~D2 while requiring $2.3\times$--$3.0\times$ fewer unique subset evaluations and markedly less runtime than RS-Greedy-H. By contrast, RF suffers severe false-discovery inflation on high-dimensional D2, and FSTD-H loses recall as $p$ grows.

\begin{table}[H]
\centering
\caption{High-dimensional scaling from $p=500$ to $p=2000$ at fixed $n=250$ (mean $\pm$ SD over $R=15$ replications, single-threaded). Best results in F1 Score and Hamming Distance per dimension are highlighted in bold.}
\label{tab:dim_scaling}
\adjustbox{max width=\textwidth}{%
\scriptsize
\begin{tabular}{llccccc}
\toprule
\textbf{Dataset ($n=250$)} & \textbf{Method} & \textbf{F1 Score} & \textbf{Hamming Dist.} & \textbf{FDP} & \textbf{Unique Evals} & \textbf{Time (s)} \\
\midrule
\multirow{4}{*}{Friedman D3 ($p=500$)}
& CATS        & $\bm{0.9758 \pm 0.0416}$ & $\bm{0.27 \pm 0.46}$ & $0.0444$ & $2394$  & $5.83 \pm 0.46$ \\
& RS-Greedy-H & $\bm{0.9758 \pm 0.0416}$ & $\bm{0.27 \pm 0.46}$ & $0.0444$ & $6163$  & $10.26 \pm 2.00$ \\
& FSTD-H      & $0.9556 \pm 0.0563$      & $0.40 \pm 0.51$      & $0.0000$ & $1086$  & $2.09 \pm 0.10$ \\
& RF          & $0.8793 \pm 0.0706$      & $1.07 \pm 0.59$      & $0.0133$ & ---     & $3.60 \pm 0.05$ \\
\midrule
\multirow{4}{*}{Friedman D3 ($p=1000$)}
& CATS        & $\bm{0.9636 \pm 0.0461}$ & $\bm{0.40 \pm 0.51}$ & $0.0667$ & $4598$  & $11.93 \pm 0.57$ \\
& RS-Greedy-H & $0.9586 \pm 0.0557$      & $0.47 \pm 0.64$      & $0.0746$ & $12496$ & $20.75 \pm 3.39$ \\
& FSTD-H      & $0.9476 \pm 0.0751$      & $0.47 \pm 0.64$      & $0.0111$ & $1068$  & $2.25 \pm 0.10$ \\
& RF          & $0.8381 \pm 0.0825$      & $1.47 \pm 0.74$      & $0.0600$ & ---     & $6.97 \pm 0.12$ \\
\midrule
\multirow{4}{*}{Friedman D3 ($p=2000$)}
& CATS        & $0.9697 \pm 0.0444$      & $0.33 \pm 0.49$      & $0.0556$ & $8822$  & $26.16 \pm 1.20$ \\
& RS-Greedy-H & $0.9604 \pm 0.0670$      & $0.47 \pm 0.83$      & $0.0694$ & $26758$ & $45.22 \pm 10.28$ \\
& FSTD-H      & $\bm{0.9704 \pm 0.0509}$ & $\bm{0.27 \pm 0.46}$ & $0.0000$ & $1087$  & $2.73 \pm 0.13$ \\
& RF          & $0.8675 \pm 0.0744$      & $1.27 \pm 0.70$      & $0.0889$ & ---     & $13.73 \pm 0.21$ \\
\midrule
\multirow{4}{*}{Multi-class D2 ($p=500$)}
& CATS        & $\bm{1.0000 \pm 0.0000}$ & $\bm{0.00 \pm 0.00}$ & $0.0000$ & $2435$  & $7.35 \pm 0.30$ \\
& RS-Greedy-H & $\bm{1.0000 \pm 0.0000}$ & $\bm{0.00 \pm 0.00}$ & $0.0000$ & $5469$  & $11.95 \pm 1.60$ \\
& FSTD-H      & $0.9148 \pm 0.0856$      & $0.73 \pm 0.70$      & $0.0000$ & $1081$  & $2.85 \pm 0.18$ \\
& RF          & $0.3977 \pm 0.0948$      & $16.27 \pm 5.26$     & $0.7473$ & ---     & $0.80 \pm 0.03$ \\
\midrule
\multirow{4}{*}{Multi-class D2 ($p=1000$)}
& CATS        & $\bm{0.9852 \pm 0.0391}$ & $\bm{0.13 \pm 0.35}$ & $0.0000$ & $4710$  & $14.78 \pm 0.80$ \\
& RS-Greedy-H & $\bm{0.9852 \pm 0.0391}$ & $\bm{0.13 \pm 0.35}$ & $0.0000$ & $10571$ & $23.34 \pm 3.01$ \\
& FSTD-H      & $0.8407 \pm 0.0816$      & $1.33 \pm 0.62$      & $0.0000$ & $1059$  & $3.08 \pm 0.23$ \\
& RF          & $0.1278 \pm 0.0233$      & $69.60 \pm 14.26$    & $0.9315$ & ---     & $1.00 \pm 0.02$ \\
\midrule
\multirow{4}{*}{Multi-class D2 ($p=2000$)}
& CATS        & $\bm{0.9778 \pm 0.0460}$ & $\bm{0.20 \pm 0.41}$ & $0.0000$ & $9111$  & $31.17 \pm 2.47$ \\
& RS-Greedy-H & $\bm{0.9778 \pm 0.0460}$ & $\bm{0.20 \pm 0.41}$ & $0.0000$ & $20772$ & $42.79 \pm 8.70$ \\
& FSTD-H      & $0.8548 \pm 0.1088$      & $1.20 \pm 0.77$      & $0.0000$ & $1076$  & $3.03 \pm 0.35$ \\
& RF          & $0.0491 \pm 0.0075$      & $192.07 \pm 27.81$   & $0.9748$ & ---     & $1.18 \pm 0.10$ \\
\bottomrule
\end{tabular}%
}
\end{table}

\subsection{Utility Hyperparameter Sensitivity and RL Reward/Budget Checks}
\label{apdx:sens_budget}

To assess sensitivity to the penalty coefficients and ridge grids in Eq.~\eqref{eq:hier_ebic_utility}, Table~\ref{tab:ablation_sens} perturbs each utility hyperparameter one at a time around the default configuration ($\gamma_{\mathrm{ebic}}=0.35$, $c_{\mathrm{nl}}=0.5$, $c_{\mathrm{int}}=0.6$, $1\times\Lambda$) across three high-dimensional benchmarks ($R=15$). Across all nine settings, CATS maintains exact or near-exact recovery on Dataset~2 and Friedman~D3 (completely invariant to $0.5\times$--$2\times$ ridge grid scaling), while exhibiting a smooth precision--recall trade-off with $\gamma_{\mathrm{ebic}}$ on low-SNR Dataset~1.

\begin{table}[H]
\centering
\caption{Hyperparameter sensitivity of CATS's EBIC-inspired hierarchical ridge LOOCV utility across three high-dimensional benchmarks (mean $\pm$ SD over $R=15$ replications). Best results in F1 Score and Hamming Distance per benchmark are highlighted in bold.}
\label{tab:ablation_sens}
\adjustbox{max width=\textwidth}{%
\scriptsize
\begin{tabular}{lcccccc}
\toprule
\textbf{Utility Configuration} & \multicolumn{2}{c}{\textbf{Dataset 1 ($200, 500$)}} & \multicolumn{2}{c}{\textbf{Friedman D3 ($200, 500$)}} & \multicolumn{2}{c}{\textbf{Dataset 2 ($300, 400$)}} \\
\cmidrule(lr){2-3}\cmidrule(lr){4-5}\cmidrule(lr){6-7}
& \textbf{F1 Score} & \textbf{Hamming} & \textbf{F1 Score} & \textbf{Hamming} & \textbf{F1 Score} & \textbf{Hamming} \\
\midrule
Default ($\gamma_{\mathrm{ebic}}=0.35, c_{\mathrm{nl}}=0.5, c_{\mathrm{int}}=0.6, 1\times\Lambda$) & $0.4817 \pm 0.1730$ & $3.73 \pm 1.10$ & $0.9758 \pm 0.0416$ & $0.27 \pm 0.46$ & $\bm{1.0000 \pm 0.0000}$ & $\bm{0.00 \pm 0.00}$ \\
$\gamma_{\mathrm{ebic}} = 0.20$ & $0.5005 \pm 0.1384$ & $3.93 \pm 1.10$ & $0.9475 \pm 0.0630$ & $0.60 \pm 0.74$ & $\bm{1.0000 \pm 0.0000}$ & $\bm{0.00 \pm 0.00}$ \\
$\gamma_{\mathrm{ebic}} = 0.50$ & $0.4317 \pm 0.1364$ & $3.80 \pm 0.86$ & $\bm{0.9818 \pm 0.0376}$ & $\bm{0.20 \pm 0.41}$ & $\bm{1.0000 \pm 0.0000}$ & $\bm{0.00 \pm 0.00}$ \\
$c_{\mathrm{nl}} = 0.25$        & $0.4888 \pm 0.1502$ & $3.87 \pm 1.19$ & $0.9586 \pm 0.0557$ & $0.47 \pm 0.64$ & $0.9926 \pm 0.0287$ & $0.07 \pm 0.26$ \\
$c_{\mathrm{nl}} = 1.00$        & $0.4775 \pm 0.1579$ & $3.87 \pm 1.13$ & $0.9768 \pm 0.0509$ & $0.27 \pm 0.59$ & $\bm{1.0000 \pm 0.0000}$ & $\bm{0.00 \pm 0.00}$ \\
$c_{\mathrm{int}} = 0.40$       & $\bm{0.5071 \pm 0.1701}$ & $\bm{3.60 \pm 1.06}$ & $0.9646 \pm 0.0548$ & $0.40 \pm 0.63$ & $0.9926 \pm 0.0287$ & $0.07 \pm 0.26$ \\
$c_{\mathrm{int}} = 0.80$       & $0.4879 \pm 0.1607$ & $3.80 \pm 1.08$ & $\bm{0.9818 \pm 0.0376}$ & $\bm{0.20 \pm 0.41}$ & $\bm{1.0000 \pm 0.0000}$ & $\bm{0.00 \pm 0.00}$ \\
$0.5\times \Lambda$             & $0.4759 \pm 0.1622$ & $3.93 \pm 1.28$ & $0.9758 \pm 0.0416$ & $0.27 \pm 0.46$ & $\bm{1.0000 \pm 0.0000}$ & $\bm{0.00 \pm 0.00}$ \\
$2.0\times \Lambda$             & $0.4746 \pm 0.1590$ & $3.93 \pm 1.22$ & $0.9758 \pm 0.0416$ & $0.27 \pm 0.46$ & $\bm{1.0000 \pm 0.0000}$ & $\bm{0.00 \pm 0.00}$ \\
\bottomrule
\end{tabular}%
}
\end{table}

Finally, Table~\ref{tab:ablation_budget} compares CATS against shared-utility (\texttt{-H}), plain-CV (\texttt{-CV}), budget-matched ($K=2500$), and restarted greedy (\texttt{RS-Greedy-H}) controls ($R=20$ on D1/D5, $R=10$ on D2). Sharing CATS's hierarchical EBIC utility consistently improves FSTD and FUSE over their plain cross-validated rewards, while expanding FUSE-H's iteration budget to $K=2500$ still leaves it trailing CATS by a wide margin. Meanwhile, \texttt{RS-Greedy-H} slightly edges out CATS on D1/D5 and ties CATS on D2, but at $2.3\times$--$4.7\times$ more unique evaluations and $1.7\times$--$3.8\times$ more wall-clock time.

\begin{table}[H]
\centering
\caption{Comparison of CATS against shared-utility (\texttt{-H}), plain CV-reward (\texttt{-CV}), budget-matched ($K=2500$) RL baselines, and restarted greedy search (\texttt{RS-Greedy-H}, 5 restarts) ($R=20$ on D1 and D5, $R=10$ on D2; mean $\pm$ SD). Best results in F1 Score and Hamming Distance are highlighted in bold.}
\label{tab:ablation_budget}
\adjustbox{max width=\textwidth}{%
\scriptsize
\begin{tabular}{llcccccc}
\toprule
\textbf{Dataset} & \textbf{Method} & \textbf{Precision} & \textbf{Recall} & \textbf{F1 Score} & \textbf{Hamming Dist.} & \textbf{Unique Evals} & \textbf{Time (s)} \\
\midrule
\multirow{7}{*}{\begin{tabular}[c]{@{}l@{}}Dataset 1\\($n=200, p=500$)\end{tabular}}
& CATS ($K=300$)                     & $0.7708 \pm 0.2431$ & $0.3500 \pm 0.1277$ & $0.4752 \pm 0.1536$      & $3.80 \pm 1.06$      & $2796 \pm 405$  & $6.24 \pm 0.81$ \\
& RS-Greedy-H (5 restarts)           & $0.7625 \pm 0.2218$ & $0.3900 \pm 0.1651$ & $\bm{0.5042 \pm 0.1714}$ & $\bm{3.65 \pm 1.04}$ & $6418 \pm 2095$ & $12.56 \pm 5.19$ \\
& FSTD-H ($K=300$)                   & $0.8500 \pm 0.2856$ & $0.2400 \pm 0.1231$ & $0.3637 \pm 0.1531$      & $4.15 \pm 1.18$      & $1384 \pm 62$   & $3.13 \pm 0.25$ \\
& FSTD-CV ($K=300$)                  & $0.4551 \pm 0.2608$ & $0.3700 \pm 0.1490$ & $0.3879 \pm 0.1689$      & $6.15 \pm 2.56$      & $3652 \pm 247$  & $18.17 \pm 2.14$ \\
& FUSE-H ($K=300$)                   & $0.5833 \pm 0.4540$ & $0.1500 \pm 0.1100$ & $0.2321 \pm 0.1681$      & $5.30 \pm 1.66$      & $320 \pm 2$     & $0.96 \pm 0.09$ \\
& FUSE-CV ($K=300$)                  & $0.2868 \pm 0.2276$ & $0.2100 \pm 0.0788$ & $0.2121 \pm 0.0813$      & $8.90 \pm 4.45$      & $322 \pm 1$     & $1.71 \pm 0.20$ \\
& FUSE-H ($K=2500$, budget-matched)  & $0.8000 \pm 0.2513$ & $0.2600 \pm 0.0940$ & $0.3857 \pm 0.1264$      & $4.10 \pm 0.85$      & $2515 \pm 3$    & $10.28 \pm 0.18$ \\
\midrule
\multirow{7}{*}{\begin{tabular}[c]{@{}l@{}}Redundant D5\\($n=300, p=200$)\end{tabular}}
& CATS ($K=300$)                     & $0.9833 \pm 0.0513$ & $1.0000 \pm 0.0000$ & $0.9909 \pm 0.0280$      & $0.10 \pm 0.31$      & $1025 \pm 52$   & $2.82 \pm 0.21$ \\
& RS-Greedy-H (5 restarts)           & $0.9917 \pm 0.0373$ & $1.0000 \pm 0.0000$ & $\bm{0.9955 \pm 0.0203}$ & $\bm{0.05 \pm 0.22}$ & $4788 \pm 491$  & $10.81 \pm 2.09$ \\
& FSTD-H ($K=300$)                   & $0.7262 \pm 0.0366$ & $1.0000 \pm 0.0000$ & $0.8409 \pm 0.0233$      & $1.90 \pm 0.31$      & $1175 \pm 47$   & $2.66 \pm 0.13$ \\
& FSTD-CV ($K=300$)                  & $0.3846 \pm 0.1375$ & $0.8000 \pm 0.0000$ & $0.5072 \pm 0.1124$      & $8.45 \pm 3.28$      & $2594 \pm 249$  & $9.07 \pm 1.49$ \\
& FUSE-H ($K=300$)                   & $0.6486 \pm 0.2382$ & $0.4600 \pm 0.1603$ & $0.5114 \pm 0.1563$      & $4.35 \pm 1.60$      & $312 \pm 3$     & $0.87 \pm 0.06$ \\
& FUSE-CV ($K=300$)                  & $0.4215 \pm 0.2508$ & $0.4700 \pm 0.1174$ & $0.4096 \pm 0.1342$      & $7.60 \pm 3.73$      & $314 \pm 2$     & $1.05 \pm 0.12$ \\
& FUSE-H ($K=2500$, budget-matched)  & $0.4702 \pm 0.0623$ & $0.9300 \pm 0.0979$ & $0.6208 \pm 0.0584$      & $5.75 \pm 1.29$      & $2507 \pm 3$    & $13.54 \pm 2.07$ \\
\midrule
\multirow{7}{*}{\begin{tabular}[c]{@{}l@{}}Dataset 2\\($n=300, p=400$)\end{tabular}}
& CATS ($K=300$)                     & $1.0000 \pm 0.0000$ & $1.0000 \pm 0.0000$ & $\bm{1.0000 \pm 0.0000}$ & $\bm{0.00 \pm 0.00}$ & $2045 \pm 109$  & $7.28 \pm 0.85$ \\
& RS-Greedy-H (5 restarts)           & $1.0000 \pm 0.0000$ & $1.0000 \pm 0.0000$ & $\bm{1.0000 \pm 0.0000}$ & $\bm{0.00 \pm 0.00}$ & $5636 \pm 1052$ & $12.32 \pm 2.19$ \\
& FSTD-H ($K=300$)                   & $1.0000 \pm 0.0000$ & $0.8400 \pm 0.1265$ & $0.9083 \pm 0.0764$      & $0.80 \pm 0.63$      & $1092 \pm 37$   & $3.39 \pm 0.51$ \\
& FSTD-CV ($K=300$)                  & $1.0000 \pm 0.0000$ & $0.7000 \pm 0.2539$ & $0.7960 \pm 0.2072$      & $1.50 \pm 1.27$      & $1109 \pm 32$   & $29.35 \pm 4.86$ \\
& FUSE-H ($K=300$)                   & $1.0000 \pm 0.0000$ & $0.3400 \pm 0.1350$ & $0.4940 \pm 0.1486$      & $3.30 \pm 0.67$      & $319 \pm 2$     & $1.16 \pm 0.20$ \\
& FUSE-CV ($K=300$)                  & $0.6700 \pm 0.3085$ & $0.4000 \pm 0.2108$ & $0.4372 \pm 0.1639$      & $5.00 \pm 2.36$      & $319 \pm 2$     & $8.47 \pm 1.46$ \\
& FUSE-H ($K=2500$, budget-matched)  & $1.0000 \pm 0.0000$ & $0.8200 \pm 0.1476$ & $0.8944 \pm 0.0915$      & $0.90 \pm 0.74$      & $2517 \pm 2$    & $11.53 \pm 1.82$ \\
\bottomrule
\end{tabular}%
}
\end{table}

\end{document}